%% file: main.tex
\documentclass[10pt,twocolumn,letterpaper]{article}

\usepackage[pagenumbers]{cvpr} 

\input{preamble}

\definecolor{cvprblue}{rgb}{0.21,0.49,0.74}
\usepackage[pagebackref,breaklinks,colorlinks,allcolors=cvprblue]{hyperref}

\def\confName{CVPR}
\def\confYear{2027}

\title{Sample-Wise Optimisation Geometry for Discovering Domain Specialists Around Pretrained Models}

\author{
Anshul Thakur$^{1}$\thanks{Equal contribution.},
Pramit Saha$^{1}$\footnotemark[1],
Soheila Molaei$^{1}$,
Sean Wu$^{2}$,\\
Edward Phillips$^{1}$,
Danielle Belgrave$^{3}$,
Mohammad Alsharid$^{4}$,\\
Lei Clifton$^{1}$,
David A. Clifton$^{1}$\\[4pt]
$^{1}$University of Oxford, Oxford, United Kingdom\\
$^{2}$Department of Computer Science, Stanford University, USA\\
$^{3}$GSK plc, United Kingdom\\
$^{4}$Khalifa University of Science, Technology and Research, UAE
}

\begin{document}
\maketitle
\input{sec/0_abstract}
\input{sec/1_intro}
\input{sec/2_geometry}
\input{sec/3_method}

\input{sec/4_experiments}

\input{sec/5_discussion}
\input{sec/6_conclusion}
{
    \small
    \bibliographystyle{ieeenat_fullname}
    \bibliography{mybib}
}

\input{sec/X_suppl}

\end{document}

%% file: preamble.tex
\usepackage[T1]{fontenc}
\usepackage{array}
\usepackage{nicefrac}
\usepackage{float}
\usepackage{multirow}
\usepackage{amsthm}
\usepackage{bm}
\usepackage{algorithm}
\usepackage{algpseudocode}

\graphicspath{{figures/}}

\newtheorem{theorem}{Theorem}
\newtheorem{proposition}{Proposition}

\theoremstyle{definition}
\newtheorem{definition}{Definition}
\newtheorem{assumption}{Assumption}

\newcommand{\fitcolumn}[1]{\resizebox{\ifdim\width>\columnwidth \columnwidth\else\width\fi}{!}{#1}}

\makeatletter
\newcommand{\floatbreak}{\clearpage \global\@colroom\@colht \global\vsize\@colroom}
\makeatother

%% file: sec/0_abstract.tex
\begin{abstract}
Adapting pretrained models to specialised tasks typically relies on fine-tuning or post-training, while recent alternatives explore local weight perturbations to discover task-specific variants. However, such exploration is largely unguided, requiring extensive candidate evaluation and costly inference-time ensembles. We propose \textbf{Sample-Wise Optimisation Geometry for Specialist Discovery (SWOGS)}, which reframes local model adaptation as a geometry-guided specialist discovery problem. By analysing sample-wise gradients at a pretrained anchor, SWOGS identifies recurring modes of local specialisation, quantises them into data-supported perturbation directions, and selects compact specialist sets using held-out data. This replaces random neighbourhood exploration with targeted discovery informed by downstream loss geometry. We evaluate SWOGS across 44 medical VQA datasets spanning eight imaging modalities and five vision-language models, alongside 12 additional benchmarks covering open-ended medical QA, radiology report generation, general visual reasoning, and text-only mathematics. SWOGS consistently outperforms unguided perturbation baselines, with controlled ablations demonstrating the importance of geometric mode discovery. On Qwen2-VL-2B, SWOGS achieves a mean accuracy improvement of 6.94\% over Neural Thickets with an 11.3$\times$ reduction in discovery time. These findings establish sample-wise loss geometry as an effective basis for specialist discovery across diverse tasks and architectures.
\end{abstract}

%% file: sec/1_intro.tex
\section{Introduction}
\label{sec:Introduction}
Pretrained models provide strong general-purpose anchors \cite{zhou2025comprehensive,yuan2023power,mckinzie2024mm1}, but downstream settings require specialisation to narrow task distributions, domain-specific inputs, or specialised reasoning patterns \citep{ling2024domain,wu2025llm,parthasarathy2024ultimate}. 
Supervised fine-tuning \cite{harada2025massive} and post-training methods \cite{kumar2025llm,lai2026med}, including reinforcement learning from human feedback (RLHF)~\citep{ouyang2022training}, Direct Preference Optimization (DPO)~\citep{rafailov2023direct}, Group Relative Policy Optimization (GRPO) \cite{mroueh2025reinforcement} are standard mechanisms to adapt pretrained models to desired behaviours. 
However, when task-specific data or computing resources are limited or data are drawn from domains that differ from the pretrained model's broad training distribution, global post-training can be data-inefficient or brittle, and full fine-tuning may distort useful pretrained representations~\citep{kumar2022finetuning,mukhotifine}.

A recently introduced complementary route searches the local weight space around
a pretrained model for task-specialised variants. Neural
Thickets~\citep{gan2026neuralthickets} instantiate this idea by sampling local
perturbations, evaluating them on task data, and retaining or ensembling
high-performing variants. This treats specialisation as local model discovery,
but the search itself remains random and unguided because the local landscape is
treated as largely unstructured. However, under domain shift and limited task data, useful
specialist behaviours may reflect coherent structure in the downstream task while
corresponding to narrow or highly structured regions of the local landscape
~\citep{kumar2022finetuning,wortsman2022robust}. Unguided exploration can only find
such regions by chance, requiring large candidate populations during discovery
and often multi-model ensembles for strong inference
performance~\citep{gan2026neuralthickets,lakshminarayanan2017simple}. This is
especially costly in small-data settings, where labelled examples are used mainly
to score random candidates rather than to reveal where useful specialists are
likely to lie.

\begin{figure*}[t]\centering
\includegraphics[width=0.8\linewidth]{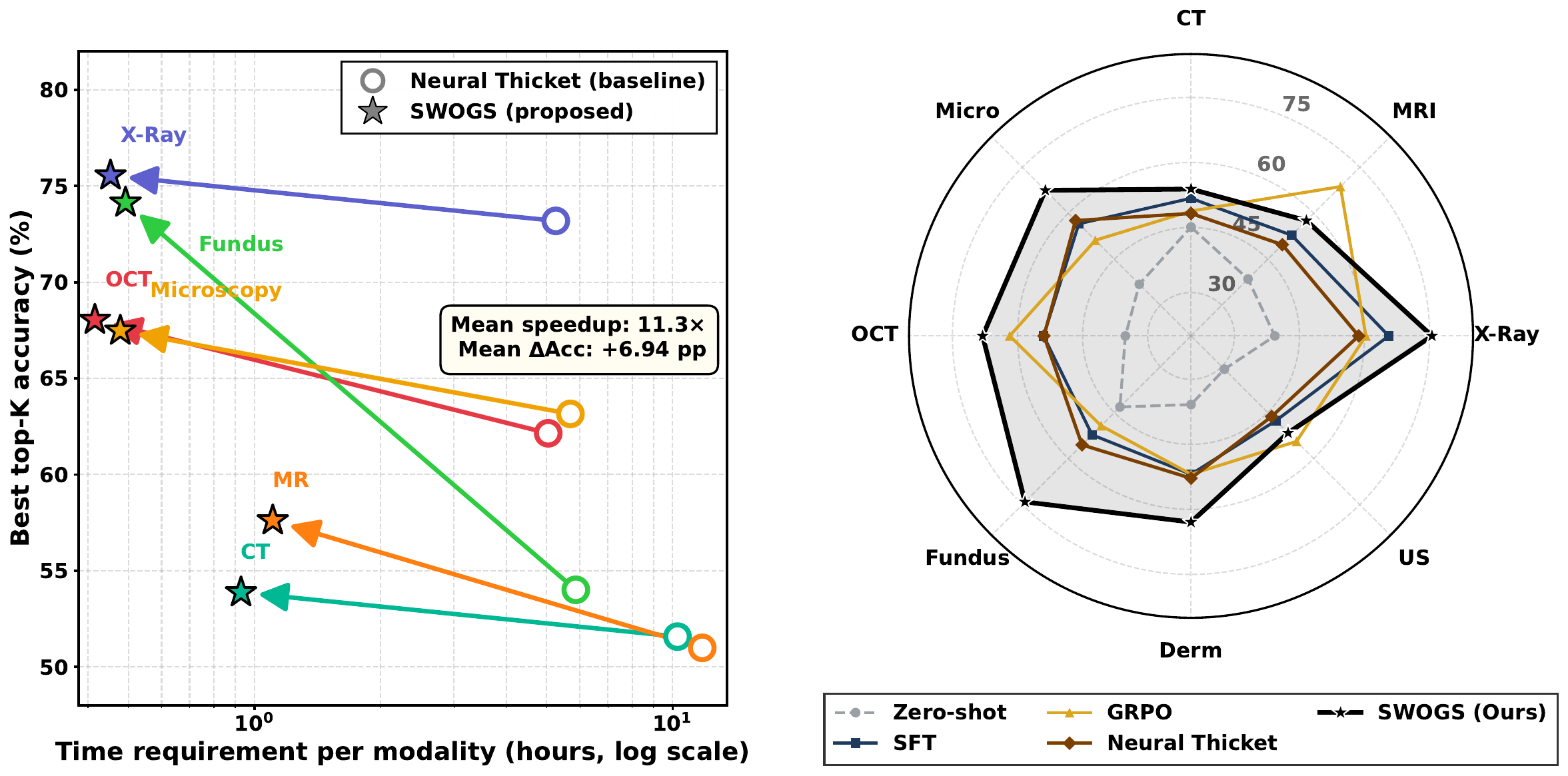}
\caption{Comparison of proposed SWOGS with baselines for Qwen2-VL-2B. \textbf{(left)} Accuracy vs.\ time trade-off comparing Neural Thicket (population = 1000) with our SWOGS (population = 50). SWOGS achieves a mean $11.3\times$ wall-clock speedup with $+6.94\%$ mean accuracy gain. \textbf{(right)} Performance comparison across 8 medical imaging modalities against Zero-shot, supervised fine-tuning (SFT), reinforcement-learning fine-tuning (GRPO) and Neural Thicket Baselines.}
\label{fig:qwen2b-combined}
\end{figure*}

The central hypothesis of the paper is that the loss landscape around a pretrained anchor contains task-relevant geometry that can guide specialist discovery more efficiently than unguided perturbation search, building on the broader view that neural-network loss landscapes contain exploitable geometric structure~\citep{li2018visualizing,garipov2018loss}. Sample-wise loss landscape analysis operationalises this hypothesis by examining the local objective induced by each downstream example, uncovering loss-landscape geometry hidden by the aggregate objective. Motivated by related ideas for landscape characterisation and task affinity~\citep{zhang2022gradsign,NEURIPS2022_7886b9ba,thakur2025efficient}, we formulate this geometry as the basis for specialist discovery around pretrained anchors. Each local objective has an ideal sample-wise optimum shaped by the surrounding curvature of the landscape. Our theory links this optimum to the gradient at the anchor through a curvature-corrected first-order representation, motivating gradients as tractable probes of the unobserved sample-wise geometry. Aggregating these probes reveals recurring modes in the sample-wise local loss geometry around the pretrained anchor.

\begin{figure*}[t]
    \centering
    \includegraphics[width=0.9\textwidth]{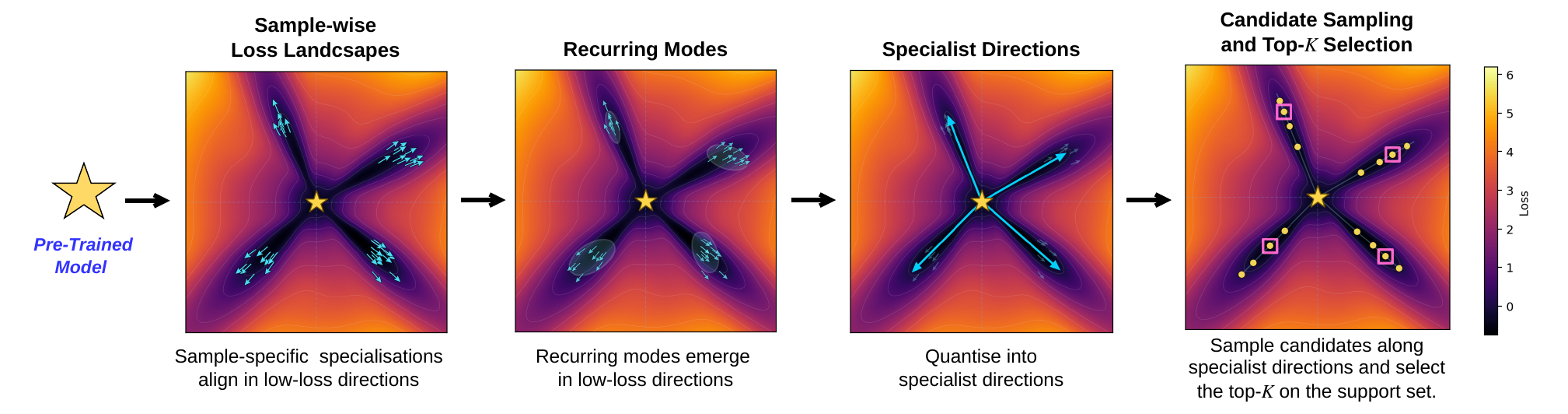}
    \caption{\textbf{Overview of proposed SWOGS.} Sample-wise local loss geometry reveals recurring low-loss directions around a pretrained model. These are quantised into specialist directions, used to sample candidate specialists, and filtered by support-set top-$K$ selection.}
    \label{fig:swogs_overview}
\end{figure*}

Building on this view, we introduce Sample-Wise Optimisation Geometry for Specialist Discovery (SWOGS), a framework that turns recurring sample-wise geometric modes into practical specialist variants (see Figure~\ref{fig:swogs_overview}). SWOGS estimates first-order sample-wise geometry from a small fit split, compresses the resulting gradients into tensor-level signatures, clusters these signatures to identify recurring modes, and uses representative examples' gradients to construct candidate specialist directions. Candidate specialists are then sampled along these directions and ranked on a held-out support split to retain compact high-performing variants for inference. Theoretically, we formulate ideal specialist discovery as Hessian-metric quantisation of a sample-wise local specialisation field, show when first-order signatures preserve the relevant mode structure, and contrast geometry-guided discovery with volume-limited unguided exploration. Empirically, we evaluate SWOGS on multiple medical vision-language tasks spanning multiple imaging domains, where it improves specialist discovery while requiring fewer evaluated candidates and avoiding large inference-time ensembles relative to unguided local exploration (see Figure~\ref{fig:qwen2b-combined}).

The primary contributions of this work are threefold:

(i) We develop a theoretical foundation for sample-wise optimisation geometry
around pretrained models, showing how per-sample local landscapes can guide the
discovery of task-specialised variants.

(ii) We propose SWOGS, a geometry-guided framework that discovers compact,
data-supported specialists without extensive random exploration, and demonstrate
its effectiveness against zero-shot, SFT, GRPO, and Neural Thicket baselines
across 44 medical VQA datasets spanning eight imaging modalities and five VLM
backbones, alongside 12 additional benchmarks covering diverse vision-language
and text-only reasoning tasks.

(iii) In order to further evaluate the performance of SWOGS, we introduce a highly domain-specific Cardiac-MRI-VQA dataset and benchmark comprising 1,978 multiple-choice QA pairs covering cine bSSFP and LGE sequences, two distinct, complementary cardiac MRI techniques used to assess heart structure, function, and tissue viability. Our dataset includes questions about different cardiac phases, slice levels, anatomy, and clinically relevant diagnostic categories. This benchmark enables targeted VLM evaluation in a constrained clinical imaging setting, testing whether model gains generalize beyond broad medical VQA benchmarks to challenging cardiac MRI tasks such as disease diagnosis, phase recognition, scar localization, and sequence identification.

%% file: sec/2_geometry.tex
\section{Sample-Wise Optimisation Geometry}
\label{sec:sample_wise_geometry}
This section develops the theoretical foundation for discovering specialists around a pretrained
anchor. Rather than analysing only the aggregate downstream loss, we study the local loss landscapes
induced by individual samples around the anchor. We first define ideal sample-wise local specialists
and relate them to first-order geometry. This then supports a view of specialist discovery as
quantisation of recurring local specialisation modes.
\subsection{Local landscapes around pretrained anchor}
\label{subsec:local_landscapes}
Let \(D=\{z_i\}_{i=1}^n\), with \(z_i=(x_i,y_i)\), denote the downstream task data, and let \(f_{\theta_0}\) be a pretrained model with parameters \(\theta_0\in\mathbb{R}^d\). 
We study local specialisation around \(\theta_0\) inside a restricted editable subspace \(S\subseteq\mathbb{R}^d\), where each local variant is parameterised as \(\theta(\Delta)=\theta_0+\Delta\) with \(\Delta\in S\). 
For each sample, define the restricted local loss \(L_i(\Delta)=\ell(z_i;\theta_0+\Delta)\); the empirical downstream objective aggregates these sample-wise losses as \(\widehat L(\Delta)=\frac{1}{n}\sum_{i=1}^n L_i(\Delta)\).

The aggregate loss can hide heterogeneous sample-wise geometry, so we keep the
individual landscapes \(L_i\) separate. Two samples may contribute similarly to
\(\widehat L\) while inducing different gradients, curvatures, and local minimisers around
the same anchor. To keep the analysis local, define
\(Q_\rho=\{\Delta\in S:\|\Delta\|_2\le \rho\}\), where \(\rho>0\) controls the
scale of local variation.
\begin{definition}[Sample-wise local specialisation]
\label{def:sample_local_specialisation}
For each \(z_i\in D\), the sample-wise local specialisation is
\(\Delta_i^\star \in \arg\min_{\Delta\in Q_\rho} L_i(\Delta)\).
\end{definition}

\(\Delta_i^\star\) is an idealised sample-wise local optimum, representing the best local variant for \(z_i\) alone within \(Q_\rho\). Although these optima are not directly computable at scale, the empirical collection \(\mathcal M_n := (\Delta_i^\star)_{i=1}^n\) describes the task-induced local specialisation structure. Concentration of this collection suggests a dominant task direction that one local variant may capture. Separated modes indicate distinct local behaviours for which a single variant may be only a compromise, motivating a compact specialist family. 
Since \(\Delta_i^\star\) is unavailable in practice, we use local differential information at the anchor. 
In displacement coordinates, the pretrained anchor corresponds to \(\Delta=0\), with \(L_i(0)=\ell(z_i;\theta_0)\). 
Let \(P_S\) denote the orthogonal projector onto the editable subspace \(S\). 
The restricted gradient and restricted Hessian are
\begin{equation}
\begin{aligned}
g_i 
&:= \nabla_\Delta L_i(0)
= P_S\nabla_\theta \ell(z_i;\theta_0) \in S, \\
H_i(\Delta)
&:= \nabla_\Delta^2 L_i(\Delta)
= P_S\nabla_\theta^2 \ell(z_i;\theta_0+\Delta)P_S^\top .
\end{aligned}
\label{eq:restricted_differentials}
\end{equation}
These restricted differential quantities provide the local information available inside \(S\).
We now formalise their relationship to the ideal sample-wise local optimum.

\begin{proposition}[First-order representation of sample-wise local specialisation]
\label{prop:first_order_representation}
Assume \(L_i\) is twice continuously differentiable on \(Q_\rho\), and let
\(\Delta_i^\star\) solve Definition~\ref{def:sample_local_specialisation}. Define the path-averaged restricted Hessian
\(\bar H_i=\int_0^1 H_i(t\Delta_i^\star)\,dt\). Then there exists \(\lambda_i\ge0\)
such that
\begin{equation}
    g_i+\bar H_i\Delta_i^\star+\lambda_i\Delta_i^\star=0,
    \qquad
    \lambda_i(\|\Delta_i^\star\|_2^2-\rho^2)=0 .
    \label{eq:first_order_kkt}
\end{equation}
If \(\bar H_i+\lambda_i I\) is invertible, then
\begin{equation}
    \Delta_i^\star
    =
    -(\bar H_i+\lambda_i I)^{-1}g_i .
    \label{eq:first_order_representation}
\end{equation}
If the trust-region constraint is inactive, then \(\lambda_i=0\) and
\(\Delta_i^\star=-\bar H_i^{-1}g_i\).
\end{proposition}
\noindent\textit{Proof.} See Supplementary Material.

Proposition~\ref{prop:first_order_representation} motivates restricted gradients as first-order probes of sample-wise optima, while showing that exact optima are curvature-corrected. Since specialist discovery seeks recurring modes rather than exact recovery of each \(\Delta_i^\star\), we next analyse ideal empirical collection \(\mathcal M_n\), and then introduce surrogate-geometry conditions under which first-order signatures preserve its mode structure.
\subsection{Specialist discovery as landscape quantisation}
\label{subsec:landscape_quantisation}
The previous subsection defines the ideal sample-wise local specialisation field 
\(\mathcal M_n=(\Delta_i^\star)_{i=1}^n\). 
If one local variant were allowed per sample, the natural choice would be \(\Delta_i^\star\). 
In practice, we seek a compact family \(\{\Delta_k\}_{k=1}^K\) of \(K\ll n\) specialists, so specialist discovery becomes the problem of compressing many sample-wise optima into a few local variants. We now show that, under a shared-curvature quadratic approximation, this compression is exactly Hessian-metric quantisation of the sample-wise optima.
Consider the local quadratic model:
\begin{equation}
\begin{aligned}
    Q_i(\Delta)
    &=
    L_i(0)
    +
    g_i^\top \Delta
    +
    \frac{1}{2}\Delta^\top H\Delta,
    \\
    &\qquad
    \Delta\in S,
    \quad
    H\succ 0 \text{ on } S .
\end{aligned}
    \label{eq:shared_curvature_quadratic}
\end{equation}

In this idealised model, assuming the trust-region constraint is inactive, 
\(\Delta_i^\star=-H^{-1}g_i\), where \(H^{-1}\) denotes the inverse on \(S\), since quadratic excess loss around \(\Delta_i^\star\) is governed by \(H\), distances between local variants are naturally measured in Hessian metric, with induced squared norm \(\|v\|_H^2 := v^\top H v\). 
For candidate specialists \(\Delta_1,\ldots,\Delta_K\in S\), we define the quadratic specialist cover objective:
\begin{equation}
    \widehat J_K^Q(\Delta_1,\ldots,\Delta_K)
    :=
    \frac{1}{n}
    \sum_{i=1}^n
    \min_{k\in[K]} Q_i(\Delta_k),
    \label{eq:quadratic_specialist_cover}
\end{equation}
which assigns each sample to the best specialist in the family. 
The next result shows that, under this quadratic model, this objective is exactly a quantisation objective over the sample-wise optima.
\begin{theorem}[Specialist discovery is Hessian-metric quantisation]
\label{thm:landscape_quantisation}
Under the shared-curvature quadratic model in Eq.~\eqref{eq:shared_curvature_quadratic}, for any \(\Delta\in S\),
\begin{equation}
    Q_i(\Delta)-Q_i(\Delta_i^\star)
    =
    \frac{1}{2}
    \|\Delta-\Delta_i^\star\|_H^2 .
    \label{eq:quadratic_excess_identity}
\end{equation}
\begin{equation}
\begin{aligned}
\text{Consequently,}\quad
&\widehat J_K^Q(\Delta_1,\ldots,\Delta_K)
=
\frac{1}{n}\sum_{i=1}^n Q_i(\Delta_i^\star)
\\
&\qquad
+
\frac{1}{2n}
\sum_{i=1}^n
\min_{k\in[K]}
\|\Delta_k-\Delta_i^\star\|_H^2 .
\end{aligned}
\label{eq:cover_quantisation_identity}
\end{equation}
Thus, up to an additive constant independent of the specialists, minimising \(\widehat J_K^Q\) is exactly \(K\)-point vector quantisation of \(\mathcal M_n\) in the Hessian metric.
\end{theorem}
\noindent\textit{Proof.} See Supplementary Material.

Theorem~\ref{thm:landscape_quantisation} identifies the ideal objective for specialist discovery. 
Apart from the additive constant \(\frac{1}{n}\sum_{i=1}^n Q_i(\Delta_i^\star)\), optimisation reduces to the Hessian-metric cover term in Eq.~\eqref{eq:cover_quantisation_identity}. 
Thus, the \(K\) variants serve as representatives of the sample-wise optima \(\Delta_i^\star\). 
The partition form in Suppl. shows that, for \(K=1\), the optimal representative is the empirical mean of \(\mathcal M_n\). 
When the field has separated modes, this mean may lie between modes, motivating a compact family with representatives near distinct regions of the field.

\subsection{Surrogate geometry from first-order signatures}
\label{subsec:surrogate_geometry}
The previous subsection identifies the ideal target as quantising the unobserved optima 
\(\mathcal M_n=(\Delta_i^\star)_{i=1}^n\) in the Hessian metric. 
A practical method does not observe these optima, and instead has access to restricted gradients \(g_i\) at the anchor. 
We therefore need to know when gradient geometry can stand in for the geometry of \(\mathcal M_n\). 
The shared-curvature quadratic model provides a clean setting where this relationship can be made explicit.
\begin{proposition}[Gradient geometry under shared curvature]
\label{prop:gradient_geometry_shared_curvature}
Assume the shared-curvature quadratic model in Eq.~\eqref{eq:shared_curvature_quadratic}, with \(\mu I\preceq H\preceq L I\) on \(S\) for constants \(0<\mu\leq L\). Then, for all samples \(i,j\),
\begin{equation}
    \sqrt{\mu}\,
    \|\Delta_i^\star-\Delta_j^\star\|_H
    \leq
    \|g_i-g_j\|_2
    \leq
    \sqrt{L}\,
    \|\Delta_i^\star-\Delta_j^\star\|_H .
    \label{eq:gradient_geometry_bounds}
\end{equation}
\end{proposition}

\noindent\textit{Proof.} See Supplementary Material.

Proposition~\ref{prop:gradient_geometry_shared_curvature} shows that, under shared well-conditioned curvature, restricted gradients preserve the relative geometry of the optima up to bounded distortion. 
Thus, first-order quantities can retain the mode structure needed for specialist discovery without explicitly inverting the Hessian.

For large pretrained models, it is often necessary to compress restricted gradients into finite-dimensional signatures. 
Let \(s_i := T(g_i)\in\mathbb R^r\) denote a deterministic first-order signature of the restricted gradient. 
The map \(T\) may aggregate, normalise, or compress gradient information; its role is not to reconstruct \(\Delta_i^\star\), but to preserve enough relative geometry for mode discovery. 
We formalise this requirement directly at the signature level.

\begin{assumption}[Geometry-preserving first-order signatures]
\label{ass:signature_geometry}
There exist constants \(0<\alpha\leq\beta\) s.t,
\begin{equation}
    \alpha
    \|\Delta_i^\star-\Delta_j^\star\|_H
    \leq
    \|s_i-s_j\|_2
    \leq
    \beta
    \|\Delta_i^\star-\Delta_j^\star\|_H,
    \quad \forall\, i,j .
    \label{eq:signature_distortion}
\end{equation}
\end{assumption}

Assumption~\ref{ass:signature_geometry} is a sufficient surrogate-geometry condition, not an exact recovery requirement. 
It only requires signatures to preserve the relative mode geometry of the ideal field up to bounded distortion. 
When \(T\) is the identity and Proposition~\ref{prop:gradient_geometry_shared_curvature} holds, the assumption holds with \(\alpha=\sqrt{\mu}\) and \(\beta=\sqrt{L}\).

Let \(\mathfrak P_K([n])\) denote the set of partitions of \(\{1,\ldots,n\}\) into \(K\) nonempty blocks. 
For \(\mathcal C\in\mathfrak P_K([n])\), define 
\(\mu_C:=|C|^{-1}\sum_{i\in C}\Delta_i^\star\) and 
\(\bar s_C:=|C|^{-1}\sum_{i\in C}s_i\), and set
\begin{equation}
\begin{aligned}
    \Phi_H(\mathcal C)
    &:=
    \sum_{C\in\mathcal C}
    \sum_{i\in C}
    \|\Delta_i^\star-\mu_C\|_H^2,
    \\
    \Phi_S(\mathcal C)
    &:=
    \sum_{C\in\mathcal C}
    \sum_{i\in C}
    \|s_i-\bar s_C\|_2^2 .
\end{aligned}
    \label{eq:partition_costs}
\end{equation}

\begin{theorem}[Clustering transfer under signature distortion]
\label{thm:signature_transfer}
Under Assumption~\ref{ass:signature_geometry}, every partition 
\(\mathcal C\in\mathfrak P_K([n])\) satisfies
\begin{equation}
    \alpha^2 \Phi_H(\mathcal C)
    \leq
    \Phi_S(\mathcal C)
    \leq
    \beta^2 \Phi_H(\mathcal C).
    \label{eq:partition_cost_transfer}
\end{equation}
Consequently, if 
\(\Phi_S(\widehat{\mathcal C})\leq\kappa\min_{\mathcal C\in\mathfrak P_K([n])}\Phi_S(\mathcal C)\), then
\begin{equation}
    \Phi_H(\widehat{\mathcal C})
    \leq
    \kappa
    \left(\frac{\beta}{\alpha}\right)^2
    \min_{\mathcal C\in\mathfrak P_K([n])}\Phi_H(\mathcal C).
    \label{eq:hessian_approximation}
\end{equation}
\end{theorem}
\noindent\textit{Proof.} See Suppl.

Theorem~\ref{thm:signature_transfer} bridges ideal landscape quantisation and practical first-order clustering. If signatures preserve relevant pairwise geometry, a good signature-space clustering is also a good clustering of the ideal sample-wise specialisation field up to distortion factor \((\beta/\alpha)^2\). The method section instantiates \(T\) using gradient summaries and converts resulting clusters into candidate specialist directions.

\subsection{Unguided local exploration and mode exposure}
\label{subsec:random_exploration_barrier}
The preceding subsections describe specialist discovery through sample-wise landscape geometry. 
Unguided local exploration instead samples variants around the anchor without using this geometry. 
A useful specialist mode may be well supported by downstream data but occupy only a small region of the local neighbourhood, so random search is controlled by volume rather than by task evidence.

Suppl. formalises this contrast in the same Hessian geometry. 
In the local ball \(\Omega_R=\{\Delta\in S:\|\Delta\|_H\leq R\}\), hitting an \(\varepsilon\)-neighbourhood of a target centre can require \(M=\Omega((R/\varepsilon)^p)\) unguided samples, where \(p=\dim(S)\). 
In other words, unguided search spends candidates covering the local neighbourhood until one falls into a small useful region. 
Geometry-guided discovery instead concentrates exploration around directions exposed by the fit data, so its bottleneck is different. 
The relevant mode must appear in the fit split and remain separated in the surrogate geometry. 
If latent modes have probabilities \(\pi_k\) and \(\pi_{\min}=\min_k\pi_k\), \(n\geq \log(K/\delta)/\pi_{\min}\) fit samples are sufficient to expose all modes with probability at least \(1-\delta\). 
Thus unguided exploration is volume-limited, whereas sample-wise geometry-guided discovery is data- and signature-limited.

\subsection{Support selection over a finite candidate family}
\label{subsec:support_selection}
Sample-wise geometry motivates candidate specialists, while Section~\ref{sec:method} instantiates their construction from clustered first-order directions. 
Here we analyse the remaining selection step, choosing which candidate variants to retain from a finite family \(\mathcal F\). 
We assume \(\mathcal F\) is constructed without using the held-out support set, which is used only to choose among fixed candidates. 
Let \(D_{\mathrm{sup}}=\{z_j^{\mathrm{sup}}\}_{j=1}^m\) be an i.i.d. support set from the evaluation distribution, and for \(f\in\mathcal F\) define 
\(R(f):=\mathbb E[\ell(z;f)]\) and 
\(\widehat R_{\mathrm{sup}}(f):=m^{-1}\sum_{j=1}^m\ell(z_j^{\mathrm{sup}};f)\).
\begin{theorem}[Finite support-selection guarantee]
\label{thm:support_selection}
Assume \(0\leq \ell(z;f)\leq 1\) for all \(z\) and all \(f\in\mathcal F\), and let 
\(\varepsilon_m:=\sqrt{\log(2|\mathcal F|/\delta)/(2m)}\). 
Then, with probability at least \(1-\delta\),
\begin{equation}
    \sup_{f\in\mathcal F}
    \left|
    \widehat R_{\mathrm{sup}}(f)-R(f)
    \right|
    \leq
    \varepsilon_m .
    \label{eq:finite_family_uniform_bound}
\end{equation}
Moreover, if \(\widehat f\in\mathcal F\) satisfies 
\(\widehat R_{\mathrm{sup}}(\widehat f)\leq\min_{f\in\mathcal F}\widehat R_{\mathrm{sup}}(f)+\eta\), then, on the same event,
\begin{equation}
    R(\widehat f)
    \leq
    \min_{f\in\mathcal F}R(f)
    +
    2\varepsilon_m
    +
    \eta .
    \label{eq:support_selected_oracle_bound}
\end{equation}
\end{theorem}
\noindent\textit{Proof.} See Suppl.

Theorem~\ref{thm:support_selection} separates approximation error, determined by whether \(\mathcal F\) contains strong specialists, from selection error, which scales as \(O(\sqrt{\log|\mathcal F|/m})\). 
Thus, once sample-wise geometry produces a finite candidate family, independent support selection can retain compact high-performing variants without an unbounded local search.



%% file: sec/3_method.tex
\section{The SWOGS Framework}
\label{sec:method}
We now describe SWOGS, the practical algorithm for constructing specialist
variants from the sample-wise geometry developed in
\S~\ref{sec:sample_wise_geometry}. The method takes a pretrained anchor, a
fit split, a held-out support split, an editable subspace, and a scale grid as
input, and returns compact specialist variants for inference (see Suppl.). \S~\ref{sec:sample_wise_geometry} defines the ideal sample-wise
specialisation field and its first-order surrogate geometry. SWOGS approximates
this chain by using gradient signatures for mode discovery and raw representative
gradients for candidate directions.

\paragraph{First-order mode discovery.} For each \(z_i\in D_{\mathrm{fit}}\), SWOGS computes the restricted anchor
gradient $g_i=P_S\nabla_\theta \ell(z_i;\theta_0)$, which acts as a first-order probe of the sample-wise loss landscape. Since
clustering full gradients is impractical and unnecessarily fine-grained, SWOGS
compresses each gradient into a compact signature \(s_i=T(g_i)\). In our
implementation, \(T\) is a tensor-level summary. For each editable tensor block
\(b\), with restricted gradient block \(g_{i,b}\in\mathbb R^{d_b}\), we use
\begin{equation}
    T_b(g_i)
    =
    \left[
    \sqrt{\frac{1}{d_b}\|g_{i,b}\|_2^2},
    \frac{1}{d_b}\|g_{i,b}\|_1,
    \frac{1}{d_b}\mathbf 1^\top g_{i,b}
    \right].
    \label{eq_method_tensor_signature}
\end{equation}
This compression is only used to identify recurring modes but not inverted
to obtain parameter-space directions. The full signature \(s_i\) is obtained by
concatenating block summaries across editable tensors. SWOGS normalises and
clusters these to identify recurring first-order modes of local
specialisation.
\paragraph{Specialist direction construction.}
Each signature-space cluster is used only to identify representative fit
examples, because a signature centroid is not a local model variant. For each
cluster, SWOGS selects representatives capturing central and diverse behaviour,
including the member closest to the normalised centroid, the member with largest
signature norm, and a diversity-promoting member with low centroid similarity.
Given a representative gradient \(g_r\), SWOGS forms the specialist direction
\begin{equation}
    u_r
    =
    \frac{\Pi(-g_r)}
         {\|\Pi(-g_r)\|_2},
    \label{eq_method_direction}
\end{equation}
where \(\Pi\) is a direction projection operator. The identity projection gives
dense directions, while tensor-wise top-\(k\) projection gives sparse directions
for scalable storage and application. SWOGS may also form cluster-level
combination directions and optionally add residualised directions by removing
components already explained by earlier directions. Let
\(\mathcal U=\{u_1,\ldots,u_M\}\) denote the resulting direction bank. Candidate
variants are then generated by sweeping a finite scale grid,
\begin{equation}
    \theta_{u,\sigma}
    =
    \theta_0+\sigma u,
    \qquad
    u\in\mathcal U,\ \sigma\in\Sigma .
    \label{eq_method_scaled_variant}
\end{equation}
The scale sweep calibrates the strength of each discovered direction without
changing its geometry. If the full direction-scale grid exceeds the evaluation
budget, SWOGS subsamples direction-scale pairs while maintaining balanced
coverage across directions.
\paragraph{Support selection and inference.}
The direction-scale sweep defines a finite candidate family \(\mathcal F\).
Each candidate is evaluated on \(D_{\mathrm{sup}}\) using task loss. For \(f\in\mathcal F\), the support risk is
\begin{equation}
    \widehat R_{\mathrm{sup}}(f)
    =
    \frac{1}{|D_{\mathrm{sup}}|}
    \sum_{z\in D_{\mathrm{sup}}}
    \ell(z;f).
    \label{eq_method_support_risk}
\end{equation}
SWOGS retains a compact set of high-performing variants, optionally with
diversity constraints that limit repeated variants from the same direction or
cluster. This instantiates the finite candidate-family support-selection setting
analysed in Section~\ref{subsec:support_selection}. At inference time, SWOGS
uses only the retained variants, either individually or through lightweight
voting, rather than the full discovery population.

%% file: sec/4_experiments.tex
\section{Experiments and Results}

\begin{table}[t]
\centering
\caption{Comparison across eight medical imaging modalities.}
\label{tab:main_results_full}
\setlength{\tabcolsep}{1.8pt}
\renewcommand{\arraystretch}{1.05}
\resizebox{0.98\columnwidth}{!}{%
\begin{tabular}{@{}lccccccccc@{}}
\hline
\textbf{Method} & \textbf{CT} & \textbf{MRI} & \textbf{X-Ray} & \textbf{US} & \textbf{Derm} & \textbf{Fundus} & \textbf{OCT} & \textbf{Micro} & \textbf{Overall} \\
\hline

\multicolumn{10}{c}{\textbf{Zero-shot VLMs}} \\
\hline
\color{Orange}Qwen2-VL-2B       & 45.10 & 38.57 & 39.32 & 30.86 & 35.83 & 43.17 & 35.14 & 36.85 & 38.11 \\
Qwen2-VL-7B       & 61.46 & 45.77 & 64.27 & 36.01 & 49.08 & 59.84 & 59.32 & 61.08 & 54.60 \\
Qwen2-VL-72B      & 67.97 & 69.39 & 77.21 & 51.39 & 65.31 & 72.58 & 72.76 & 67.83 & 68.05 \\
\color{cyan}Qwen2.5-VL-3B     & 53.87 & 54.23 & 61.84 & 32.69 & 52.94 & 62.47 & 56.23 & 59.64 & 54.24 \\
\color{purple}Qwen2.5-VL-7B     & 60.44 & 58.44 & 73.99 & 30.66 & 62.48 & 67.30 & 61.20 & 67.84 & 60.29 \\
Qwen2.5-VL-72B    & 66.18 & 68.74 & 77.59 & 49.81 & 69.75 & 71.04 & 69.22 & 69.37 & 67.71 \\
LLaMA Adapter v2  & 21.41 & 26.63 & 46.44 & 34.05 & 51.76 & 50.74 & 33.00 & 38.66 & 37.83 \\
LLaVA             & 17.73 & 26.72 & 30.70 & 18.66 & 49.74 & 47.11 & 33.73 & 28.87 & 31.66 \\
InternVL2         & 40.20 & 58.10 & 57.90 & 49.10 & 51.90 & 53.20 & 59.10 & 64.00 & 54.19 \\
InstructBLIP      & 28.72 & 33.15 & 61.04 & 41.25 & 62.22 & 50.31 & 42.59 & 46.29 & 45.70 \\
BLIP-2            & 56.74 & 41.32 & 67.58 & 37.27 & 40.65 & 46.24 & 68.08 & 50.40 & 51.04 \\
MiniGPT-4         & 22.81 & 27.48 & 38.30 & 25.50 & 40.25 & 38.33 & 31.40 & 36.23 & 32.54 \\
\color{brown}Phi-3.5-vision & 47.59 & 35.49 & 57.40 & 37.37 & 39.97 & 44.63 & 41.51 & 46.40 & 43.80 \\
\color{blue}Gemma-3-4B & 30.85 & 26.48 & 29.41 & 26.23 & 31.10 & 29.60 & 27.25 & 35.15 & 29.51 \\
\hline

\multicolumn{10}{c}{\textbf{Zero-shot Medical VLMs}} \\
\hline
RadFM             & 27.56 & 24.06 & 30.95 & 16.57 & 39.21 & 36.89 & 32.80 & 27.97 & 29.50 \\
LLaVA-Med         & 18.69 & 27.47 & 30.68 & 29.88 & 44.95 & 39.03 & 34.61 & 33.29 & 32.33 \\
MedVInT           & 40.74 & 43.10 & 55.10 & 41.26 & 29.11 & 31.84 & 23.26 & 32.00 & 37.05 \\
Med-Flamingo      & 38.47 & 40.56 & 30.34 & 24.64 & 32.43 & 30.12 & 26.51 & 19.93 & 30.38 \\
HealthGPT         & 35.50 & 78.50 & 81.90 & 51.40 & 64.90 & 54.60 & 89.30 & 88.20 & 68.04 \\
HuatuoGPT-Vision  & 35.30 & 40.40 & 41.50 & 60.10 & 53.10 & 51.40 & 59.30 & 62.30 & 50.43 \\
\hline

\multicolumn{10}{c}{\textbf{Fine-tuned VLMs}} \\
\hline
\color{Orange}Qwen2-VL-2B (SFT)  & 51.74 & 52.83 & 65.57 & 47.65 & 51.91 & 52.26 & 53.99 & 56.58 & 54.07 \\
\color{Orange}Qwen2-VL-2B (GRPO) & 48.80 & 68.70 & 60.30 & 54.40 & 51.90 & 49.30 & 61.80 & 51.20 & 55.80 \\
\color{cyan}Qwen2.5-VL-3B (SFT)  & 56.06 & 60.81 & 69.23 & 41.77 & 60.11 & 69.19 & 63.95 & 65.66 & 60.85 \\
\color{cyan}Qwen2.5-VL-3B (GRPO) & 69.89 & 65.90 & 77.80 & 43.91 & 61.50 & 67.70 & 79.30 & 62.90 & 66.11 \\
\hline

\multicolumn{10}{c}{\textbf{Neural Thicket-based Ensemble (Baseline)}} \\
\hline
\color{Orange}Qwen2-VL-2B     & 48.24 & 49.76 & 58.65 & 46.28 & 52.82 & 55.53 & 53.91 & 57.64 & 52.85 \\
\color{cyan}Qwen2.5-VL-3B     & 61.05 & 62.39 & 71.89 & 35.54 & 53.52 & 57.74 & 58.96 & 57.03 & 57.48 \\
\color{purple}Qwen2.5-VL-7B   & 61.61 & 53.50 & 71.52 & 34.67 & 53.60 & 59.02 & 51.42 & 64.86 & 56.27 \\
\color{brown}Phi-3.5-vision  & 51.38 & 39.23 & 63.47 & 46.19 & 49.46 & 54.64 & 50.12 & 52.07 & 50.82 \\
\color{blue}Gemma-3-4B        & 32.84 & 30.61 & 43.27 & 37.66 & 31.55 & 40.88 & 31.54 & 35.52 & 35.48 \\
\hline

\multicolumn{10}{c}{\textbf{Proposed SWOGS}} \\
\hline
\color{Orange}Qwen2-VL-2B     & 53.87 & 57.61 & 75.54 & 51.64 & 62.94 & 74.13 & 68.04 & 67.48 & 63.91 \\
\color{cyan}Qwen2.5-VL-3B     & 62.91 & 66.64 & 79.44 & 37.27 & 61.94 & 79.78 & 76.30 & 59.91 & 65.31 \\
\color{purple}Qwen2.5-VL-7B   & 72.97 & 57.39 & 75.67 & 37.32 & 60.80 & 71.22 & 60.85 & 68.74 & 63.12 \\
\color{brown}Phi-3.5-vision  & 52.80 & 40.01 & 64.66 & 48.19 & 56.81 & 56.35 & 51.35 & 55.86 & 52.30 \\
\color{blue}Gemma-3-4B        & 41.82 & 49.50 & 51.22 & 45.85 & 36.22 & 53.37 & 57.31 & 55.95 & 48.91 \\
\hline
\end{tabular}%
}
\end{table}
\subsection{Datasets, Baselines and Backbone Models}
We use the VQA data from the open-access subset of the OmniMedVQA benchmark~\cite{hu2024omnimedvqa}, which contains 82,059 images and 88,995 visual question answering triplets. OmniMedVQA spans 42 datasets and eight imaging modalities: CT (15,808), MRI (31,877), X-ray (7,916), ultrasound (10,991), dermoscopy (6,679), fundus imaging (5,398), OCT (4,646), and microscopy (5,680). The benchmark is further organized into five question categories: Anatomy Identification (16,448), Disease Diagnosis (55,387), Lesion Grading (2,098), Modality Recognition (11,565), and Other Biological Attributes (3,498). We partition the data into train/test sets using an 80/20 split. See Fig. 4 in Suppl.

In Tab. 1, we compare SWOGS against 29 baselines categorized into 4 groups: First, we evaluate 14 zero-shot general VLMs, including Qwen, LLaMA, Phi, and Gemma families, to provide a measure of how well general pretrained vision-language representations transfer to medical imaging tasks without task-specific adaptation. Second, we include 6 zero-shot medical VLMs, including RadFM, LLaVA-Med, MedVInT, Med-Flamingo, HealthGPT, and HuatuoGPT-Vision, to test whether medical-domain pretraining alone is sufficient for the heterogeneous set of imaging tasks considered in our benchmark. Third, we compare against supervised and reinforcement-learning-based post-training baselines to represent conventional task adaptation strategies that update model behaviour directly using labelled data. Finally, we compare against the latest work on Neural Thicket-based ensemble \cite{gan2026neuralthickets}, which searches the local neighbourhood around a pretrained model by sampling perturbations and retaining high-performing variants. This baseline is particularly relevant because, like SWOGS, it treats adaptation as local specialist discovery around pretrained weights, but unlike SWOGS, it does not use sample-wise optimisation geometry to guide the search.
\subsection{Data and computational budgets}
SWOGS requires only 100 fit examples for geometric mode discovery
and 200 disjoint support examples for candidate selection
per modality. It evaluates $C=50$ candidates and retains
at most ten specialists, considering $K\in\{1,3,5,10\}$.
In comparison, the main Neural Thicket baseline evaluates
$C=500$ randomly perturbed candidates on the same
200-example support set and considers ensemble sizes
up to $K=50$. Here, $C$ denotes the discovery-stage
candidate population, whereas $K$ denotes the number
of models used at inference.
SFT and GRPO instead perform iterative optimisation
over the full training partition. SWOGS constructs
specialist directions exclusively from restricted
gradients evaluated at the unchanged pretrained anchor,
without per-sample optimiser updates.

\subsection{Main Results on Medical Imaging Modalities}
Table~\ref{tab:main_results_full} reports the performance of all methods across eight medical imaging modalities. Overall, SWOGS provides strong and consistent improvements over the corresponding Neural Thicket-based ensemble baselines across all five evaluated backbones. For Qwen2-VL-2B, SWOGS improves the overall accuracy from 52.85\% to 63.91\%. The gains are especially large for X-Ray, fundus, and OCT, where SWOGS improves over Neural Thicket by 16.89\%, 18.60\%, and 14.13\%, respectively. This indicates that geometry-guided specialist discovery can identify substantially stronger local variants than unguided perturbation search. The same trend is observed for Qwen2.5-VL-3B, where SWOGS improves the overall accuracy from 57.48\% to 65.31\% and for Qwen2.5-VL-7B, where SWOGS improves the overall score from 56.27\% to 63.12\%. SWOGS also improves smaller or less specialised backbones: Gemma-3-4B improves from 35.48\% to 48.91\%, suggesting that SWOGS is especially useful when the base model has weak zero-shot medical imaging performance, because local geometry can expose task-supported directions that are not accessible through zero-shot prompting alone.
Compared with post-training baselines, SWOGS is also competitive. Qwen2-VL-2B with SWOGS reaches 63.91\% overall accuracy, outperforming both Qwen2-VL-2B SFT at 54.07\% and Qwen2-VL-2B GRPO at 55.80\%. Similarly, Qwen2.5-VL-3B with SWOGS achieves 65.31\%, outperforming Qwen2.5-VL-3B SFT at 60.85\% and approaching the GRPO result of 66.11\%. These results suggest that SWOGS can obtain strong task specialisation without relying on conventional full post-training.


These results support the central hypothesis of SWOGS: exploiting recurring modes in sample-wise loss geometry enables more efficient specialist discovery than random local exploration, yielding compact high-performing variants that improve adaptation across modalities and backbones relative to baselines.
\textbf{See Suppl. \S C \& D for experimental settings, \S E for ablation studies, \S G for more detailed results, \S H for visualization/qualitative analysis.}

\subsection{Cardiac-MRI-VQA: A New Domain-Specific Benchmark for Specialist Discovery}
\textbf{Dataset:} To further evaluate whether SWOGS generalises beyond broad multimodal medical VQA benchmarks, we curate a highly domain-specific benchmark, \textbf{Cardiac-MRI-VQA}, the first visual question answering dataset dedicated to cardiac MRI. The dataset contains 1,978 multiple-choice VQA triplets based on images from two public cardiac MRI cohorts: ACDC~\cite{bernard2018deep} and EMIDEC~\cite{lalande2020emidec}. Cardiac-MRI-VQA covers two clinically dominant cardiac MRI sequences: cine balanced steady-state free precession (bSSFP) frames at end-diastole and end-systole, and late gadolinium enhancement (LGE) short-axis acquisitions at basal, mid, and apical slice levels. This design provides broad coverage across imaging appearance, cardiac phase, anatomical slice level, and pathology.
\begin{table}[t]
\centering
\caption{Comparison on Cardiac-MRI-VQA}
\label{tab:cardiac-combined}
\footnotesize
\setlength{\tabcolsep}{4pt}
\renewcommand{\arraystretch}{0.92}
\begin{tabular}{lccc}
\hline
\textbf{Model} & \textbf{ACDC} & \textbf{EMIDEC} & \textbf{Overall} \\
\hline
\multicolumn{4}{l}{\emph{\textbf{Zero-shot open-weight VLMs}}} \\ 
\hline
Llama-3.2-11B-V        & 52.50 & 45.58 & 50.64 \\
Llama-4-Scout-17B      & 51.50 & 44.90 & 49.73 \\
Llama-4-Maverick-17B   & 59.75 & 48.30 & 56.67 \\
Qwen2-VL-2B            & 45.50 & 23.13 & 39.49 \\
Qwen2.5-VL-3B          & 43.50 & 56.46 & 46.98 \\
Qwen2.5-VL-7B          & 53.00 & 46.26 & 51.19 \\
Qwen3-VL-235B          & 59.75 & 54.42 & 58.32 \\
Gemma-3-4B             & 51.25 & 31.97 & 46.07 \\
Gemma-3-12B            & 57.50 & 29.93 & 50.09 \\
Gemma-3-27B            & 54.25 & 26.53 & 46.80 \\
Mistral-Small-3.2-24B & 52.00 & 44.90 & 49.73 \\
\hline
\multicolumn{4}{l}{\emph{\textbf{Neural Thicket baseline}}} \\ 
\hline
Qwen2-VL-2B            & 55.50 & 36.05 & 50.27 \\
Qwen2.5-VL-3B            & 51.50    & 57.14   & 53.02    \\
Qwen2.5-VL-7B        & 53.00    & 51.70   & 52.65 \\
\hline
\multicolumn{4}{l}{\emph{\textbf{SWOGS proposed}}} \\ 
\hline
Qwen2-VL-2B            & \textbf{58.00} & \textbf{45.58} & \textbf{54.66} \\
Qwen2.5-VL-3B          & \textbf{55.50} & \textbf{59.86} & \textbf{56.67} \\
Qwen2.5-VL-7B          & \textbf{58.75}    &  \textbf{56.46}   & \textbf{58.13}    \\ 
\hline
\end{tabular}
\end{table}
The questions span five categories: (i) \emph{disease / diagnosis}, covering diagnostic targets such as dilated cardiomyopathy, hypertrophic cardiomyopathy, acute and chronic myocardial infarction, myocarditis, cardiac amyloidosis, and sarcoidosis; (ii) \emph{modality / sequence}, evaluating whether models can distinguish cardiac MRI from CT, X-ray, ECG, and ultrasound, as well as identify cine, LGE, and phase-contrast sequences; (iii) \emph{cardiac phase}, focusing on end-diastole, end-systole, and mid-systole; (iv) \emph{anatomy / view}, including chamber, septum, apex, and short-axis versus long-axis plane identification; and (v) \emph{other imaging findings}, covering scar localisation, basal/mid/apical slice-level identification, and structured imaging findings. All samples are verified by clinical experts. \textbf{See Suppl. \S F for more dataset details.}

\textbf{Results:}
Table~\ref{tab:cardiac-combined} reports results on Cardiac-MRI-VQA across ACDC and EMIDEC subsets. Among zero-shot models, Qwen3-VL-235B performs best overall at 58.32\%, followed by Llama-4-Maverick-17B at 56.67\%. The variation across sub-datasets, such as stronger EMIDEC performance for Qwen2.5-VL-3B and stronger ACDC performance for Gemma models, indicates that the benchmark is not saturated by general-purpose VLM capability and requires handling the distinct visual characteristics of cine bSSFP and LGE cardiac MRI.

SWOGS consistently improves over the Neural Thicket baseline across all Qwen backbones. It raises Qwen2-VL-2B from 50.27\% to 54.66\%, Qwen2.5-VL-3B from 53.02\% to 56.67\%, and Qwen2.5-VL-7B from 52.65\% to 58.13\% overall. Notably, SWOGS with Qwen2.5-VL-7B nearly matches the much larger zero-shot Qwen3-VL-235B, suggesting that geometry-guided specialist discovery can substantially improve compact VLMs on domain-specific cardiac MRI reasoning tasks.
\subsection{Benefits of Geometry-Guided Discovery}
\label{sec:geometry_ablation}
To distinguish geometric mode discovery from the effects of
candidate population size and support-set selection, we
conduct controlled, budget-matched experiments (Table~
\ref{tab:budget_ablation}). We compare SWOGS against
Neural Thicket (NT) and a random-gradient control that
constructs specialist directions from uniformly selected
fit examples without signature clustering. All methods
with $C=50$ use the same support data, candidate budget,
retained ensemble size, and inference protocol.
\begin{table}[t]
\centering
\caption{\textbf{Budget-matched specialist discovery.}
Accuracy (\%) across four backbone--modality settings.
$C$ denotes the number of evaluated candidates.
Results are means over five runs.}
\label{tab:budget_ablation}
\scriptsize
\setlength{\tabcolsep}{3pt}
\renewcommand{\arraystretch}{1.08}
\resizebox{\columnwidth}{!}{%
\begin{tabular}{@{}llcccc@{}}
\toprule
\textbf{Modality} & \textbf{Backbone}
& \textbf{NT-1000} & \textbf{NT-50}
& \textbf{Rand.-50} & \textbf{SWOGS-50} \\
\midrule
Fundus & Qwen2-2B & 55.53 & 43.21 & 61.24 & \textbf{74.13} \\
Fundus & Gemma-4B & 40.88 & 33.97 & 42.16 & \textbf{53.37} \\
CT & Qwen2-2B & 48.24 & 45.73 & 47.11 & \textbf{53.87} \\
CT & Gemma-4B & 32.84 & 28.86 & 33.68 & \textbf{41.82} \\
\bottomrule
\end{tabular}%
}
\end{table}
SWOGS with only 50 candidates outperforms NT with
1,000 candidates by 5.63--18.60\%,
averaging an 11.43\% improvement despite a
20-fold smaller search population. Under the matched
$C=50$ budget, random-gradient directions already
improve over NT by 8.11\% on average, confirming
the benefit of downstream gradient information.
However, SWOGS achieves a further 9.75\% gain
over random-gradient selection. Because support-set
selection and candidate budgets are controlled, these
results isolate the contribution of recurring geometric
mode discovery beyond supervised direction sampling
and candidate ranking.
\subsection{Sensitivity to Geometric Representations}
\label{sec:geometry_sensitivity}
We further examine whether tensor-level signatures
preserve sufficient information for mode discovery
and whether curvature correction materially changes
the discovered specialists. Experiments use
Qwen2-VL-2B across five imaging modalities, with
five independent runs.

Clustering full restricted gradients achieves 62.46\%
mean accuracy, compared with 62.07\% using the
proposed tensor-level signatures and 61.63\% using
1,000-dimensional random-projected gradients.
Thus, the proposed signatures incur only a
0.39\% reduction relative to full gradients
while compressing the representation from
$|\mathcal{S}|$ coordinates to three statistics
per editable tensor block.

We also compare first-order anchor-gradient probes
against curvature-corrected probes constructed using
a diagonal empirical-Fisher approximation. Their
mean accuracies are 62.07\% and 62.10\%,
respectively. The resulting mode structures exhibit
a mean pairwise-distance Spearman correlation of
0.73 and adjusted Rand index of 0.62. These
findings indicate that first-order information
captures substantial task-relevant mode structure,
without requiring explicit second-order optimisation.

Finally, replacing spherical $k$-means with
cosine-distance agglomerative clustering reduces
mean accuracy by less than 0.2\% across
Fundus, CT, and X-Ray, whereas random representative
selection decreases it by 5.98\%.
Together, these ablations support the importance
of geometry-guided representative discovery rather
than dependence on a particular clustering algorithm.
Additional signature-component analyses are
provided in the Suppl.
\subsection{Generalisation Beyond Medical VQA}
\label{sec:beyond_medical_vqa}
Although our primary evaluation considers medical
multiple-choice VQA, SWOGS requires only a
differentiable sample-wise loss, a pretrained
anchor, and an editable parameter subspace.
We therefore evaluate its applicability to
12 additional benchmarks covering open-ended
medical QA, radiology report generation,
general-domain visual reasoning, and text-only
mathematical reasoning.

For image-based tasks, we use a 7B Qwen
vision-language backbone; for mathematical
reasoning, we use its corresponding text-only
instruction-tuned backbone without a vision
encoder. All experiments use five independent
runs, with ensemble size $K$ selected using
validation data before test evaluation.

\begin{table}[t]
\centering
\caption{\textbf{Generalisation beyond medical MCQ-VQA.}
EM: exact match; SA: soft accuracy; RL: ROUGE-L. Acc: accuracy.}
\label{tab:swogs_generalisation}
\fontsize{6.8}{7.6}\selectfont
\setlength{\tabcolsep}{2pt}
\renewcommand{\arraystretch}{0.88}
\resizebox{0.95\columnwidth}{!}{%
\begin{tabular}{@{}llcccc@{}}
\toprule
\textbf{Benchmark} & \textbf{Metric}
& \textbf{Base} & \textbf{NT}
& \textbf{SWOGS} & $\boldsymbol{K}$ \\
\midrule
\multicolumn{6}{@{}l}{\textit{Medical QA}}\\[-1pt]
PSI-AVA       & EM   & 41.60 & 43.60 & \textbf{47.20} & 10 \\
VQA-RAD       & EM   & 46.00 & 48.30 & \textbf{51.50} & 5 \\
PitVQA        & EM   & 42.40 & 44.40 & \textbf{48.80} & 5 \\ \hline
\multicolumn{6}{@{}l}{\textit{Report generation}}\\[-1pt]
IU-Xray       & RL   & 39.63 & 40.02 & \textbf{43.61} & 5 \\ \hline
\multicolumn{6}{@{}l}{\textit{Visual reasoning}}\\[-1pt]
GQA           & EM   & 43.60 & 45.60 & \textbf{48.27} & 3 \\
VizWiz        & SA   & 71.44 & 74.20 & \textbf{77.64} & 3 \\
VQAv2         & SA   & 80.32 & 82.06 & \textbf{85.38} & 3 \\
MathVista     & Acc. & 63.57 & 65.00 & \textbf{69.70} & 3 \\
OK-VQA        & SA   & 61.20 & 65.20 & \textbf{68.05} & 3 \\ \hline
\multicolumn{6}{@{}l}{\textit{Text-only mathematics}}\\[-1pt]
OlympiadBench & Acc. & 41.47 & 43.41 & \textbf{48.88} & 10 \\
MATH-500      & Acc. & 73.67 & 74.33 & \textbf{79.00} & 3 \\
GSM8K         & Acc. & 88.40 & 91.20 & \textbf{93.60} & 3 \\
\bottomrule
\end{tabular}%
}
\end{table}

As shown in Table~\ref{tab:swogs_generalisation},
SWOGS outperforms Neural Thicket on all
12 benchmarks, with improvements ranging from
2.40 to 5.47 percentage points. Gains extend
beyond classification-style answering to
free-form medical responses, radiology report
generation, general visual reasoning, and
text-only mathematical tasks. Most benchmarks
achieve their strongest results with compact
ensembles of three or five specialists.
Importantly, the text-only results demonstrate
that geometry-guided specialist discovery is
not restricted to VLM architectures.

%% file: sec/6_conclusion.tex
\section{Discussion and Conclusion}
Our findings support a geometric view of local specialisation: effective specialists can be discovered by exploiting recurring structures in the sample-wise loss landscape rather than relying on unguided random perturbations. SWOGS reframes specialist discovery as a data-supported mode discovery and quantisation problem, using first-order gradient signatures to identify recurring modes and representative gradients to construct targeted specialist directions. This enables compact specialist sets without extensive candidate exploration, conventional full fine-tuning, or large inference-time ensembles.

Across 44 medical VQA datasets spanning eight imaging modalities and five VLM backbones, alongside 12 additional benchmarks covering open-ended medical QA, radiology report generation, general visual reasoning, and text-only mathematics, SWOGS consistently outperforms unguided perturbation baselines. Budget-matched comparisons demonstrate the benefits of geometric mode discovery over random gradient selection, while ablations establish robustness to signature compression, curvature approximation, and clustering choices. These findings highlight the broader applicability of sample-wise optimisation geometry beyond medical imaging and establish a promising direction for efficient, data-supported model adaptation, motivating future research into adaptive specialist selection, resource-efficient deployment, and privacy-aware adaptation.

\section*{LLM Usage Statement}
OpenAI's ChatGPT was used to assist with language editing,
clarity, and organisation of selected sections of the manuscript.
Anthropic's Claude was used to assist with code development
and debugging. All scientific contributions, experimental
results, analyses, and conclusions were independently developed,
reviewed, and verified by the authors.

%% file: sec/X_suppl.tex
\clearpage
\maketitlesupplementary

\appendix
\input{supp/A_proofs}
\input{supp/B_pseudocode}
\input{supp/C_implementation}
\input{supp/D_hyperparameters}
\input{supp/E_ablations}
\floatbreak
\input{supp/F_datasets}
\floatbreak
\input{supp/G_detailed_results}
\floatbreak
\input{supp/H_qualitative}

%% file: supp/A_proofs.tex
\section{Proofs for Section~\ref{sec:sample_wise_geometry}}
\subsection{Proof of Proposition~\ref{prop:first_order_representation}}
\label{app:proof_first_order_representation}

\begin{proof}
Since \(\Delta_i^\star\) solves the constrained local problem
\begin{equation}
    \min_{\Delta\in S} L_i(\Delta)
    \qquad
    \text{subject to}
    \qquad
    \|\Delta\|_2^2\leq \rho^2 ,
    \label{eq:proof_local_problem}
\end{equation}
the Karush--Kuhn--Tucker conditions imply that there exists \(\lambda_i\geq 0\) such that
\begin{equation}
    \nabla_\Delta L_i(\Delta_i^\star)
    +
    \lambda_i\Delta_i^\star
    =
    0,
    \qquad
    \lambda_i(\|\Delta_i^\star\|_2^2-\rho^2)=0 .
    \label{eq:proof_kkt}
\end{equation}
Here we use the equivalent Lagrangian convention
\begin{equation}
    L_i(\Delta)
    +
    \frac{\lambda_i}{2}
    \bigl(\|\Delta\|_2^2-\rho^2\bigr),
    \label{eq:proof_lagrangian_convention}
\end{equation}
so that the stationarity term is \(\lambda_i\Delta_i^\star\).

By the fundamental theorem of calculus,
\begin{align}
    \nabla_\Delta L_i(\Delta_i^\star)
    -
    \nabla_\Delta L_i(0)
    &=
    \int_0^1
    \frac{d}{dt}
    \nabla_\Delta L_i(t\Delta_i^\star)
    \,dt
    \nonumber\\
    &=
    \int_0^1
    H_i(t\Delta_i^\star)\Delta_i^\star
    \,dt
    \nonumber\\
    &=
    \bar H_i\Delta_i^\star .
    \label{eq:proof_ftc}
\end{align}
Since \(g_i=\nabla_\Delta L_i(0)\), equation~\eqref{eq:proof_ftc} gives
\begin{equation}
    \nabla_\Delta L_i(\Delta_i^\star)
    =
    g_i+\bar H_i\Delta_i^\star .
    \label{eq:proof_gradient_at_optimum}
\end{equation}
Substituting equation~\eqref{eq:proof_gradient_at_optimum} into the KKT stationarity condition~\eqref{eq:proof_kkt} yields
\begin{equation}
    g_i+\bar H_i\Delta_i^\star+\lambda_i\Delta_i^\star=0,
    \label{eq:proof_stationarity_substituted}
\end{equation}
which is equivalent to
\begin{equation}
    g_i+(\bar H_i+\lambda_i I)\Delta_i^\star=0 .
    \label{eq:proof_linear_system}
\end{equation}
If \(\bar H_i+\lambda_i I\) is invertible, rearranging equation~\eqref{eq:proof_linear_system} gives
\begin{equation}
    \Delta_i^\star
    =
    -(\bar H_i+\lambda_i I)^{-1}g_i .
    \label{eq:proof_inverse_solution}
\end{equation}
Finally, if the trust-region constraint is inactive, then
\begin{equation}
    \|\Delta_i^\star\|_2<\rho .
    \label{eq:proof_inactive_constraint}
\end{equation}
By complementary slackness in equation~\eqref{eq:proof_kkt}, this implies \(\lambda_i=0\). 
Substituting \(\lambda_i=0\) into equation~\eqref{eq:proof_inverse_solution} gives
\begin{equation}
    \Delta_i^\star
    =
    -\bar H_i^{-1}g_i .
    \label{eq:proof_inactive_solution}
\end{equation}
This proves the proposition.
\end{proof}

\subsection{Proof of Theorem~\ref{thm:landscape_quantisation}}
\label{app:proof_landscape_quantisation}

\begin{proof}
Under the shared-curvature quadratic model,
\begin{equation}
    Q_i(\Delta)
    =
    L_i(0)
    +
    g_i^\top\Delta
    +
    \frac{1}{2}\Delta^\top H\Delta .
    \label{eq:proof_quadratic_model}
\end{equation}
Since the trust-region constraint is inactive in this model,
\begin{equation}
    \Delta_i^\star
    =
    -H^{-1}g_i,
    \qquad
    \text{equivalently}
    \qquad
    g_i=-H\Delta_i^\star .
    \label{eq:proof_quadratic_optimum}
\end{equation}
Substituting \(g_i=-H\Delta_i^\star\) into Eq.~\eqref{eq:proof_quadratic_model} gives
\begin{equation}
    Q_i(\Delta)
    =
    L_i(0)
    -
    (\Delta_i^\star)^\top H\Delta
    +
    \frac{1}{2}\Delta^\top H\Delta .
    \label{eq:proof_q_delta}
\end{equation}
Evaluating at \(\Delta_i^\star\),
\begin{equation}
    Q_i(\Delta_i^\star)
    =
    L_i(0)
    -
    \frac{1}{2}
    (\Delta_i^\star)^\top H\Delta_i^\star .
    \label{eq:proof_q_optimum}
\end{equation}
Subtracting Eq.~\eqref{eq:proof_q_optimum} from Eq.~\eqref{eq:proof_q_delta}, we obtain
\begin{align}
    Q_i(\Delta)-Q_i(\Delta_i^\star)
    &=
    \frac{1}{2}\Delta^\top H\Delta
    -
    (\Delta_i^\star)^\top H\Delta
    \nonumber\\
    &\qquad
    +
    \frac{1}{2}(\Delta_i^\star)^\top H\Delta_i^\star
    \nonumber\\
    &=
    \frac{1}{2}
    (\Delta-\Delta_i^\star)^\top
    H
    (\Delta-\Delta_i^\star)
    \nonumber\\
    &=
    \frac{1}{2}
    \|\Delta-\Delta_i^\star\|_H^2 .
    \label{eq:proof_excess_identity}
\end{align}
This proves Eq.~\eqref{eq:quadratic_excess_identity}.

Applying Eq.~\eqref{eq:proof_excess_identity} to each term in the specialist cover objective gives
\begin{align}
    &\widehat J_K^Q(\Delta_1,\ldots,\Delta_K)
    \nonumber\\
    &\quad=
    \frac{1}{n}
    \sum_{i=1}^n
    \min_{k\in[K]}
    Q_i(\Delta_k)
    \nonumber\\
    &\quad=
    \frac{1}{n}
    \sum_{i=1}^n
    \left[
    Q_i(\Delta_i^\star)
    +
    \frac{1}{2}
    \min_{k\in[K]}
    \|\Delta_k-\Delta_i^\star\|_H^2
    \right]
    \nonumber\\
    &\quad=
    \frac{1}{n}\sum_{i=1}^n Q_i(\Delta_i^\star)
    +
    \frac{1}{2n}
    \sum_{i=1}^n
    \min_{k\in[K]}
    \|\Delta_k-\Delta_i^\star\|_H^2 .
    \label{eq:proof_cover_identity}
\end{align}
This proves Eq.~\eqref{eq:cover_quantisation_identity}. Since the first term in Eq.~\eqref{eq:proof_cover_identity} is independent of the specialists, minimising \(\widehat J_K^Q\) is equivalent to minimising
\begin{equation}
    \sum_{i=1}^n
    \min_{k\in[K]}
    \|\Delta_k-\Delta_i^\star\|_H^2 ,
    \label{eq:proof_quantisation_objective}
\end{equation}
which is precisely \(K\)-point vector quantisation of \(\mathcal M_n=(\Delta_i^\star)_{i=1}^n\) in the Hessian metric. This proves the theorem.

For completeness, we also give the equivalent partition form. Let \(\mathfrak P_{\le K}([n])\) denote the set of partitions of \(\{1,\ldots,n\}\) into at most \(K\) nonempty blocks. For a nonempty block \(C\), define
\begin{equation}
    \mu_C
    :=
    \frac{1}{|C|}
    \sum_{i\in C}
    \Delta_i^\star .
    \label{eq:cluster_mean}
\end{equation}
For a fixed block \(C\), the representative \(\Delta\) minimises
\begin{equation}
    F_C(\Delta)
    :=
    \sum_{i\in C}
    \|\Delta-\Delta_i^\star\|_H^2 .
    \label{eq:proof_cluster_objective}
\end{equation}
Taking the gradient with respect to \(\Delta\),
\begin{equation}
    \nabla_\Delta F_C(\Delta)
    =
    2\sum_{i\in C}H(\Delta-\Delta_i^\star).
    \label{eq:proof_cluster_gradient}
\end{equation}
Setting Eq.~\eqref{eq:proof_cluster_gradient} to zero gives
\begin{equation}
    H
    \left(
    |C|\Delta-\sum_{i\in C}\Delta_i^\star
    \right)
    =
    0 .
    \label{eq:proof_cluster_stationarity}
\end{equation}
Since \(H\succ0\) on \(S\), it is invertible on \(S\), and therefore
\begin{equation}
    \Delta
    =
    \frac{1}{|C|}
    \sum_{i\in C}\Delta_i^\star
    =
    \mu_C .
    \label{eq:proof_cluster_mean}
\end{equation}
Thus the optimal representative of a fixed block is its arithmetic mean in parameter space.

Any choice of \(K\) specialists induces a partition of the samples into at most \(K\) nonempty blocks by assigning each sample to a nearest specialist in the \(H\)-metric, with arbitrary tie-breaking. Conversely, any such partition can be represented by choosing the block means as specialists. Therefore,
\begin{equation}
\begin{aligned}
    &\min_{\Delta_1,\ldots,\Delta_K\in S}
    \widehat J_K^Q(\Delta_1,\ldots,\Delta_K)
    =
    \frac{1}{n}\sum_{i=1}^n Q_i(\Delta_i^\star)
    \\
    &\qquad
    +
    \frac{1}{2n}
    \min_{\mathcal C\in\mathfrak P_{\le K}([n])}
    \sum_{C\in\mathcal C}
    \sum_{i\in C}
    \|\Delta_i^\star-\mu_C\|_H^2 .
\end{aligned}
    \label{eq:optimal_quantisation_partition}
\end{equation}
This is the partition form of the same Hessian-metric quantisation objective.
\end{proof}

\subsection{Proof of Proposition~\ref{prop:gradient_geometry_shared_curvature}}
\label{app:proof_gradient_geometry_shared_curvature}

\begin{proof}
Under the shared-curvature quadratic model with inactive trust-region constraint,
\begin{equation}
    \Delta_i^\star
    =
    -H^{-1}g_i,
    \qquad
    \Delta_j^\star
    =
    -H^{-1}g_j .
    \label{eq:proof_shared_curvature_optima}
\end{equation}
Equivalently,
\begin{equation}
    g_i
    =
    -H\Delta_i^\star,
    \qquad
    g_j
    =
    -H\Delta_j^\star .
    \label{eq:proof_gradient_optimum_relation}
\end{equation}
Let
\begin{equation}
    \delta_{ij}
    :=
    \Delta_i^\star-\Delta_j^\star .
    \label{eq:proof_delta_ij}
\end{equation}
Subtracting the two identities in Eq.~\eqref{eq:proof_gradient_optimum_relation} gives
\begin{equation}
    g_i-g_j
    =
    -H\delta_{ij}.
    \label{eq:proof_gradient_difference}
\end{equation}
Therefore,
\begin{equation}
    \|g_i-g_j\|_2^2
    =
    \|H\delta_{ij}\|_2^2
    =
    \delta_{ij}^\top H^2\delta_{ij}.
    \label{eq:proof_gradient_distance}
\end{equation}
Since \(\mu I\preceq H\preceq L I\), every eigenvalue \(\lambda\) of \(H\) on \(S\) satisfies \(\mu\leq \lambda\leq L\). 
Hence
\begin{equation}
    \mu H
    \preceq
    H^2
    \preceq
    L H .
    \label{eq:proof_h_squared_bounds}
\end{equation}
Applying Eq.~\eqref{eq:proof_h_squared_bounds} to \(\delta_{ij}\) yields
\begin{equation}
    \mu\,\delta_{ij}^\top H\delta_{ij}
    \leq
    \delta_{ij}^\top H^2\delta_{ij}
    \leq
    L\,\delta_{ij}^\top H\delta_{ij}.
    \label{eq:proof_distance_bounds_squared}
\end{equation}
By definition of the \(H\)-norm,
\begin{equation}
    \|\delta_{ij}\|_H^2
    =
    \delta_{ij}^\top H\delta_{ij}.
    \label{eq:proof_h_norm_delta}
\end{equation}
Combining Eqs.~\eqref{eq:proof_gradient_distance}, \eqref{eq:proof_distance_bounds_squared}, and \eqref{eq:proof_h_norm_delta}, we obtain
\begin{equation}
    \mu
    \|\delta_{ij}\|_H^2
    \leq
    \|g_i-g_j\|_2^2
    \leq
    L
    \|\delta_{ij}\|_H^2 .
    \label{eq:proof_gradient_geometry_squared}
\end{equation}
Taking square roots gives
\begin{equation}
    \sqrt{\mu}
    \|\Delta_i^\star-\Delta_j^\star\|_H
    \leq
    \|g_i-g_j\|_2
    \leq
    \sqrt{L}
    \|\Delta_i^\star-\Delta_j^\star\|_H .
    \label{eq:proof_gradient_geometry_final}
\end{equation}
This proves the proposition.
\end{proof}

\subsection{Proof of Theorem~\ref{thm:signature_transfer}}
\label{app:proof_signature_transfer}

\begin{proof}
We use the within-cluster sum-of-squares identity. 
For any finite set of vectors \(\{x_i\}_{i\in C}\) in a Hilbert space, with mean
\begin{equation}
    \bar x_C
    :=
    \frac{1}{|C|}
    \sum_{i\in C}x_i,
    \label{eq:proof_cluster_mean_general}
\end{equation}
we have
\begin{equation}
    \sum_{i\in C}
    \|x_i-\bar x_C\|^2
    =
    \frac{1}{2|C|}
    \sum_{i,j\in C}
    \|x_i-x_j\|^2 .
    \label{eq:proof_wcss_identity}
\end{equation}
This identity follows by expanding both sides.

Applying Eq.~\eqref{eq:proof_wcss_identity} to the signature vectors \(s_i\), for any cluster \(C\),
\begin{equation}
    \sum_{i\in C}
    \|s_i-\bar s_C\|_2^2
    =
    \frac{1}{2|C|}
    \sum_{i,j\in C}
    \|s_i-s_j\|_2^2 .
    \label{eq:proof_signature_wcss}
\end{equation}
By Assumption~\ref{ass:signature_geometry},
\begin{equation}
    \alpha^2
    \|\Delta_i^\star-\Delta_j^\star\|_H^2
    \leq
    \|s_i-s_j\|_2^2
    \leq
    \beta^2
    \|\Delta_i^\star-\Delta_j^\star\|_H^2 .
    \label{eq:proof_pairwise_distortion}
\end{equation}
Substituting Eq.~\eqref{eq:proof_pairwise_distortion} into Eq.~\eqref{eq:proof_signature_wcss} gives
\begin{align}
    \frac{\alpha^2}{2|C|}
    \sum_{i,j\in C}
    \|\Delta_i^\star-\Delta_j^\star\|_H^2
    &\leq
    \sum_{i\in C}
    \|s_i-\bar s_C\|_2^2
    \nonumber\\
    &\leq
    \frac{\beta^2}{2|C|}
    \sum_{i,j\in C}
    \|\Delta_i^\star-\Delta_j^\star\|_H^2 .
    \label{eq:proof_cluster_bounds_pairwise}
\end{align}

Now apply Eq.~\eqref{eq:proof_wcss_identity} in the Hilbert space induced by the inner product
\begin{equation}
    \langle u,v\rangle_H
    :=
    u^\top H v .
    \label{eq:proof_h_inner_product}
\end{equation}
For the same cluster \(C\), this gives
\begin{equation}
    \sum_{i\in C}
    \|\Delta_i^\star-\mu_C\|_H^2
    =
    \frac{1}{2|C|}
    \sum_{i,j\in C}
    \|\Delta_i^\star-\Delta_j^\star\|_H^2 .
    \label{eq:proof_h_wcss}
\end{equation}
Combining Eq.~\eqref{eq:proof_cluster_bounds_pairwise} with Eq.~\eqref{eq:proof_h_wcss}, we obtain
\begin{equation}
\begin{aligned}
    \alpha^2
    \sum_{i\in C}
    \|\Delta_i^\star-\mu_C\|_H^2
    &\leq
    \sum_{i\in C}
    \|s_i-\bar s_C\|_2^2
    \\
    &\leq
    \beta^2
    \sum_{i\in C}
    \|\Delta_i^\star-\mu_C\|_H^2 .
\end{aligned}
    \label{eq:proof_single_cluster_transfer}
\end{equation}
Summing Eq.~\eqref{eq:proof_single_cluster_transfer} over all clusters in \(\mathcal C\) yields
\begin{equation}
    \alpha^2 \Phi_H(\mathcal C)
    \leq
    \Phi_S(\mathcal C)
    \leq
    \beta^2 \Phi_H(\mathcal C),
    \label{eq:proof_partition_transfer}
\end{equation}
which proves Eq.~\eqref{eq:partition_cost_transfer}.

Now suppose 
\(\Phi_S(\widehat{\mathcal C})\leq
\kappa\min_{\mathcal C\in\mathfrak P_K([n])}\Phi_S(\mathcal C)\). 
Using Eq.~\eqref{eq:proof_partition_transfer},
\begin{align}
    \Phi_H(\widehat{\mathcal C})
    &\leq
    \alpha^{-2}
    \Phi_S(\widehat{\mathcal C})
    \nonumber\\
    &\leq
    \alpha^{-2}
    \kappa
    \min_{\mathcal C\in\mathfrak P_K([n])}
    \Phi_S(\mathcal C)
    \nonumber\\
    &\leq
    \alpha^{-2}
    \kappa
    \beta^2
    \min_{\mathcal C\in\mathfrak P_K([n])}
    \Phi_H(\mathcal C)
    \nonumber\\
    &=
    \kappa
    \left(\frac{\beta}{\alpha}\right)^2
    \min_{\mathcal C\in\mathfrak P_K([n])}
    \Phi_H(\mathcal C).
    \label{eq:proof_approximation_transfer}
\end{align}
This proves Eq.~\eqref{eq:hessian_approximation} and completes the proof.
\end{proof}

\subsection{Unguided local exploration and mode exposure}
\label{app:random_exploration_barrier_details}

This appendix formalises the contrast between unguided local exploration and sample-wise geometry-guided discovery. 
Unguided exploration must sample a useful region of the local neighbourhood, whereas geometry-guided discovery requires useful modes to appear in the fit split and remain visible in the surrogate geometry.

Let \(p=\dim(S)\), and define the local \(H\)-ball
\begin{equation}
    \Omega_R
    :=
    \{\Delta\in S:\|\Delta\|_H\leq R\}.
    \label{eq:hessian_ball}
\end{equation}
For a target specialist centre \(\mu\in S\) and tolerance \(\varepsilon>0\), define its \(\varepsilon\)-good region as
\begin{equation}
    G_\mu(\varepsilon)
    :=
    \{\Delta\in\Omega_R:\|\Delta-\mu\|_H\leq\varepsilon\}.
    \label{eq:epsilon_good_region}
\end{equation}
Under the quadratic interpretation of Theorem~\ref{thm:landscape_quantisation}, this region is a low-excess-loss neighbourhood of the specialist centre.

\begin{theorem}[Volume barrier for unguided exploration]
\label{thm:volume_barrier}
Let \(\Delta^{(1)},\ldots,\Delta^{(M)}\) be i.i.d. samples from the uniform distribution on \(\Omega_R\). 
Define
\begin{equation}
    v_\mu(\varepsilon)
    :=
    \frac{\operatorname{Vol}(G_\mu(\varepsilon))}
         {\operatorname{Vol}(\Omega_R)} .
    \label{eq:good_region_volume}
\end{equation}
Then
\begin{equation}
    \mathbb P
    \left(
    \exists m\leq M:\Delta^{(m)}\in G_\mu(\varepsilon)
    \right)
    =
    1-\bigl(1-v_\mu(\varepsilon)\bigr)^M .
    \label{eq:random_hit_probability_exact}
\end{equation}
Moreover,
\begin{equation}
    v_\mu(\varepsilon)
    \leq
    \left(\frac{\varepsilon}{R}\right)^p ,
    \label{eq:good_region_volume_bound}
\end{equation}
with equality whenever the \(H\)-ball of radius \(\varepsilon\) around \(\mu\) lies inside \(\Omega_R\). 
Consequently,
\begin{equation}
    \mathbb P
    \left(
    \exists m\leq M:\Delta^{(m)}\in G_\mu(\varepsilon)
    \right)
    \leq
    M
    \left(\frac{\varepsilon}{R}\right)^p .
    \label{eq:random_hit_probability_bound}
\end{equation}
In the small-volume regime, achieving constant success probability requires
\begin{equation}
    M
    =
    \Omega
    \left(
    \left(\frac{R}{\varepsilon}\right)^p
    \right).
    \label{eq:random_candidates_required}
\end{equation}
\end{theorem}

\begin{proof}
For each draw \(\Delta^{(m)}\), the probability of landing in \(G_\mu(\varepsilon)\) is
\begin{equation}
    v_\mu(\varepsilon)
    =
    \frac{\operatorname{Vol}(G_\mu(\varepsilon))}
         {\operatorname{Vol}(\Omega_R)} .
    \label{eq:proof_volume_ratio}
\end{equation}
Since the \(M\) draws are independent, the probability that none of them lands in \(G_\mu(\varepsilon)\) is
\begin{equation}
    \bigl(1-v_\mu(\varepsilon)\bigr)^M .
    \label{eq:proof_no_hit_probability}
\end{equation}
Taking complements gives
\begin{equation}
    \mathbb P
    \left(
    \exists m\leq M:\Delta^{(m)}\in G_\mu(\varepsilon)
    \right)
    =
    1-\bigl(1-v_\mu(\varepsilon)\bigr)^M .
    \label{eq:proof_hit_probability}
\end{equation}

It remains to bound \(v_\mu(\varepsilon)\). 
Use the whitening map
\begin{equation}
    u
    =
    H^{1/2}\Delta .
    \label{eq:proof_whitening_map}
\end{equation}
Since \(H\succ0\) on \(S\), this is an invertible linear map on the editable subspace. 
Under this map, \(\Omega_R\) becomes the Euclidean ball \(B(0,R)\subseteq\mathbb R^p\), while \(G_\mu(\varepsilon)\) becomes
\begin{equation}
    B(H^{1/2}\mu,\varepsilon)
    \cap
    B(0,R).
    \label{eq:proof_good_region_whitened}
\end{equation}
The volume of this intersection is at most the volume of the full radius-\(\varepsilon\) Euclidean ball. 
The determinant factor of the linear change of variables cancels in the volume ratio. 
Therefore
\begin{equation}
    v_\mu(\varepsilon)
    \leq
    \frac{\operatorname{Vol}(B(0,\varepsilon))}
         {\operatorname{Vol}(B(0,R))}
    =
    \left(\frac{\varepsilon}{R}\right)^p .
    \label{eq:proof_volume_bound}
\end{equation}
If the ball \(B(H^{1/2}\mu,\varepsilon)\) is fully contained in \(B(0,R)\), then the intersection in Eq.~\eqref{eq:proof_good_region_whitened} is the full radius-\(\varepsilon\) ball, and equality holds.

Finally, using \(1-(1-a)^M\leq Ma\) for \(a\in[0,1]\), we obtain
\begin{equation}
    \mathbb P
    \left(
    \exists m\leq M:\Delta^{(m)}\in G_\mu(\varepsilon)
    \right)
    \leq
    Mv_\mu(\varepsilon)
    \leq
    M\left(\frac{\varepsilon}{R}\right)^p .
    \label{eq:proof_hit_bound}
\end{equation}
Thus, to obtain constant success probability in the small-volume regime, it is necessary that
\begin{equation}
    M
    \left(\frac{\varepsilon}{R}\right)^p
    =
    \Omega(1),
    \label{eq:proof_constant_success_requirement}
\end{equation}
or equivalently
\begin{equation}
    M
    =
    \Omega
    \left(
    \left(\frac{R}{\varepsilon}\right)^p
    \right).
    \label{eq:proof_candidates_required}
\end{equation}
This proves the theorem.
\end{proof}

Geometry-guided discovery has a different dependency. 
It requires the relevant mode to appear in the fit data and to leave a recoverable signature in the sample-wise geometry. 
The following elementary observation isolates the first requirement.

\begin{proposition}[Mode exposure from fit samples]
\label{prop:mode_exposure}
Suppose the downstream distribution decomposes into \(K\) latent local specialisation modes with probabilities
\begin{equation}
    \mathbb P(C=k)=\pi_k,
    \qquad
    \pi_{\min}:=\min_{k\in[K]}\pi_k>0 .
    \label{eq:latent_mode_probabilities}
\end{equation}
Let \(z_1,\ldots,z_n\) be i.i.d. fit samples with latent mode labels \(C_1,\ldots,C_n\). 
Then
\begin{equation}
\begin{aligned}
    \mathbb P(\text{every mode is observed})
    &\geq
    1-\sum_{k=1}^K(1-\pi_k)^n
    \\
    &\geq
    1-Ke^{-n\pi_{\min}} .
\end{aligned}
    \label{eq:mode_exposure_probability}
\end{equation}
Thus,
\begin{equation}
    n
    \geq
    \frac{\log(K/\delta)}{\pi_{\min}}
    \label{eq:mode_exposure_sample_bound}
\end{equation}
is sufficient to expose all modes with probability at least \(1-\delta\).
\end{proposition}

\begin{proof}
For a fixed mode \(k\), the probability that none of the \(n\) i.i.d. samples belongs to mode \(k\) is
\begin{equation}
    \mathbb P(\forall i,\ C_i\neq k)
    =
    (1-\pi_k)^n .
    \label{eq:proof_mode_missing_probability}
\end{equation}
By a union bound over all \(K\) modes,
\begin{equation}
    \mathbb P(\exists k \text{ not observed})
    \leq
    \sum_{k=1}^K
    (1-\pi_k)^n .
    \label{eq:proof_any_mode_missing}
\end{equation}
Taking complements gives
\begin{equation}
    \mathbb P(\text{every mode is observed})
    \geq
    1-\sum_{k=1}^K(1-\pi_k)^n .
    \label{eq:proof_every_mode_observed}
\end{equation}
Using \(1-x\leq e^{-x}\), we have
\begin{equation}
    (1-\pi_k)^n
    \leq
    e^{-n\pi_k}
    \leq
    e^{-n\pi_{\min}} .
    \label{eq:proof_mode_exponential_bound}
\end{equation}
Therefore
\begin{equation}
    \sum_{k=1}^K(1-\pi_k)^n
    \leq
    Ke^{-n\pi_{\min}},
    \label{eq:proof_union_exponential_bound}
\end{equation}
and hence
\begin{equation}
    \mathbb P(\text{every mode is observed})
    \geq
    1-Ke^{-n\pi_{\min}} .
    \label{eq:proof_mode_exposure_final}
\end{equation}
To make this probability at least \(1-\delta\), it suffices that
\begin{equation}
    Ke^{-n\pi_{\min}}
    \leq
    \delta .
    \label{eq:proof_mode_delta_condition}
\end{equation}
Solving Eq.~\eqref{eq:proof_mode_delta_condition} for \(n\) gives
\begin{equation}
    n
    \geq
    \frac{\log(K/\delta)}{\pi_{\min}} .
    \label{eq:proof_mode_sample_bound}
\end{equation}
This proves the proposition.
\end{proof}

Proposition~\ref{prop:mode_exposure} does not by itself guarantee recovery of a specialist. 
Recovery also requires the exposed mode to be separated in the surrogate geometry, as captured by Assumption~\ref{ass:signature_geometry} and Theorem~\ref{thm:signature_transfer}. 
Together with Theorem~\ref{thm:volume_barrier}, this clarifies the distinction between the two search regimes: unguided exploration is limited by the volume of useful regions in the local neighbourhood, whereas sample-wise geometry-guided discovery is limited by whether useful modes are represented in the data and visible in first-order signatures.

\subsection{Proof of Theorem~\ref{thm:support_selection}}
\label{app:proof_support_selection}

\begin{proof}
Fix any \(f\in\mathcal F\). 
Since \(0\leq \ell(z;f)\leq 1\), Hoeffding's inequality gives
\begin{equation}
    \mathbb P
    \left(
    \left|
    \widehat R_{\mathrm{sup}}(f)-R(f)
    \right|
    >
    \varepsilon
    \right)
    \leq
    2\exp(-2m\varepsilon^2).
    \label{eq:proof_hoeffding_fixed_f}
\end{equation}
Applying a union bound over all \(f\in\mathcal F\), we obtain
\begin{equation}
    \mathbb P
    \left(
    \sup_{f\in\mathcal F}
    \left|
    \widehat R_{\mathrm{sup}}(f)-R(f)
    \right|
    >
    \varepsilon
    \right)
    \leq
    2|\mathcal F|\exp(-2m\varepsilon^2).
    \label{eq:proof_union_bound}
\end{equation}
Set the right-hand side equal to \(\delta\). 
Solving for \(\varepsilon\) gives
\begin{equation}
    \varepsilon_m
    :=
    \sqrt{
    \frac{\log(2|\mathcal F|/\delta)}{2m}
    } .
    \label{eq:proof_epsilon_m}
\end{equation}
Therefore, with probability at least \(1-\delta\),
\begin{equation}
    \sup_{f\in\mathcal F}
    \left|
    \widehat R_{\mathrm{sup}}(f)-R(f)
    \right|
    \leq
    \varepsilon_m .
    \label{eq:proof_uniform_event}
\end{equation}
This proves Eq.~\eqref{eq:finite_family_uniform_bound}.

Now let
\begin{equation}
    f^\star
    \in
    \arg\min_{f\in\mathcal F}R(f).
    \label{eq:proof_oracle_candidate}
\end{equation}
On the event in Eq.~\eqref{eq:proof_uniform_event}, we have
\begin{align}
    R(\widehat f)
    &\leq
    \widehat R_{\mathrm{sup}}(\widehat f)
    +
    \varepsilon_m
    \nonumber\\
    &\leq
    \min_{f\in\mathcal F}
    \widehat R_{\mathrm{sup}}(f)
    +
    \eta
    +
    \varepsilon_m
    \nonumber\\
    &\leq
    \widehat R_{\mathrm{sup}}(f^\star)
    +
    \eta
    +
    \varepsilon_m
    \nonumber\\
    &\leq
    R(f^\star)
    +
    \eta
    +
    2\varepsilon_m
    \nonumber\\
    &=
    \min_{f\in\mathcal F}R(f)
    +
    \eta
    +
    2\varepsilon_m .
    \label{eq:proof_oracle_bound}
\end{align}
Substituting the definition of \(\varepsilon_m\) from Eq.~\eqref{eq:proof_epsilon_m} proves Eq.~\eqref{eq:support_selected_oracle_bound}. 
This completes the proof.
\end{proof}


%% file: supp/B_pseudocode.tex
\section{SWOGS pseudocode}
\label{app_swogs_algorithm}

Algorithm~\ref{alg_swogs} gives the procedural form of SWOGS. 
The main text describes the conceptual stages, while the pseudocode makes explicit the data flow from fit-split gradient probes to support-selected specialist variants. 
Optional steps such as sparse projection, residualised directions, and direction-balanced candidate subsampling are implementation choices used to improve scalability and diversity.

\begin{algorithm}[t]
\caption{Sample-Wise Optimisation Geometry for Specialist Discovery}
\label{alg_swogs}
\begin{algorithmic}[1]
\State \textbf{Input} pretrained anchor \(f_{\theta_0}\), task data \(D\), editable subspace \(S\), signature map \(T\), projection operator \(\Pi\), number of clusters \(K\), scale grid \(\Sigma\), retained budget \(B\), candidate budget \(M_{\max}\)
\State \textbf{Output} selected specialist variants \(\widehat{\mathcal V}\)

\State Split \(D\) into fit set \(D_{\mathrm{fit}}\) and support set \(D_{\mathrm{sup}}\)

\For{each sample \(z_i\in D_{\mathrm{fit}}\)}
    \State Compute restricted gradient
    \[
        g_i \gets P_S\nabla_\theta \ell(z_i;\theta_0)
    \]
    \State Compute first-order signature
    \[
        s_i \gets T(g_i)
    \]
\EndFor

\State Normalise signatures and cluster \(\{s_i\}_{z_i\in D_{\mathrm{fit}}}\) into \(K\) groups

\State Initialise direction bank \(\mathcal U\gets\emptyset\)

\For{each cluster \(C_k\)}
    \State Select representative examples from \(C_k\)
    \For{each representative \(r\)}
        \State Form direction
        \[
            u_r
            \gets
            \frac{\Pi(-g_r)}
                 {\|\Pi(-g_r)\|_2}
        \]
        \State Add \(u_r\) to \(\mathcal U\)
    \EndFor
    \State Optionally form cluster-level combination directions and add them to \(\mathcal U\)
\EndFor

\State Optionally add residualised directions to increase diversity in parameter-space directions

\State Initialise candidate family \(\mathcal F\gets\emptyset\)

\For{each direction \(u\in\mathcal U\)}
    \For{each scale \(\sigma\in\Sigma\)}
        \State Add local variant \(f_{\theta_0+\sigma u}\) to \(\mathcal F\)
    \EndFor
\EndFor

\If{\(M_{\max}<|\mathcal F|\)}
    \State Subsample direction-scale candidates with direction-balanced coverage
\EndIf

\For{each candidate \(f\in\mathcal F\)}
    \State Evaluate support loss or task score on \(D_{\mathrm{sup}}\)
\EndFor

\State \(\widehat{\mathcal V}\gets\) select \(B\) compact high-performing variants from \(\mathcal F\), optionally with diversity constraints
\State \Return \(\widehat{\mathcal V}\)

\end{algorithmic}
\end{algorithm}

%% file: supp/C_implementation.tex
\section{Implementation Details}
\label{app:implementation_details}

This appendix gives additional implementation details for SWOGS. The main text
describes the method at the level of sample-wise geometry, first-order signatures,
representative gradients, projected specialist directions, and support-selected
candidate variants. Here we describe how these steps are instantiated in practice
for large vision-language models, where dense parameter-space directions are
expensive to store and apply.

\subsection{Editable subspace and restricted gradients}

All gradients and perturbations are computed inside a fixed editable subspace
\(\mathcal S\). In our implementation, \(\mathcal S\) is specified by a set of
editable parameter tensors. For multimodal models, unless otherwise stated, we
restrict \(\mathcal S\) to language-model parameters and leave visual encoder and
multimodal projection parameters fixed. This keeps the local search concentrated
on the part of the model most directly responsible for answer generation, while
avoiding changes to the visual representation.

For each fit example \(z_i\), we compute the supervised loss at the pretrained
anchor and backpropagate only through the editable tensors. This gives the
restricted anchor gradient
\begin{equation}
g_i
=
P_{\mathcal S}\nabla_\theta \ell(z_i;\theta_0).
\end{equation}
The same backward pass is used to compute the first-order signature
\begin{equation}
s_i
=
T(g_i).
\end{equation}
As in the main text, signatures are used only for mode discovery. They are not
treated as parameter-space directions and are not inverted into model updates.

\subsection{Two-pass construction}

The implementation uses two passes over the fit split. The first pass computes
restricted gradient signatures for all fit examples. These signatures are
normalised and clustered to identify recurring first-order modes of local
specialisation. This pass stores only compact tensor-level summaries rather than
full gradients.

The second pass computes raw representative gradients only for the selected
cluster representatives. For a cluster \(C_k\), let \(\bar{s}_k\) denote the
normalised cluster centroid and let
\begin{equation}
\tilde{s}_i
=
\frac{s_i}{\|s_i\|_2}.
\end{equation}
We use three representative types. The central representative is
\begin{equation}
r_{\mathrm{medoid}}(k)
=
\arg\max_{i\in C_k}
\left\langle \bar{s}_k,\tilde{s}_i \right\rangle .
\end{equation}
The high-signal representative is
\begin{equation}
r_{\mathrm{high}}(k)
=
\arg\max_{i\in C_k}
\|s_i\|_2 .
\end{equation}
The diversity-promoting representative is
\begin{equation}
r_{\mathrm{div}}(k)
=
\arg\min_{i\in C_k}
\left\langle \bar{s}_k,\tilde{s}_i \right\rangle .
\end{equation}
This avoids computing and storing parameter-space directions for every fit example,
while still constructing candidate directions from actual representative gradients.

\subsection{Tensor-wise magnitude projection}

Given a representative gradient \(g_r\), SWOGS forms a direction from the descent
orientation \(-g_r\). For scalability, we instantiate the projection operator
\(\Pi\) as a tensor-wise magnitude projection. For each editable tensor block
\(b\), let \(g_{r,b}\) be the corresponding gradient block, and let \(I_b\) be
the set of retained coordinates in that block. The projected block is
\begin{equation}
\Pi_b(g_{r,b})_j
=
\begin{cases}
(g_{r,b})_j, & j \in I_b,\\
0, & j \notin I_b .
\end{cases}
\end{equation}
The set \(I_b\) contains the coordinates of largest absolute magnitude in tensor
block \(b\). The projected representative direction is then globally normalised:
\begin{equation}
u_r
=
\frac{\Pi(-g_r)}
{\|\Pi(-g_r)\|_2}.
\end{equation}
This normalisation makes the scale parameter control the strength of the candidate
variant:
\begin{equation}
\theta_{u,\sigma}
=
\theta_0+\sigma u .
\end{equation}
Thus, the projection operator determines the orientation and coordinate support of
the direction, while the scale grid determines how far the variant moves from the
pretrained anchor.

\subsection{Storage and application of projected directions}

The projected directions are stored as tensor names together with coordinate-value
pairs. For a direction \(u\), the stored representation for tensor block \(b\) is
\begin{equation}
u_b
\equiv
\left\{(j,u_{b,j}) : j\in I_b\right\}.
\end{equation}
During candidate evaluation, only these coordinates are added to the corresponding
model parameters:
\begin{equation}
\theta_{b,j}
\leftarrow
\theta_{b,j}
+
\sigma u_{b,j},
\qquad
j\in I_b .
\end{equation}
After the candidate has been evaluated, the affected coordinates are restored to
their anchor values before the next candidate is applied. This implements the same
local-variant form used in the main method, but avoids materialising dense
model-sized perturbations.

\subsection{Cluster-level directions}

The signature centroid of a cluster is useful for identifying a mode, but it is
not itself a model perturbation. Therefore, cluster-level directions are formed in
parameter space from the projected gradients of selected representatives. For a
cluster \(C_k\), let \(\mathcal R_k\) be the set of available representative
directions. We form a cluster-level direction by combining the representative
directions and projecting the result:
\begin{equation}
u^{\mathrm{cent}}_k
=
\frac{
\Pi\!\left(\sum_{r\in \mathcal R_k} u_r\right)
}{
\left\|
\Pi\!\left(\sum_{r\in \mathcal R_k} u_r\right)
\right\|_2
}.
\end{equation}
This gives a parameter-space representative of the cluster without requiring a
full pass over all samples in the cluster. It also preserves the distinction used
throughout SWOGS: signatures identify modes, while representative gradients
construct candidate directions.

\subsection{Residualised directions}

Different representative or cluster-level directions can share dominant
parameter-space components. To increase diversity in the resulting direction set,
we optionally add residualised directions. For an existing direction \(u_m\), we
compare it with previous directions using cosine similarity in the same projected
parameter space:
\begin{equation}
\operatorname{cos}(u_m,u_j)
=
\frac{\langle u_m,u_j\rangle}
{\|u_m\|_2\|u_j\|_2}.
\end{equation}
Let \(\mathcal B_m\) be the subset of previous directions whose absolute cosine
similarity with \(u_m\) is above a fixed threshold \(\tau\):
\begin{equation}
\mathcal B_m
=
\left\{
u_j : j<m,\ 
\left|\operatorname{cos}(u_m,u_j)\right|\ge \tau
\right\}.
\end{equation}
The residual component is obtained by subtracting the projections of \(u_m\) onto
these previous directions:
\begin{equation}
\tilde{u}_m
=
u_m
-
\sum_{u_j\in\mathcal B_m}
\frac{\langle u_m,u_j\rangle}{\|u_j\|_2^2}
u_j .
\end{equation}
The residual is retained only when its norm remains a non-negligible fraction of
the original direction norm:
\begin{equation}
\frac{\|\tilde{u}_m\|_2}{\|u_m\|_2}
\ge
\gamma .
\end{equation}
If retained, it is projected again and globally normalised:
\begin{equation}
u^{\mathrm{res}}_m
=
\frac{\Pi(\tilde{u}_m)}
{\|\Pi(\tilde{u}_m)\|_2}.
\end{equation}
This step removes components already explained by earlier directions and keeps
the remaining cluster- or sample-specific component as an additional candidate
orientation. Residualised directions are added after duplicate removal in
signature space, so they are not removed merely because they inherit the same
signature-level metadata as their parent direction.

\subsection{Duplicate direction filtering}

The implementation applies duplicate filtering at two levels. First, directions
with nearly identical normalised signature vectors are removed before residualised
directions are added. For two candidate directions with signature vectors \(a\)
and \(b\), the signature-level similarity is
\begin{equation}
\operatorname{cos}_{\mathrm{sig}}(a,b)
=
\frac{\langle a,b\rangle}{\|a\|_2\|b\|_2}.
\end{equation}
A later direction is discarded when this value exceeds a fixed threshold. Second,
after residualised directions are added, directions that induce nearly identical
projected parameter-space changes can also be removed using the corresponding
parameter-space cosine:
\begin{equation}
\operatorname{cos}_{\mathrm{param}}(u,v)
=
\frac{\langle u,v\rangle}{\|u\|_2\|v\|_2}.
\end{equation}
This filtering is applied before support evaluation and only changes the finite
candidate family that is evaluated.

\subsection{Direction-scale candidate construction}

After representative, cluster-level, and residualised directions have been formed,
the implementation obtains a finite direction set
\begin{equation}
\mathcal U
=
\{u_1,\ldots,u_M\}.
\end{equation}
Candidate variants are generated by sweeping the scale grid:
\begin{equation}
\mathcal F
=
\left\{
f_{\theta_0+\sigma u}
:
u\in\mathcal U,\ 
\sigma\in\Sigma
\right\}.
\end{equation}
The scale sweep changes only the magnitude of a discovered direction, not its
orientation. If the complete direction-scale grid exceeds the candidate evaluation
budget, the implementation subsamples direction-scale pairs while maintaining
coverage across directions:
\begin{equation}
\mathcal F_{\mathrm{eval}}
\subseteq
\mathcal F,
\qquad
|\mathcal F_{\mathrm{eval}}|
\le
M_{\max}.
\end{equation}
The held-out support split is then used to evaluate this fixed candidate family,
as described in the main method.

\begin{table*}[t]\centering
\caption{Ablation study showing the impact of variation of population of candidate search on Qwen2.5-VL-3B-Instruct (on 8 modalities). 
\textbf{Population=50} retains 10 members at test whereas \textbf{Population=200} retains 20 members at test. 
Both runs use the same selection-set size. Accuracy in \%. Overall results show only minor improvement with increase of population beyond 50}
\label{tab:ablation-pop-3b}
\setlength{\tabcolsep}{4pt}
\small
\begin{tabular}{lr|cccc|cccccc|c}
\toprule
 & & \multicolumn{4}{c|}{Population=50} & \multicolumn{6}{c|}{Population=200} & \\
\textbf{Modality} & \textbf{N} & K=1 & K=3 & K=5 & K=10 & K=1 & K=3 & K=5 & K=10 & K=15 & K=20 & $\Delta_{\text{best}}$ \\
\midrule
CT          & 3241 & 57.91 & 61.52 & 59.24 & 62.91 & 61.99 & 64.39 & 60.94 & 59.40 & 59.77 & 58.59 & $+1.48$ \\
MR          & 6370 & 48.26 & 64.00 & 65.37 & 66.64 & 54.68 & 65.62 & 62.81 & 59.76 & 61.46 & 61.68 & $-1.02$ \\
X-Ray       & 1615 & 78.51 & 79.44 & 79.26 & 78.70 & 78.33 & 79.07 & 80.37 & 78.58 & 79.50 & 79.75 & $+0.93$ \\
Ultrasound  & 2074 & 35.54 & 34.33 & 34.57 & 33.90 & 33.85 & 34.91 & 34.76 & 34.67 & 34.43 & 34.43 & $-0.63$ \\
Dermoscopy  & 1306 & 61.94 & 60.34 & 61.64 & 61.26 & 61.94 & 62.63 & 60.64 & 62.17 & 61.87 & 62.17 & $+0.69$ \\
Fundus      & 1098 & 79.78 & 79.05 & 73.41 & 72.22 & 80.33 & 79.69 & 77.69 & 71.13 & 72.68 & 71.49 & $+0.55$ \\
OCT         & 848  & 76.30 & 76.30 & 74.76 & 75.59 & 78.42 & 77.36 & 80.07 & 79.01 & 76.77 & 77.71 & $+3.77$ \\
Microscopy  & 1110 & 58.56 & 59.91 & 59.55 & 59.28 & 62.61 & 60.99 & 60.90 & 60.45 & 60.18 & 60.36 & $+2.70$ \\
\midrule
\textbf{Best-$K$ avg} & --- & \multicolumn{4}{c|}{65.36} & \multicolumn{6}{c|}{66.32} & \textbf{+0.96} \\
\bottomrule
\end{tabular}
\end{table*} 

%% file: supp/D_hyperparameters.tex
\section{Hyperparameter Settings}
\label{app:parameter_settings}

This section summarises the main hyperparameter settings used for SWOGS. These
parameters control the size of the candidate family, the strength of local
variants, the amount of gradient information retained in each projected direction,
and the number of selected variants used at inference time.

\paragraph{Fit and support examples.}
Across all experiments, we use the same data budget for direction discovery and
support selection. For each task, we load \(300\) labelled examples and split them
into a fit split and a held-out support split. The fit split contains
\(|D_{\mathrm{fit}}|=100\) examples and is used to compute first-order
signatures, cluster sample-wise geometry, and construct specialist directions.
The support split contains \(|D_{\mathrm{sup}}|=200\) examples and is used only
to evaluate the fixed direction-scale candidate family and select the retained
variants. This same \(100/200\) split is used throughout the reported experiments
to keep the direction-discovery and support-selection budgets fixed across
modalities and models.

Also, note that for fair comparison, we have used same 200 samples as the support set in all Neural Thicket experiments.

\paragraph{Candidate population.}
The population size controls how many direction-scale candidates are evaluated on
the held-out support split. In our main experiments, we use $M_{\max}=1.$
Thus, after constructing the direction set \(\mathcal U\) and the scale grid
\(\Sigma\), the support-evaluated candidate family satisfies $|\mathcal F_{\mathrm{eval}}|\le100.$
When the full direction-scale grid is larger than this budget, we subsample
direction-scale pairs while maintaining coverage across directions.

\paragraph{Scale grid.}
For each discovered direction \(u\), candidates are generated by sweeping a fixed
scale grid. We use
\begin{equation}
\Sigma
=
\{0.01,\;0.05,\;0.10,\;0.20,\;0.50,\;0.75,\;1\}.
\end{equation}
Each candidate has the form
\begin{equation}
\theta_{u,\sigma}
=
\theta_0+\sigma u,
\qquad
u\in\mathcal U,
\quad
\sigma\in\Sigma .
\end{equation}
The direction \(u\) determines the local orientation, while \(\sigma\) determines
the perturbation magnitude.

\paragraph{Top-\(k\) gradient projection.}
The projection operator keeps the largest-magnitude entries of each editable
tensor. We use the same tensor-wise budget for representative-gradient extraction
and for the final projected directions:
\begin{equation}
k_{\mathrm{grad}}
=
4096,
\qquad
k_{\mathrm{dir}}
=
4096 .
\end{equation}
Here \(k_{\mathrm{grad}}\) is applied when extracting projected representative
gradients, and \(k_{\mathrm{dir}}\) is applied after combining or residualising
directions. If an editable tensor contains fewer than \(4096\) entries, all of its
entries are retained.

\paragraph{Retained variants and voting sizes.}
After support evaluation, we retain a compact set of variants of size $B=10.$ For inference-time voting, we report results using
\begin{equation}
K
\in
\{1,\;3,\;5,\;10\}.
\end{equation}
The case \(K=1\) corresponds to using the highest-ranked selected variant, while
larger values use majority voting over the top support-ranked variants.

This setting reflects a practical inference regime, where SWOGS is evaluated with
a compact set of retained variants rather than relying on very large ensembles as
in unguided thicket-style exploration \cite{gan2026neuralthickets}.

\paragraph{Clusters and direction types.}
For mode discovery, we cluster the first-order signatures rather than assigning
one candidate direction to each fit example. Given \(n_{\mathrm{fit}}\) fit
examples and candidate budget \(M_{\max}\), the implementation chooses the number
of clusters using the rule
\(\max\{2,\min(12,\lfloor M_{\max}/6\rfloor,\lfloor n_{\mathrm{fit}}/10\rfloor)\}\),
with the sample-dependent term lower bounded by \(2\). In the main setting,
\(n_{\mathrm{fit}}=100\) and \(M_{\max}=100\), giving \(10\) clusters. From each
cluster, we construct centroid, medoid, high-norm, and diversity-promoting
directions. We also apply signature-level duplicate filtering with cosine
threshold \(0.9999\), which removes nearly identical directions before support
evaluation.

\paragraph{Residualised directions.}
We enable residualised directions to increase diversity among the constructed
candidate directions. A direction is residualised against previous directions only
when the absolute parameter-space cosine similarity is at least \(0.20\). At most
\(16\) previous directions are used as the residualisation basis, and the residual
is retained only if its norm is at least \(5\%\) of the original direction norm.
Residual directions use the same tensor-wise projection budget as the final
directions. After residualisation, we apply parameter-space duplicate filtering
with cosine threshold \(0.95\). Candidate direction-scale pairs are then sampled
using direction-balanced coverage when the full grid exceeds the evaluation
budget.

\begin{table*}[t]\centering
\caption{Qwen2.5-VL-7B-Instruct on OmniMedVQA: per-$K$ breakdown for all 8 modalities at population = 50.
\emph{ZS}: zero-shot un-perturbed model. \emph{NT}: Neural Thicket ensemble. \emph{Ours}: SWOGS. $\Delta = \text{Ours}-\text{NT}$.}
\label{tab:omni-perk-7b-consolidated}
\setlength{\tabcolsep}{6pt}
\small
\begin{tabular}{l c c c c c}
\toprule
\textbf{Modality} & \textbf{ZS} & $K$ & NT & Ours & $\Delta$ \\
\midrule
\multirow{4}{*}{CT}         & \multirow{4}{*}{58.94} &  1 & 53.71 & 52.39 & $-1.32$ \\
                            &                        &  3 & 61.61 & 72.97 & $+11.36$ \\
                            &                        &  5 & 60.86 & 72.14 & $+11.27$ \\
                            &                        & 10 & 61.08 & 69.11 & $+8.03$ \\
\midrule
\multirow{4}{*}{MR}         & \multirow{4}{*}{45.70} &  1 & 46.84 & 56.33 & $+9.48$ \\
                            &                        &  3 & 53.50 & 57.39 & $+3.89$ \\
                            &                        &  5 & 50.64 & 56.59 & $+5.95$ \\
                            &                        & 10 & 47.06 & 57.22 & $+10.16$ \\
\midrule
\multirow{4}{*}{X-Ray}      & \multirow{4}{*}{67.99} &  1 & 67.18 & 72.94 & $+5.76$ \\
                            &                        &  3 & 70.40 & 75.67 & $+5.26$ \\
                            &                        &  5 & 70.46 & 73.13 & $+2.66$ \\
                            &                        & 10 & 71.52 & 72.38 & $+0.87$ \\
\midrule
\multirow{4}{*}{Ultrasound} & \multirow{4}{*}{33.85} &  1 & 33.61 & 37.32 & $+3.71$ \\
                            &                        &  3 & 34.67 & 35.87 & $+1.21$ \\
                            &                        &  5 & 34.04 & 36.50 & $+2.46$ \\
                            &                        & 10 & 33.46 & 36.64 & $+3.18$ \\
\midrule
\multirow{4}{*}{Dermoscopy} & \multirow{4}{*}{43.19} &  1 & 53.60 & 56.51 & $+2.91$ \\
                            &                        &  3 & 51.99 & 59.88 & $+7.89$ \\
                            &                        &  5 & 53.14 & 60.80 & $+7.66$ \\
                            &                        & 10 & 52.22 & 60.03 & $+7.81$ \\
\midrule
\multirow{4}{*}{Fundus}     & \multirow{4}{*}{51.46} &  1 & 59.02 & 66.67 & $+7.65$ \\
                            &                        &  3 & 58.56 & 71.22 & $+12.66$ \\
                            &                        &  5 & 56.01 & 70.58 & $+14.57$ \\
                            &                        & 10 & 57.92 & 70.13 & $+12.20$ \\
\midrule
\multirow{4}{*}{OCT}        & \multirow{4}{*}{36.08} &  1 & 44.10 & 60.85 & $+16.75$ \\
                            &                        &  3 & 51.42 & 59.67 & $+8.25$ \\
                            &                        &  5 & 50.83 & 59.55 & $+8.73$ \\
                            &                        & 10 & 41.27 & 56.72 & $+15.45$ \\
\midrule
\multirow{4}{*}{Microscopy} & \multirow{4}{*}{56.40} &  1 & 60.45 & 67.30 & $+6.85$ \\
                            &                        &  3 & 63.33 & 68.02 & $+4.68$ \\
                            &                        &  5 & 64.86 & 68.74 & $+3.87$ \\
                            &                        & 10 & 64.32 & 67.93 & $+3.60$ \\
\midrule\midrule
\multirow{4}{*}{\textbf{Overall}} & \multirow{4}{*}{\textbf{49.14}}
                            &  1 & 50.39 & 56.45 & $+6.06$ \\
                            &                        &  3 & 55.03 & 61.22 & $+6.19$ \\
                            &                        &  5 & 53.79 & 60.68 & $+6.89$ \\
                            &                        & 10 & 52.13 & 60.03 & $+7.91$ \\
\bottomrule
\end{tabular}
\end{table*}

%% file: supp/E_ablations.tex
\section{Ablation Studies}
\label{app:ablations}

We include three complementary analyses of SWOGS. The first is a within-method
sensitivity analysis of the candidate population size. The second compares
SWOGS and Neural Thicket across different retained voting sizes. The third
examines which scale values are selected by SWOGS from the candidate grid. These
analyses separate three questions: whether increasing the SWOGS candidate
population substantially changes performance, whether SWOGS requires large
inference-time ensembles to outperform the unguided baseline, and whether a
single perturbation scale is sufficient across models and modalities.

\paragraph{Sensitivity to candidate population size.}
Table~\ref{tab:ablation-pop-3b} compares two SWOGS runs on Qwen2.5-VL-3B, using
candidate populations of 50 and 200. This is a within-SWOGS sensitivity study
rather than a comparison against Neural Thicket. Increasing the population expands
the number of direction-scale candidates evaluated on the support set, but the
best-\(K\) average improves only from \(65.36\%\) to \(66.32\%\), giving a gain
of \(0.96\) percentage points. The effect is also modality-dependent. CT, X-ray,
OCT, and microscopy improve with the larger population, whereas MR, ultrasound,
dermoscopy, and fundus show little or no gain. This suggests that a compact
candidate population already captures most of the useful directions exposed by
sample-wise geometry.

\begin{figure*}[t]
  \centering
  \includegraphics[width=\textwidth]{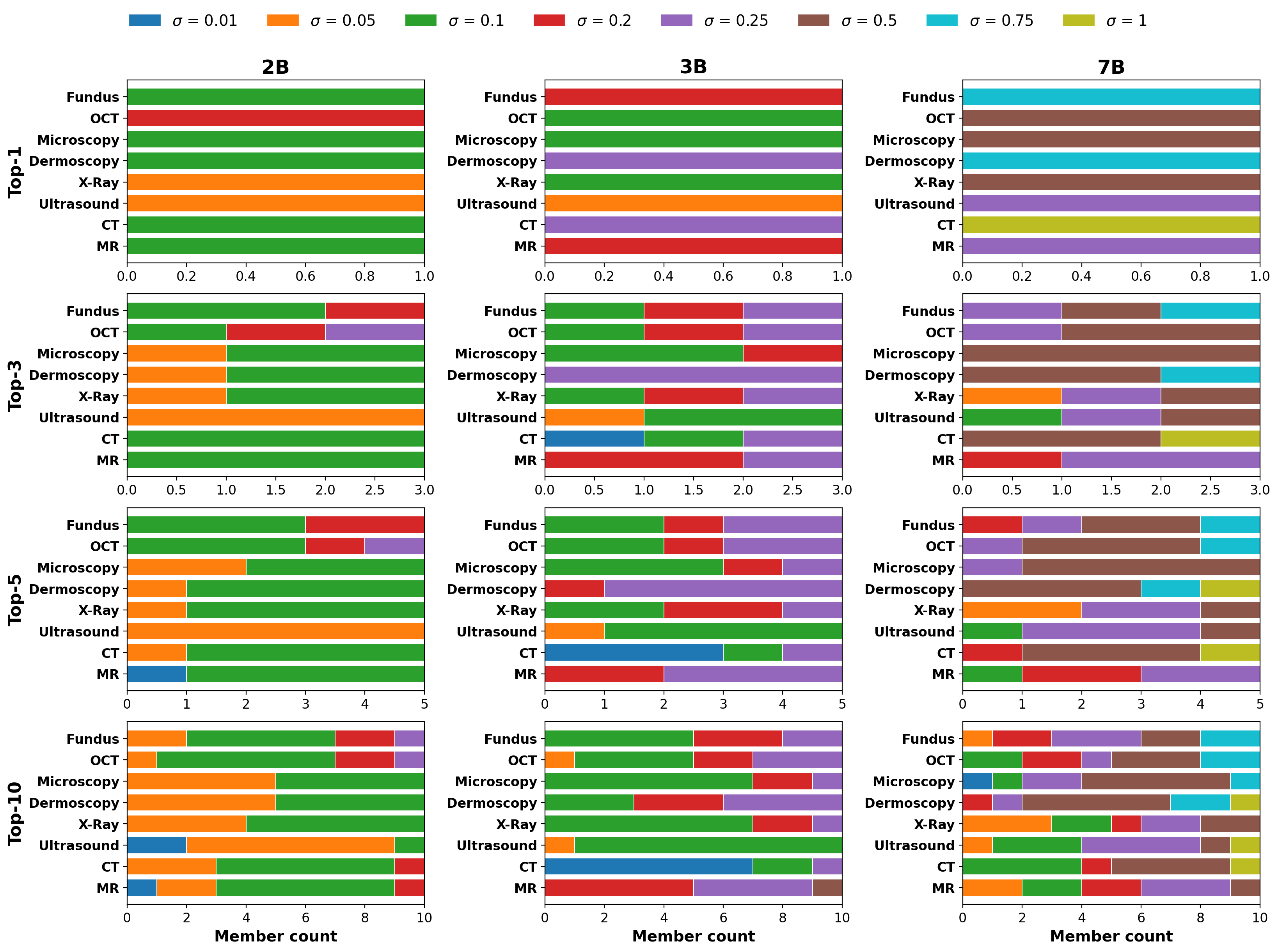}
  \caption{\textbf{Sigma composition of proposed SWOGS.} Stacked horizontal bars showing how many of the Top-$K$
  ($K\!\in\!\{1,3,5,10\}$, rows) selected models came from each candidate $\sigma$ at Qwen2-VL-2B, Qwen2.5-VL-3B and -7B (columns),
  broken down by modality. Qwen2-VL-2B model favours $\sigma\!\in\!\{0.05,0.1\}$
  At Qwen2.5-VL-3B the support-set
  ranking favours moderate sigmas ($\sigma\!\in\!\{0.1,0.2,0.25\}$),
  while at Qwen2.5-VL-7B the larger model can absorb appreciably bigger
  perturbations ($\sigma\!\in\!\{0.5,0.75\}$ become common). The
  per-modality sigma profile differs across modalities, indicating that
  the optimal perturbation magnitude is task-dependent.}
  \label{fig:sigma_dist_Prop}
\end{figure*}

\begin{figure*}
    \centering
\includegraphics[width=\textwidth,height=0.82\textheight,keepaspectratio]{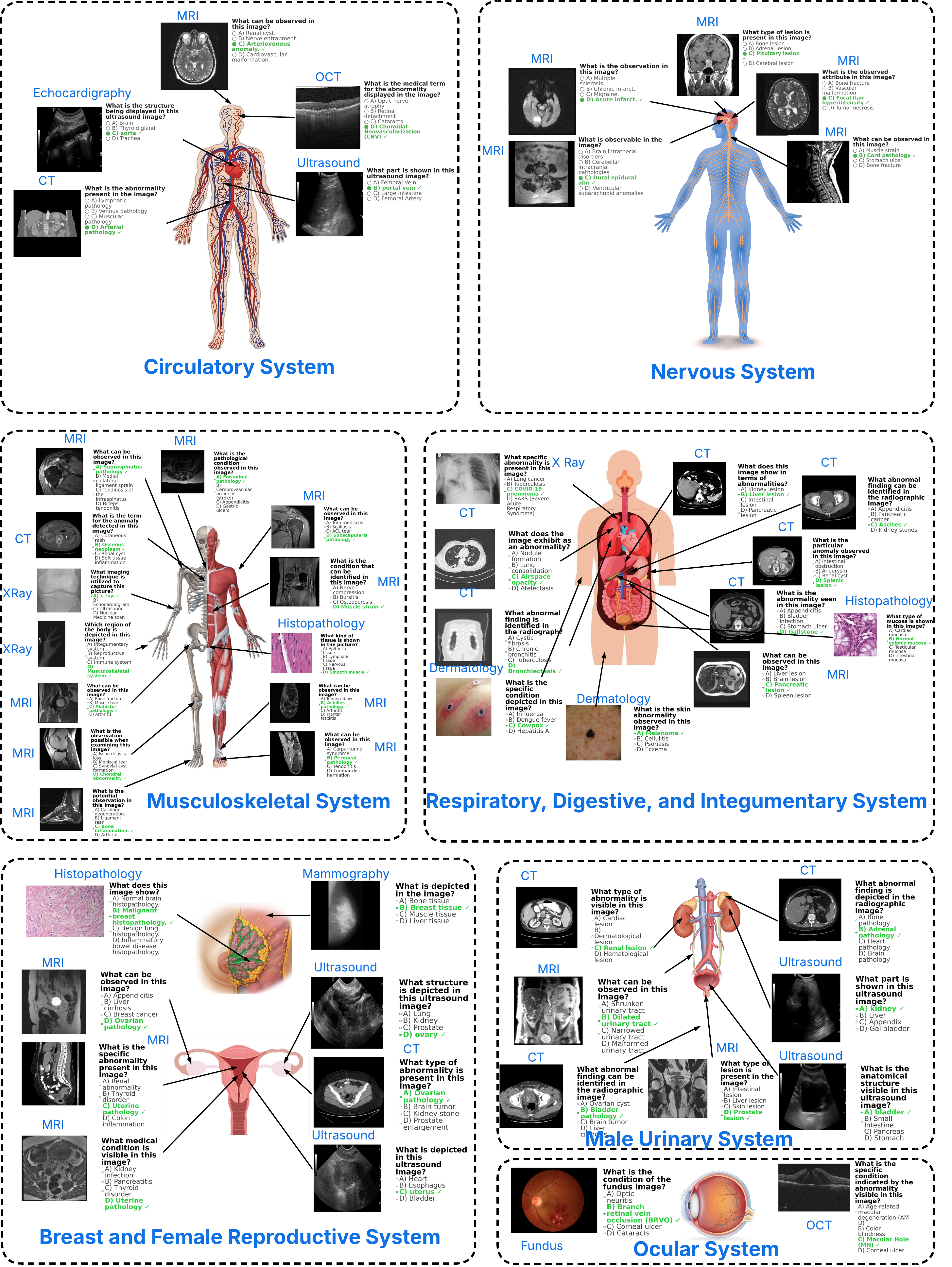}
    \caption{Comprehensive coverage of different anatomical and physiological systems in our evaluation}
\label{fig:11}
\end{figure*}

\paragraph{Comparison across retained voting sizes.}
Table~\ref{tab:omni-perk-7b-consolidated} compares SWOGS with Neural Thicket
across \(K\in\{1,3,5,10\}\) for Qwen2.5-VL-7B at population 50. This analysis
therefore evaluates whether the retained SWOGS variants remain effective under
the same voting sizes used for the unguided baseline. SWOGS improves over Neural
Thicket at every overall voting size, with gains of \(6.06\), \(6.19\), \(6.89\),
and \(7.91\) percentage points for \(K=1,3,5,10\), respectively. The best value
of \(K\) varies across modalities, but strong performance is already obtained
with small retained sets. This supports the intended inference regime of SWOGS,
where a compact set of selected variants is sufficient rather than a large
ensemble.

\paragraph{Effect of scale selection.}
Figure~\ref{fig:sigma_dist_Prop} analyses which scale values are selected among
the top-ranked SWOGS candidates. The selected scales are not concentrated on a
single global value. Instead, the preferred perturbation magnitude depends on
both model scale and modality. For Qwen2-VL-2B, selected variants favour smaller
scales, especially \(\sigma\in\{0.05,0.1\}\). For Qwen2.5-VL-3B, the support
ranking favours moderate scales such as \(\sigma\in\{0.1,0.2,0.25\}\). For
Qwen2.5-VL-7B, larger scales such as \(\sigma\in\{0.5,0.75\}\) become more
common. This supports the use of a finite scale grid. The direction \(u\)
captures the geometry of local specialisation, while \(\sigma\) calibrates the
strength of the corresponding variant for a particular model and modality.

Overall, these ablations indicate that SWOGS is not primarily driven by large
candidate populations or large inference-time ensembles. Its performance is more
consistent with the proposed mechanism, where sample-wise geometry identifies
useful directions, a compact support-evaluated candidate family calibrates their
scale, and a small retained set is sufficient for inference.


%% file: supp/F_datasets.tex
\section{Dataset Details}
\label{data_eval_details}

\subsection{OmniMedVQA}
Table 5 summarizes the composition of the OmniMedVQA datasets used in this study across eight medical imaging modalities. For each modality, we report the number of images, the number of question--answer pairs with train/test splits, the source datasets used to construct the benchmark, the number of question types, and the broad question categories covered. Overall, the benchmark spans CT, ultrasound, OCT, fundus imaging, microscopy, histopathology, dermatoscopy, and X-Ray, providing a diverse multi-modal evaluation setting for assessing model performance across both anatomical and abnormality-focused visual reasoning tasks.

\begin{table*}[t]
    \centering
    \caption{Overview of VQA Datasets}
    \scalebox{.7}{
    \begin{tabular}{>{\centering\arraybackslash}p{2.6cm}|>{\centering\arraybackslash}c|>{\centering\arraybackslash}p{2.4cm}|>{\centering\arraybackslash}p{5cm}|>{\centering\arraybackslash}c|>{\centering\arraybackslash}p{5cm}}
        \hline
        
        \textbf{Dataset} & \textbf{\# Images} & \textbf{\# QA} & \textbf{Source of images and content} & \textbf{\# Q. Types} & \textbf{Question Category} \\  \hline

       CT Modality & 978 & 1980 Train:1584 Test:396 & Chest CT Scan \cite{aliyunchest}, Covid CT \cite{aliyuntianchi}, and SARS-CoV-2 CT-scan \cite{soares2020sars} & `16 & Modality, Anatomy, Abnormality \\ \hline

       US Modality & 10855 & 10991 Train:8793 Test:2198 & RadImageNet \cite{mei2022radimagenet} & 16 &  Modality, Anatomy, Abnormality\\ \hline

       OCT Modality & 3791 & 4646 Train:3717 Test:929 & OCT \& X-Ray 2017 \cite{kermany2018identifying} (where we consider only OCT images) and Retinal OCT-C8 \cite{xray2023} & 19 & Modality, Anatomy, Abnormality \\ \hline

Fundus Modality & 4986 & 5311 Train:4249 Test:1062 & 8 fundus datasets: ACRIMA \cite{diaz2019cnns}, DeepDRiD \cite{liu2022deepdrid}, Diabetic Retinopathy \cite{aliyun2023dr}, DRIMDB \cite{csevik2014identification}, JSIEC \cite{cen2021automatic}, OLIVES \cite{prabhushankar2022olives}, PALM2019 \cite{fang2024open}, Yangxi \cite{liu2019self} & 58 &  Modality, Anatomy, Abnormality\\ \hline

Microscopy Modality & 2969 & 3399 Train:2719 Test:680 & 5 datasets: BioMediTech \cite{nanni2016texture}, Blood Cell \cite{paultimothymooney2023}, HuSHeM \cite{shaker2017dictionary}, ALL Challenge \cite{gupta2019isbi}, and MHSMA \cite{javadi2019novel} & 27 & Modality, Anatomy, Abnormality \\ \hline

Histopathology Modality & 2012 & 2281 Train:1825 Test:456 & 4 datasets: BreakHis \cite{spanhol2015dataset}, NLM-Malaria Data \cite{aliyun2023nlm}, CRC100k \cite{kather_jakob_nikolas_2018_1214456}, and MAlig Lymph \cite{orlov2010automatic} & 22 & Modality, Anatomy, Abnormality \\ \hline

Dermatoscopy Modality & 5897 & 6679 Train:5343 Test:1336 & 7 different skin datasets: Fitzpatrick \cite{groh2021evaluating}, ISBI2016 \cite{gutman2016skin}, ISIC2018 \cite{codella2019skin}, ISIC2019 \cite{combalia2019}, ISIC2020 \cite{rotemberg2021patient}, Monkeypox Skin Image \cite{islam2022web}, and PAD-UFES-20 \cite{pacheco2020impact} & 36 & Modality, Anatomy, Abnormality \\ \hline

X-Ray Modality & 5752 & 7245 Train:5796 Test:1449 & 11 X-Ray datasets: Knee Osteoarthritis \cite{chen2018knee}, RUS CHN \cite{xray2023}, Pulmonary Chest Shenzhen \cite{jaeger2014two}, Chest X-Ray PA \cite{asraf2021}, CoronaHack \cite{cohen2020covid}, Covid-19 tianchi \cite{aliyun2023covid}, Covid19 heywhale \cite{chowdhury2020can}, COVIDx CXR-4 \cite{wang2020covid}, MIAS \cite{suckling1994mammographic}, Mura \cite{rajpurkar2017mura}, and Pulmonary Chest MC \cite{jaeger2014two} & 41 & Modality, Anatomy, Abnormality \\ \hline
        
    \end{tabular}}
\end{table*}

\begin{figure*}[t]
  \centering
  \includegraphics[width=\textwidth]{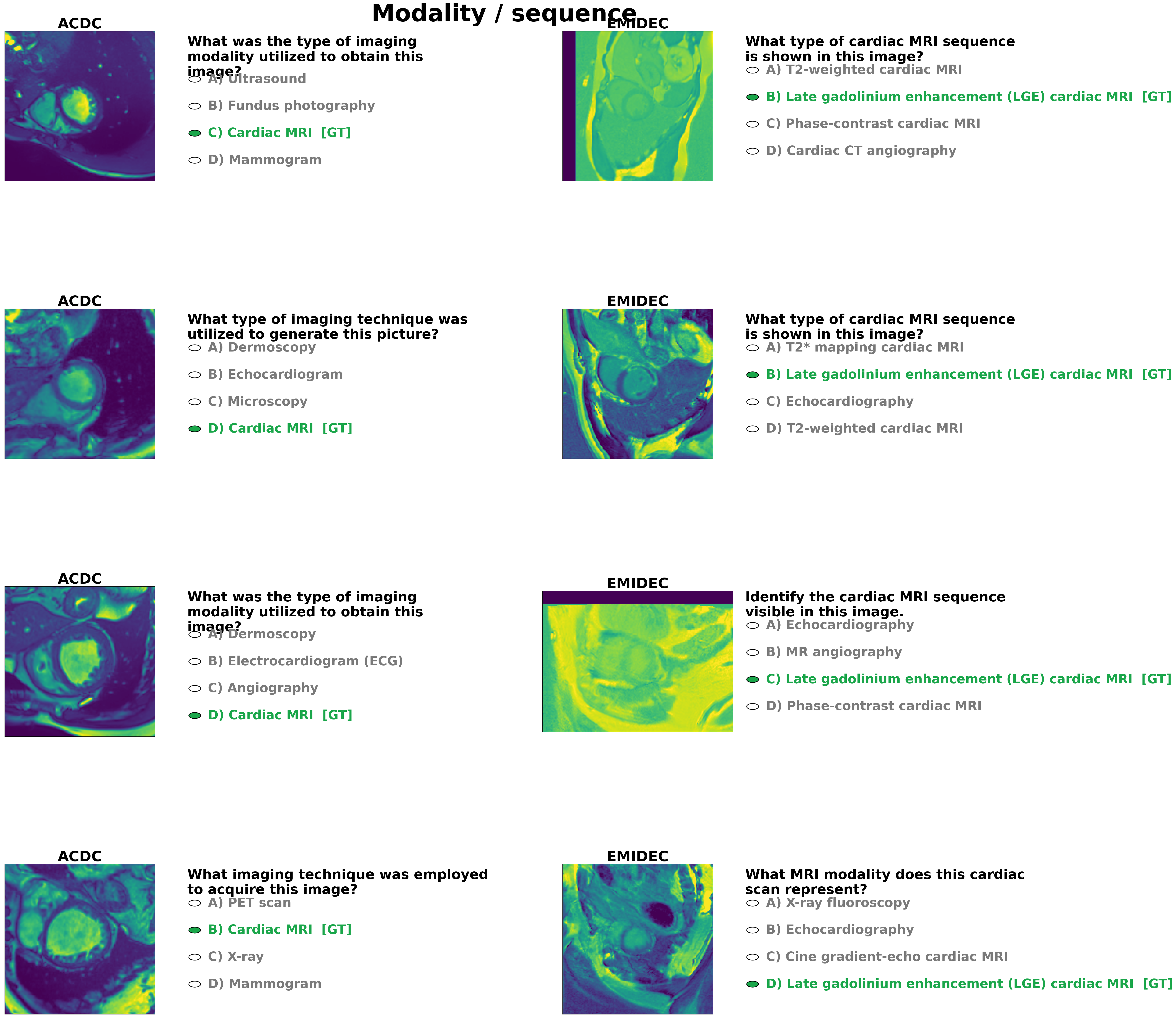}
  \caption{\textbf{Proposed Cardiac MRI VQA representative \emph{modality /
  sequence} questions.} Eight examples (four ACDC cine frames and four
  EMIDEC late-gadolinium-enhancement slices) covering the discrimination
  of cardiac MRI from other imaging modalities (CT, X-ray, ECG,
  ultrasound) and of cardiac MRI sub-sequences (cine bSSFP, LGE,
  phase-contrast). Each panel shows the imaging cohort above the image,
  the four MCQ options, and marks the ground-truth option in green.}
  \label{fig:cardiac_modality_samples}
\end{figure*}

\begin{figure*}[t]
  \centering
  \includegraphics[width=\textwidth]{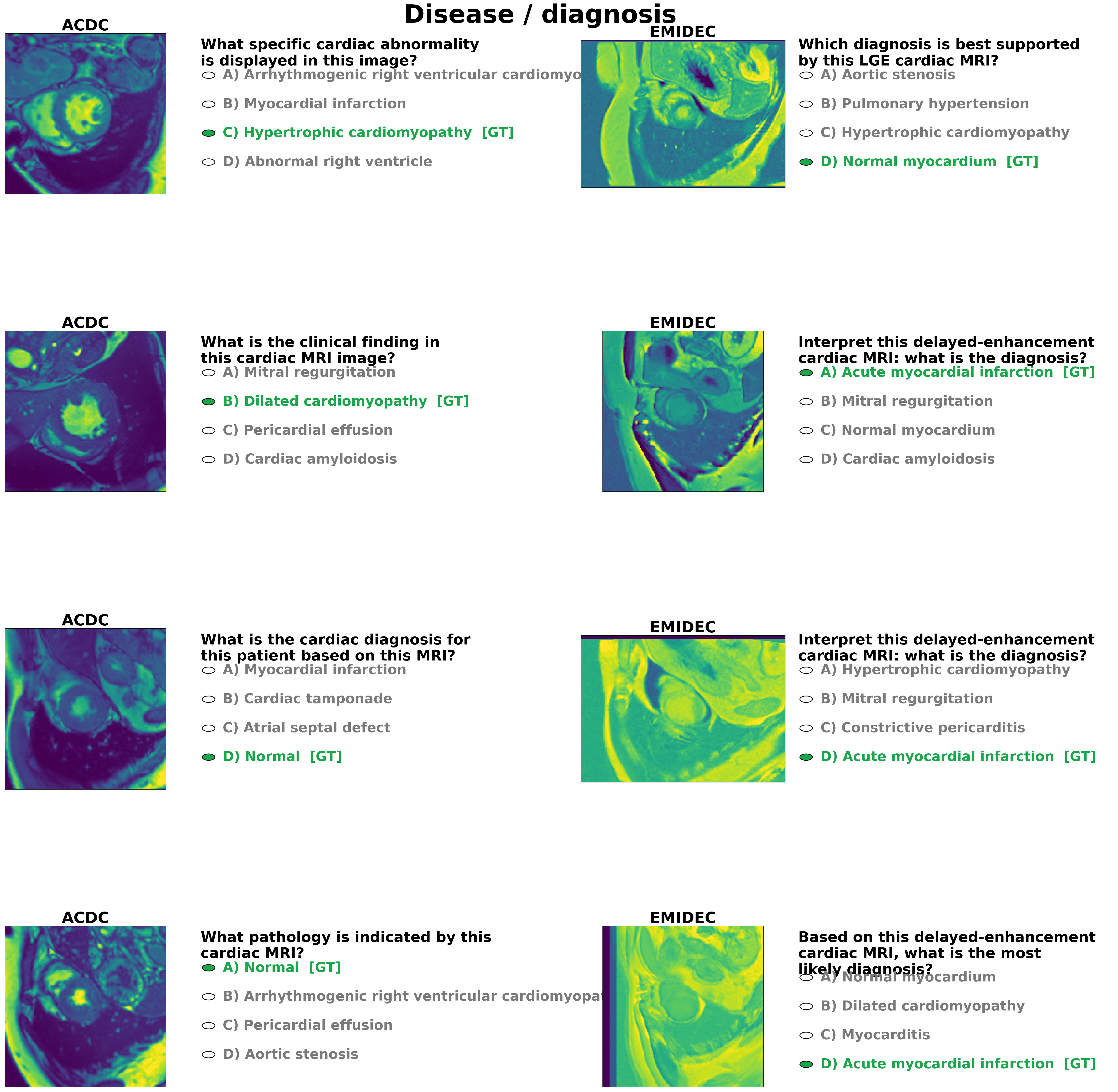}
  \caption{\textbf{Proposed Cardiac MRI VQA representative \emph{disease /
  diagnosis} questions.} Eight examples (four ACDC, four EMIDEC) drawn
  from the largest question family in the benchmark: hypertrophic and
  dilated cardiomyopathy, acute and chronic myocardial infarction,
  myocarditis, cardiac amyloidosis, sarcoidosis, and normal myocardium.}
  \label{fig:cardiac_disease_samples}
\end{figure*}

\begin{figure*}[t]
  \centering
  \includegraphics[width=\textwidth]{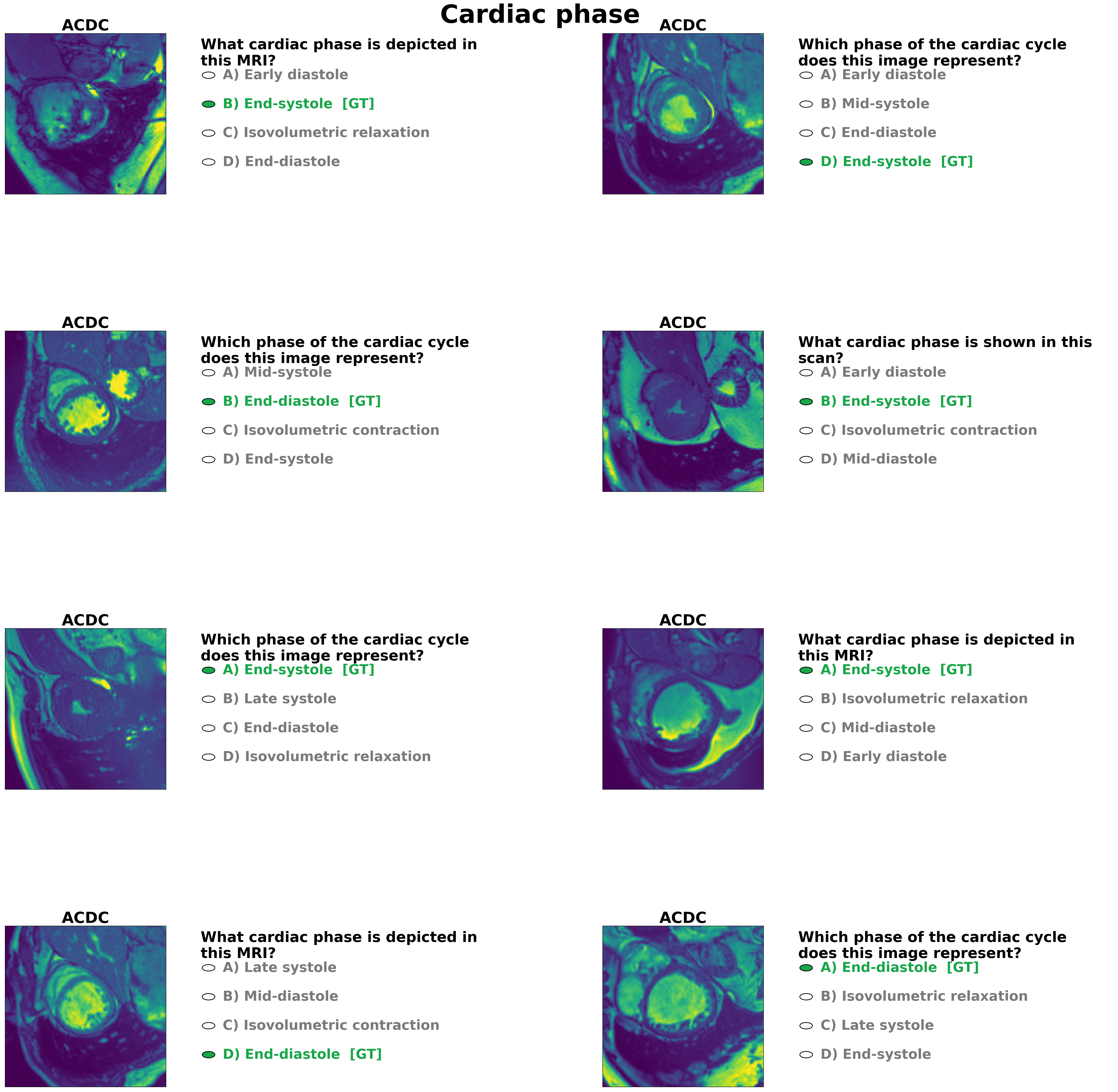}
  \caption{\textbf{Cardiac MRI VQA representative \emph{cardiac
  phase} questions.} Eight examples requiring identification of the
  cardiac cycle phase visible in the image (end-diastole, end-systole,
  mid-systole). The ACDC cohort, which provides explicitly labelled
  ED and ES frames, dominates this family.}
  \label{fig:cardiac_phase_samples}
\end{figure*}

\begin{figure*}[t]
  \centering
  \includegraphics[width=\textwidth]{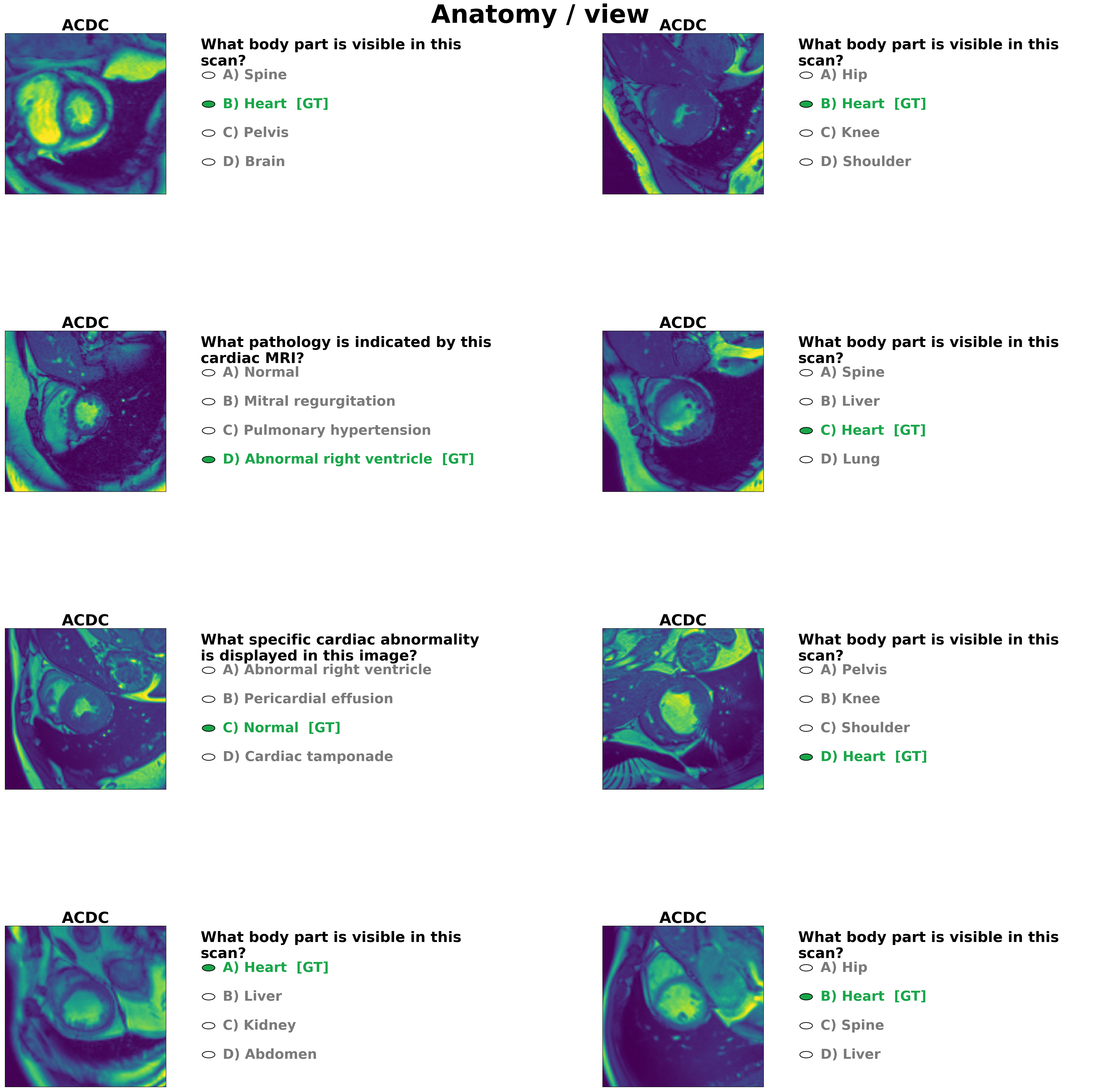}
  \caption{\textbf{Cardiac MRI VQA representative \emph{anatomy /
  view} questions.} Eight examples covering chamber, ventricle, atrium,
  septum and apex identification, as well as short-axis vs.\ long-axis
  plane recognition. This is the smallest of the four core families
  (106 items) but exposes the model's geometric understanding of cardiac
  anatomy.}
  \label{fig:cardiac_anatomy_samples}
\end{figure*}

\begin{figure*}[t]
  \centering
  \includegraphics[width=\textwidth]{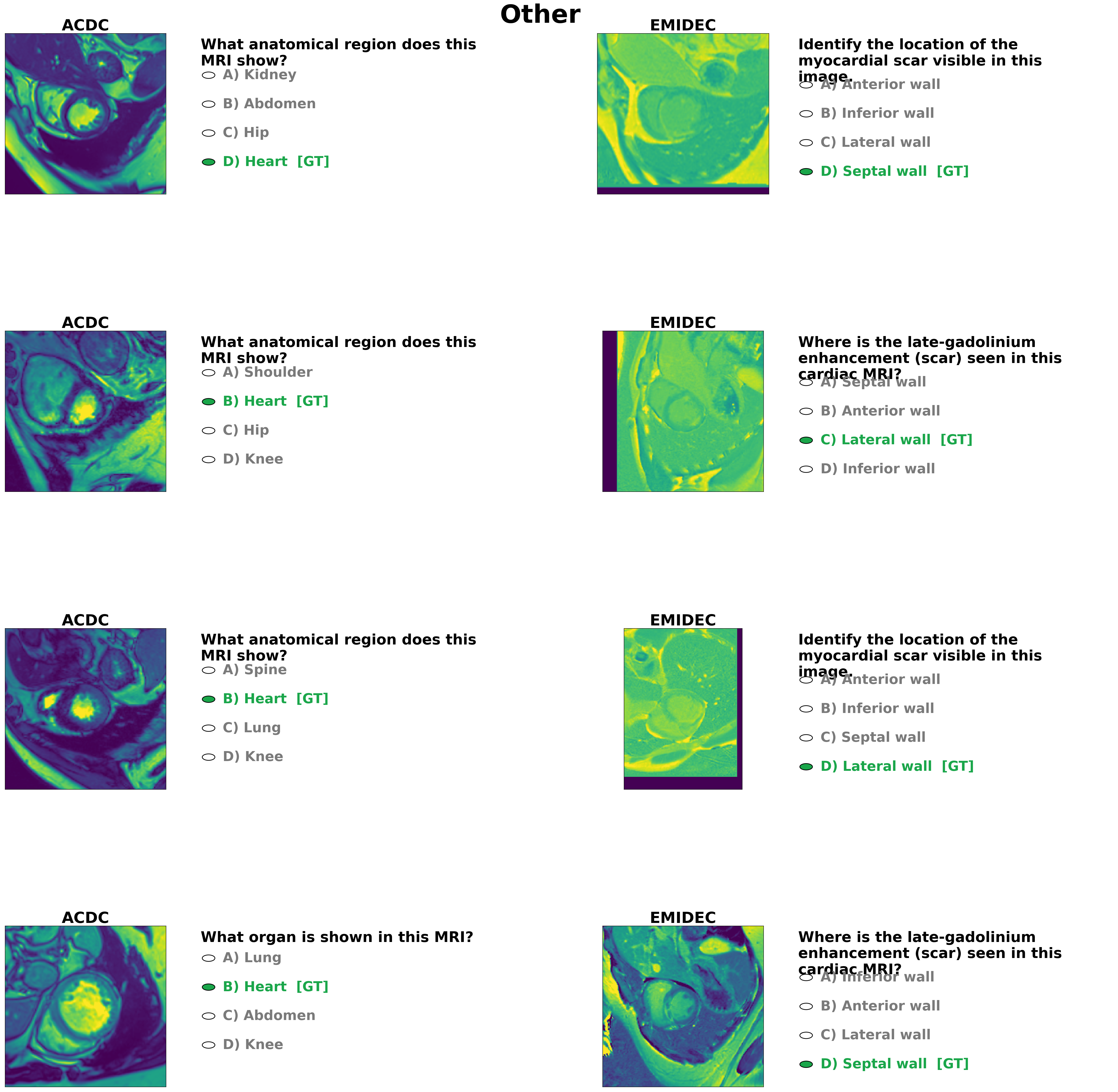}
  \caption{\textbf{Cardiac MRI VQA additional \emph{other}
  questions.} Eight examples from the residual category: scar
  localisation (lateral / septal / inferior / anterior wall),
  slice-level identification (basal / mid / apical), and
  structured-finding prompts.}
  \label{fig:cardiac_other_samples}
\end{figure*}

\subsection{Cardiac-MRI-VQA}

To evaluate whether SWOGS generalises to highly specialised medical imaging tasks beyond broad multimodal VQA benchmarks, we curate \textbf{Cardiac-MRI-VQA}, a multiple-choice visual question answering benchmark focused on cardiac magnetic resonance imaging. The dataset uses MRI images from two well-known public cardiac MRI cohorts, ACDC and EMIDEC, into an OmniMedVQA-style schema, where each sample contains an image, a question prompt, and a multiple-choice answer represented as \texttt{solution = X}. The benchmark contains a total of 1,978 VQA pairs, split into 1,431 training samples and 547 test samples. 

Cardiac-MRI-VQA combines two complementary cardiac MRI sources. The first subset is derived from the ACDC Challenge 2017 cohort, which contains cine balanced steady-state free precession (bSSFP) cardiac MRI from 100 patients. For this subset, we use cardiac frames corresponding to end-diastole (ED) and end-systole (ES), allowing questions to probe cardiac phase, ventricular morphology, and diagnosis-related visual patterns. The ACDC-derived portion contains 1,200 QA pairs, split into 800 training and 400 test samples. The second subset is derived from the EMIDEC Challenge 2020 cohort, which contains late gadolinium enhancement (LGE) cardiac MRI from 150 patients, including 100 pathological cases and 50 normal cases. EMIDEC provides short-axis LGE acquisitions at basal, mid-ventricular, and apical slice levels, making it suitable for questions involving myocardial infarction, scar localisation, pathological versus normal appearance, and slice-level identification. The EMIDEC-derived portion contains 778 QA pairs, split into 631 training and 147 test samples. This subset complements ACDC by introducing contrast-enhanced LGE imaging and pathology-focused questions, whereas ACDC primarily contributes cine cardiac phase and functional morphology information.

Overall, Cardiac-MRI-VQA covers two clinically important cardiac MRI sequences: cine bSSFP and LGE. It also spans multiple acquisition contexts, including end-diastolic and end-systolic cine frames from ACDC and basal, mid, and apical short-axis LGE slices from EMIDEC. This design provides broad coverage across cardiac phase, anatomical slice level, imaging sequence, and disease presentation. The resulting benchmark is substantially more domain-specific than general medical VQA datasets and is intended to test whether vision-language models can reason over the visual and clinical characteristics of cardiac MRI rather than relying only on broad medical or visual instruction-following ability.

The questions are organized around several clinically meaningful categories. These include disease and diagnosis questions, which assess recognition of conditions such as cardiomyopathy, myocardial infarction, and normal versus pathological appearance; modality and sequence questions, which evaluate whether models can distinguish cardiac MRI from other imaging modalities and identify cine or LGE acquisitions; cardiac phase questions, which focus on end-diastole and end-systole; anatomy and view questions, which involve cardiac chambers, myocardium, septum, apex, and short-axis slice interpretation; and other structured imaging questions, including scar localisation and basal/mid/apical slice-level identification. All samples are formatted as multiple-choice VQA examples and manually verified to ensure consistency between the image, question, candidate choices, and final answer.

To qualitatively illustrate the composition and clinical scope of the proposed Cardiac-MRI-VQA benchmark, Figures~\ref{fig:cardiac_modality_samples}--\ref{fig:cardiac_other_samples} provide representative examples from the five question families. These include modality/sequence identification, disease and diagnosis reasoning, cardiac phase recognition, anatomy/view understanding, and additional structured questions such as scar localisation and slice-level identification. Together, these examples show that the benchmark evaluates both relatively direct visual recognition skills and more clinically grounded cardiac MRI reasoning.

%% file: supp/G_detailed_results.tex
\section{Detailed Quantitative Results}

\begin{table}[h]\centering
\caption{Detailed results on the \textbf{CT} modality. ZS: Zero-Shot, NT: Neural Thicket, Ours: SWOGS }
\label{tab:omni-ct}
\scriptsize
\setlength{\tabcolsep}{3.5pt}
\fitcolumn{%
\begin{tabular}{lr|ccc|ccc}
\toprule
 & & \multicolumn{3}{c|}{Qwen2.5-VL-3B-Instruct} & \multicolumn{3}{c}{Qwen2.5-VL-7B-Instruct} \\
\textbf{Dataset} & \textbf{N} & ZS & NT & Ours & ZS & NT & Ours \\
\midrule
RadImageNet         & 2817 & 56.19 & 62.05 & 62.94 & 60.45 & 62.62 & 74.09 \\
Chest CT Scan       & 188  & 42.02 & 38.83 & 46.81 & 36.17 & 39.89 & 53.19 \\
SARS-CoV-2 CT-scan  & 187  & 62.57 & 69.52 & 77.54 & 57.75 & 69.52 & 78.07 \\
Covid CT            & 25   & 72.00 & 76.00 & 85.71 & 68.00 & 68.00 & 79.59 \\
\midrule
\textbf{Overall} & 3217 & 55.86 & 61.24 & 63.02 & 58.94 & 61.73 & 73.14 \\
\bottomrule
\end{tabular}%
}
\end{table}

\begin{table}[h]\centering
\caption{Detailed results on the \textbf{MRI} modality. ZS: Zero-Shot, NT: Neural Thicket, Ours: SWOGS }
\label{tab:omni-mr}
\scriptsize
\setlength{\tabcolsep}{3.5pt}
\fitcolumn{%
\begin{tabular}{lr|ccc|ccc}
\toprule
 & & \multicolumn{3}{c|}{Qwen2.5-VL-3B-Instruct} & \multicolumn{3}{c}{Qwen2.5-VL-7B-Instruct} \\
\textbf{Dataset} & \textbf{N} & ZS & NT & Ours & ZS & NT & Ours \\
\midrule
RadImageNet & 6370 & 49.72 & 62.39 & 66.64 & 45.70 & 53.50 & 57.39 \\
\bottomrule
\end{tabular}%
}
\end{table}

\begin{table}[h]\centering
\caption{Detailed results on the \textbf{XRay} modality. ZS: Zero-Shot, NT: Neural Thicket, Ours: SWOGS }
\label{tab:omni-xray}
\scriptsize
\setlength{\tabcolsep}{3.5pt}
\fitcolumn{%
\begin{tabular}{lr|ccc|ccc}
\toprule
 & & \multicolumn{3}{c|}{Qwen2.5-VL-3B-Instruct} & \multicolumn{3}{c}{Qwen2.5-VL-7B-Instruct} \\
\textbf{Dataset} & \textbf{N} & ZS & NT & Ours & ZS & NT & Ours \\
\midrule
RUS CHN                  & 393 & 34.86 & 43.51 & 57.51 & 44.53 & 51.15 & 53.94 \\
Mura                     & 309 & 71.84 & 85.44 & 96.12 & 72.82 & 73.46 & 93.53 \\
Chest X-Ray PA           & 200 & 62.00 & 68.00 & 78.50 & 68.00 & 74.00 & 73.00 \\
CoronaHack               & 141 & 75.18 & 89.36 & 97.87 & 85.11 & 87.23 & 89.36 \\
OCT \& X-Ray 2017        & 129 & 81.40 & 89.92 & 93.02 & 87.60 & 91.47 & 93.02 \\
Covid19 heywhale         & 125 & 60.80 & 71.20 & 76.00 & 65.60 & 66.40 & 73.60 \\
Knee Osteoarthritis      & 124 & 90.32 & 99.19 & 99.19 & 98.39 & 100.00 & 100.00 \\
COVIDx CXR-4             & 86  & 67.44 & 66.28 & 58.14 & 59.30 & 67.44 & 66.28 \\
Pulmonary Chest Shenzhen & 49  & 77.55 & 89.80 & 87.76 & 71.43 & 81.63 & 89.80 \\
MIAS                     & 31  & 87.10 & 90.32 & 96.77 & 77.42 & 90.32 & 100.00 \\
Covid-19 tianchi         & 18  & 50.00 & 77.78 & 94.44 & 55.56 & 66.67 & 72.22 \\
Pulmonary Chest MC       & 10  & 50.00 & 60.00 & 60.00 & 50.00 & 50.00 & 80.00 \\
\midrule
\textbf{Overall} & 1615 & 63.10 & 72.69 & 80.62 & 67.99 & 72.26 & 78.14 \\
\bottomrule
\end{tabular}%
}
\end{table}

\begin{table}[h]\centering
\caption{Detailed results on the \textbf{Ultrasound} modality. ZS: Zero-Shot, NT: Neural Thicket, Ours: SWOGS }
\label{tab:omni-us}
\scriptsize
\setlength{\tabcolsep}{3.5pt}
\fitcolumn{%
\begin{tabular}{lr|ccc|ccc}
\toprule
 & & \multicolumn{3}{c|}{Qwen2.5-VL-3B-Instruct} & \multicolumn{3}{c}{Qwen2.5-VL-7B-Instruct} \\
\textbf{Dataset} & \textbf{N} & ZS & NT & Ours & ZS & NT & Ours \\
\midrule
RadImageNet & 2074 & 31.49 & 37.27 & 35.54 & 33.85 & 34.67 & 37.32 \\
\bottomrule
\end{tabular}%
}
\end{table}

\begin{table}[h]\centering
\caption{Detailed results on the \textbf{Dermoscopy} modality. ZS: Zero-Shot, NT: Neural Thicket, Ours: SWOGS }
\label{tab:omni-derm}
\scriptsize
\setlength{\tabcolsep}{3.5pt}
\fitcolumn{%
\begin{tabular}{lr|ccc|ccc}
\toprule
 & & \multicolumn{3}{c|}{Qwen2.5-VL-3B-Instruct} & \multicolumn{3}{c}{Qwen2.5-VL-7B-Instruct} \\
\textbf{Dataset} & \textbf{N} & ZS & NT & Ours & ZS & NT & Ours \\
\midrule
ISIC2019                  & 353 & 46.18 & 60.34 & 79.04 & 48.16 & 60.06 & 73.65 \\
ISIC2020                  & 325 & 30.77 & 48.62 & 50.77 & 26.77 & 44.62 & 39.69 \\
Fitzpatrick 17k           & 297 & 54.21 & 64.31 & 62.29 & 48.15 & 58.59 & 65.99 \\
ISBI2016                  & 131 & 54.96 & 58.02 & 58.78 & 47.33 & 62.60 & 54.96 \\
PAD-UFES-20               & 104 & 52.88 & 51.92 & 70.19 & 46.15 & 61.54 & 76.92 \\
ISIC2018                  & 57  & 63.16 & 75.44 & 82.46 & 66.67 & 71.93 & 78.95 \\
Monkeypox Skin Image 2022 & 39  & 53.85 & 53.85 & 64.10 & 41.03 & 53.85 & 76.92 \\
\midrule
\textbf{Overall (weighted)} & 1306 & 46.55 & 57.89 & 65.16 & 43.19 & 56.58 & 62.17 \\
\bottomrule
\end{tabular}%
}
\end{table}

\begin{table}[h]\centering
\caption{Detailed results on the \textbf{Fundus} modality. ZS: Zero-Shot, NT: Neural Thicket, Ours: SWOGS }
\label{tab:omni-fundus}
\scriptsize
\setlength{\tabcolsep}{3.5pt}
\fitcolumn{%
\begin{tabular}{lr|ccc|ccc}
\toprule
 & & \multicolumn{3}{c|}{Qwen2.5-VL-3B-Instruct} & \multicolumn{3}{c}{Qwen2.5-VL-7B-Instruct} \\
\textbf{Dataset} & \textbf{N} & ZS & NT & Ours & ZS & NT & Ours \\
\midrule
Diabetic Retinopathy & 422 & 29.62 & 58.06 & 82.46  & 40.76 & 55.45 & 66.35 \\
Yangxi               & 319 & 57.37 & 68.65 & 90.91  & 60.50 & 61.44 & 81.82 \\
OLIVES               & 124 & 63.71 & 67.74 & 62.90  & 66.13 & 67.74 & 66.94 \\
PALM2019             & 87  & 36.78 & 48.28 & 68.97  & 45.98 & 60.92 & 75.86 \\
JSIEC                & 48  & 22.92 & 39.58 & 52.08  & 41.67 & 47.92 & 70.83 \\
ACRIMA               & 35  & 37.14 & 54.29 & 88.57  & 34.29 & 48.57 & 74.29 \\
DeepDRiD             & 23  & 47.83 & 95.65 & 100.00 & 91.30 & 100.00 & 100.00 \\
DRIMDB               & 21  & 52.38 & 57.14 & 61.90  & 57.14 & 52.38 & 61.90 \\
Adam Challenge       & 19  & 57.89 & 84.21 & 94.74  & 68.42 & 94.74 & 89.47 \\
\midrule
\textbf{Overall} & 1098 & 43.35 & 61.75 & 80.69 & 51.46 & 60.02 & 73.13 \\
\bottomrule
\end{tabular}%
}
\end{table}

\begin{table}[h]\centering
\caption{Detailed results on the \textbf{OCT} modality. ZS: Zero-Shot, NT: Neural Thicket, Ours: SWOGS }
\label{tab:omni-oct}
\scriptsize
\setlength{\tabcolsep}{3.5pt}
\fitcolumn{%
\begin{tabular}{lr|ccc|ccc}
\toprule
 & & \multicolumn{3}{c|}{Qwen2.5-VL-3B-Instruct} & \multicolumn{3}{c}{Qwen2.5-VL-7B-Instruct} \\
\textbf{Dataset} & \textbf{N} & ZS & NT & Ours & ZS & NT & Ours \\
\midrule
Retinal OCT-C8     & 742 & 47.84 & 59.03 & 77.76 & 35.31 & 51.62 & 59.57 \\
OCT \& X-Ray 2017  & 106 & 46.23 & 64.15 & 66.98 & 41.51 & 53.77 & 70.75 \\
\midrule
\textbf{Overall} & 848 & 47.64 & 59.67 & 76.42 & 36.08 & 51.89 & 60.97 \\
\bottomrule
\end{tabular}%
}
\end{table}

\begin{table}[h]\centering
\caption{Detailed results on the \textbf{Microscopy} modality. ZS: Zero-Shot, NT: Neural Thicket, Ours: SWOGS }
\label{tab:omni-micro}
\scriptsize
\setlength{\tabcolsep}{3.5pt}
\fitcolumn{%
\begin{tabular}{lr|ccc|ccc}
\toprule
 & & \multicolumn{3}{c|}{Qwen2.5-VL-3B-Instruct} & \multicolumn{3}{c}{Qwen2.5-VL-7B-Instruct} \\
\textbf{Dataset} & \textbf{N} & ZS & NT & Ours & ZS & NT & Ours \\
\midrule
MHSMA              & 265 & 58.87 & 59.25 & 59.62 & 67.55 & 77.74 & 76.60 \\
CRC100k            & 259 & 47.49 & 57.53 & 67.57 & 49.81 & 59.46 & 63.71 \\
Blood Cell         & 236 & 43.22 & 49.15 & 47.46 & 55.08 & 62.29 & 63.56 \\
BreakHis           & 137 & 45.99 & 56.20 & 53.28 & 48.18 & 54.01 & 57.66 \\
BioMediTech        & 97  & 70.10 & 81.44 & 91.75 & 65.98 & 85.57 & 87.63 \\
ALL Challenge      & 61  & 36.07 & 37.70 & 40.98 & 39.34 & 44.26 & 67.21 \\
MAlig Lymph        & 28  & 60.71 & 78.57 & 89.29 & 57.14 & 64.29 & 85.71 \\
HuSHeM             & 14  & 71.43 & 92.86 & 85.71 & 71.43 & 78.57 & 85.71 \\
NLM- Malaria Data  & 13  & 53.85 & 76.92 & 84.62 & 61.54 & 84.62 & 100.00 \\
\midrule
\textbf{Overall} & 1110 & 51.17 & 58.20 & 61.26 & 56.40 & 65.86 & 69.55 \\
\bottomrule
\end{tabular}%
}
\end{table}

\begin{table}[t]
\centering
\caption{Performance analysis based on different question types (covering Anatomy, Disease, Lesion, Modality, and other biological attributes), comparing Zero-Shot (ZS), Neural Thicket (NT) , and the proposed SWOGS (ours) at Qwen2.5-VL-3B and Qwen2.5-VL-7B.}
\label{tab:per_qt_3b_7b}
\setlength{\tabcolsep}{3pt}
\renewcommand{\arraystretch}{1.05}
\scriptsize
\begin{tabular}{l l ccc c ccc}
\toprule
 & & \multicolumn{3}{c}{\textbf{Qwen2.5-VL-3B}} & & \multicolumn{3}{c}{\textbf{Qwen2.5-VL-7B}} \\
\cmidrule(lr){3-5}\cmidrule(lr){7-9}
\textbf{Modality} & \textbf{QT} & ZS & NT & Ours & & ZS & NT & Ours \\
\midrule
\multirow{5}{*}{Fundus}
 & Anatomy  & 52.63 & 63.16  & \textbf{68.42} & & \textbf{68.42} & 63.16  & 57.89 \\
 & Disease  & 32.26 & 54.84  & \textbf{67.74} & & 38.71 & 61.29  & 64.52 \\
 & Lesion   & 29.76 & 57.14  & \textbf{84.52} & & 42.86 & 47.62  & 60.71 \\
 & Modality & 69.23 & 100.00 & 97.44 & & 76.92 & 97.44  & \textbf{100.00} \\
 & OtherBio & 52.63 & 64.91  & \textbf{92.98} & & 57.89 & 52.63  & 73.68 \\
\midrule
\multirow{3}{*}{OCT}
 & Disease  & 37.50 & 54.55  & \textbf{78.41} & & 29.55 & 42.05  & 56.82 \\
 & Modality & 31.25 & \textbf{100.00} & \textbf{100.00} & & 50.00 & 68.75  & 93.75 \\
 & OtherBio & 53.52 & 52.11  & \textbf{83.10} & & 38.03 & 61.97  & 61.97 \\
\midrule
\multirow{4}{*}{Microscopy}
 & Anatomy  & 39.29 & 47.62  & 54.76 & & 41.67 & \textbf{55.95} & \textbf{55.95} \\
 & Disease  & 53.41 & 63.64  & 62.50 & & 56.82 & 68.18  & \textbf{77.27} \\
 & Modality & 70.59 & 82.35  & 79.41 & & 82.35 & \textbf{97.06} & 94.12 \\
 & OtherBio & 71.43 & 78.57  & 78.57 & & 78.57 & \textbf{85.71} & 78.57 \\
\midrule
\multirow{3}{*}{Dermoscopy}
 & Anatomy  & \textbf{100.00} & \textbf{100.00} & \textbf{100.00} & & \textbf{100.00} & \textbf{100.00} & \textbf{100.00} \\
 & Disease  & 36.55 & 45.18  & 52.28 & & 39.59 & 44.67  & \textbf{54.31} \\
 & Modality & 73.47 & \textbf{100.00} & \textbf{100.00} & & 57.14 & \textbf{100.00} & \textbf{100.00} \\
\midrule
\multirow{3}{*}{X-Ray}
 & Anatomy  & 68.21 & 67.55  & 76.82 & & 70.20 & \textbf{78.81} & 77.48 \\
 & Disease  & 53.60 & 71.20  & \textbf{76.80} & & 61.60 & 56.80  & 71.20 \\
 & Modality & 81.16 & 94.20  & 98.55 & & 98.55 & \textbf{100.00} & \textbf{100.00} \\
\midrule
\multirow{2}{*}{Ultrasound}
 & Anatomy  & 29.37 & 29.63  & 26.46 & & 28.31 & 27.51  & \textbf{29.89} \\
 & Modality & 73.68 & \textbf{100.00} & \textbf{100.00} & & 97.37 & \textbf{100.00} & \textbf{100.00} \\
\midrule
\multirow{5}{*}{CT}
 & Anatomy  & 72.73 & 81.82  & \textbf{100.00} & & 63.64 & 81.82  & \textbf{100.00} \\
 & Disease  & 54.11 & 58.13  & 58.32 & & 56.02 & 54.88  & \textbf{66.73} \\
 & Lesion   & 37.50 & \textbf{50.00} & \textbf{50.00} & & 25.00 & 37.50  & 37.50 \\
 & Modality & 73.61 & 93.06  & \textbf{97.22} & & 79.17 & 95.83  & \textbf{97.22} \\
 & OtherBio & 69.23 & 61.54  & \textbf{76.92} & & 15.38 & 46.15  & 53.85 \\
\midrule
\multirow{2}{*}{MR}
 & Disease  & 46.44 & 57.71  & \textbf{59.96} & & 42.65 & 50.05  & 54.55 \\
 & Modality & 62.96 & 97.78  & \textbf{100.00} & & 83.70 & 99.26  & 99.26 \\
\bottomrule
\end{tabular}
\end{table}

\begin{figure*}[t]
  \centering
  \includegraphics[width=\textwidth]{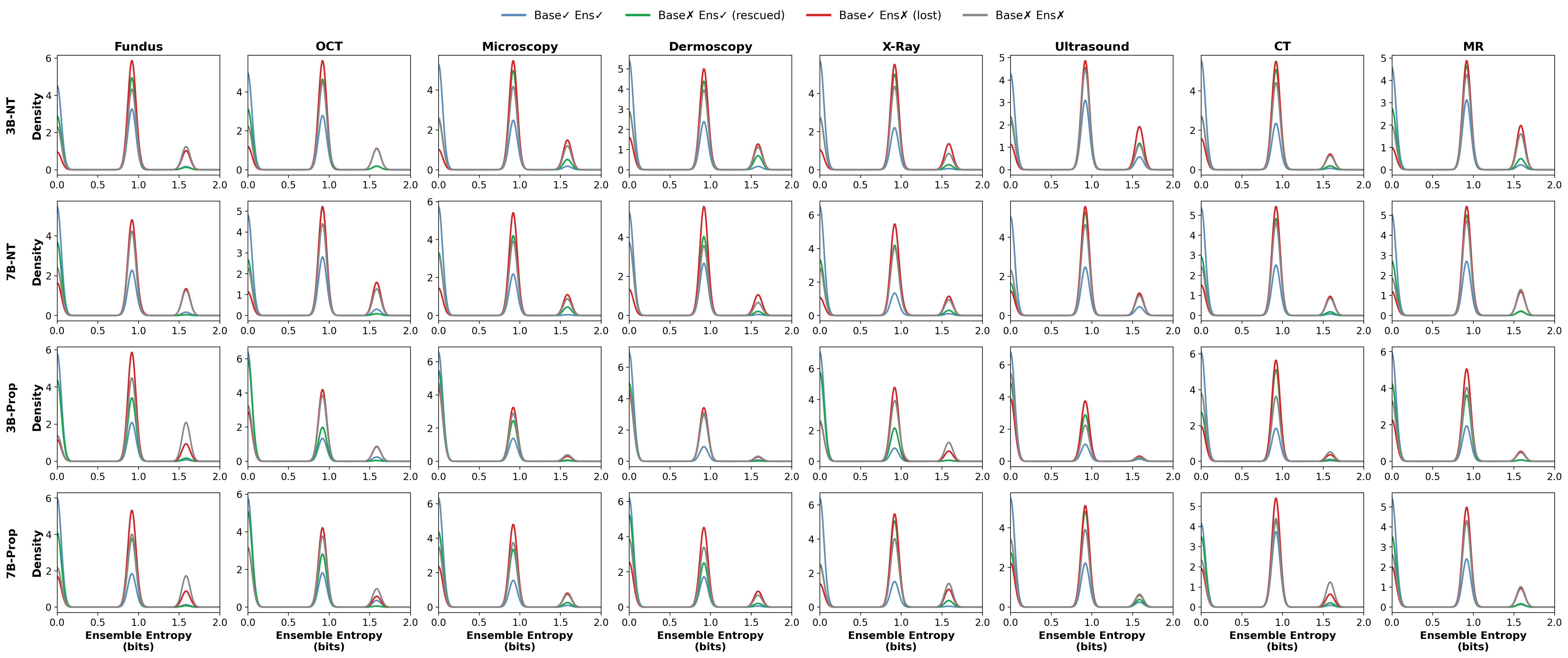}
  \caption{\textbf{Ensemble-entropy density by outcome category, $K=3$.}
  Per-sample entropy of the $K=3$ member-vote distribution on each of the
  eight modalities (columns) for four model$\times$method
  configurations (rows): Qwen2.5-VL-3B with the basic Neural-Thicket baseline
  (3B-NT), Qwen2.5-VL-7B with NT (7B-NT), and the proposed SWOGS at both scales (3B-Prop, 7B-Prop). Curves are coloured by the
  joint base/ensemble outcome: both correct, rescued by the ensemble,
  lost by the ensemble, both wrong.}
  \label{fig:entropy_density_K3}
\end{figure*}

\begin{figure*}[t]
  \centering
  \includegraphics[width=\textwidth]{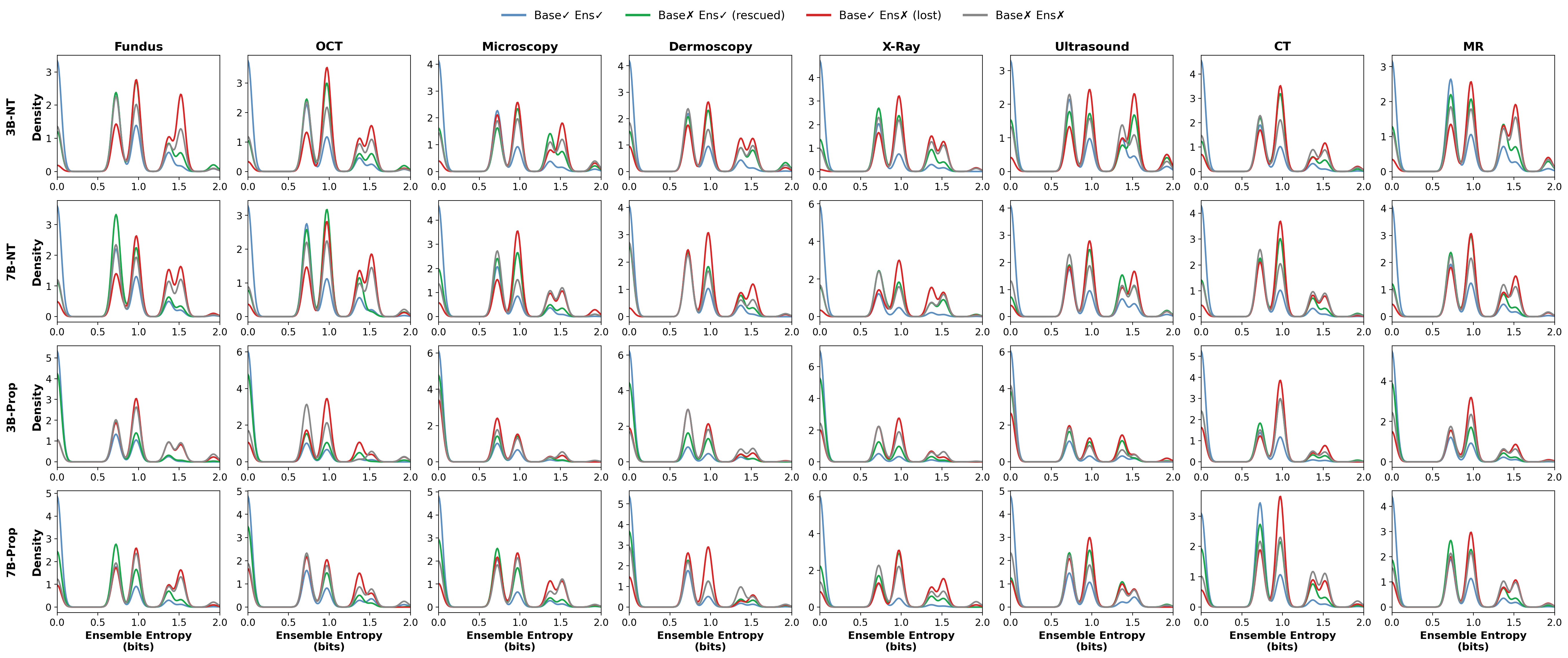}
  \caption{\textbf{Ensemble-entropy density by outcome category, $K=5$.}. Per-sample entropy of the $K=5$ member-vote distribution on each of the
  eight modalities (columns) for four model$\times$method
  configurations (rows): Qwen2.5-VL-3B with the basic Neural-Thicket baseline
  (3B-NT), Qwen2.5-VL-7B with NT (7B-NT), and the proposed SWOGS at both scales (3B-Prop, 7B-Prop). Rescued samples (green) cluster at moderate entropy, \textbf{indicating
  that the proposed SWOGS recovers many base-model errors precisely in the
  regime of mild ensemble disagreement.}}
  \label{fig:entropy_density_K5}
\end{figure*}

\begin{figure*}[t]
  \centering
  \includegraphics[width=\textwidth]{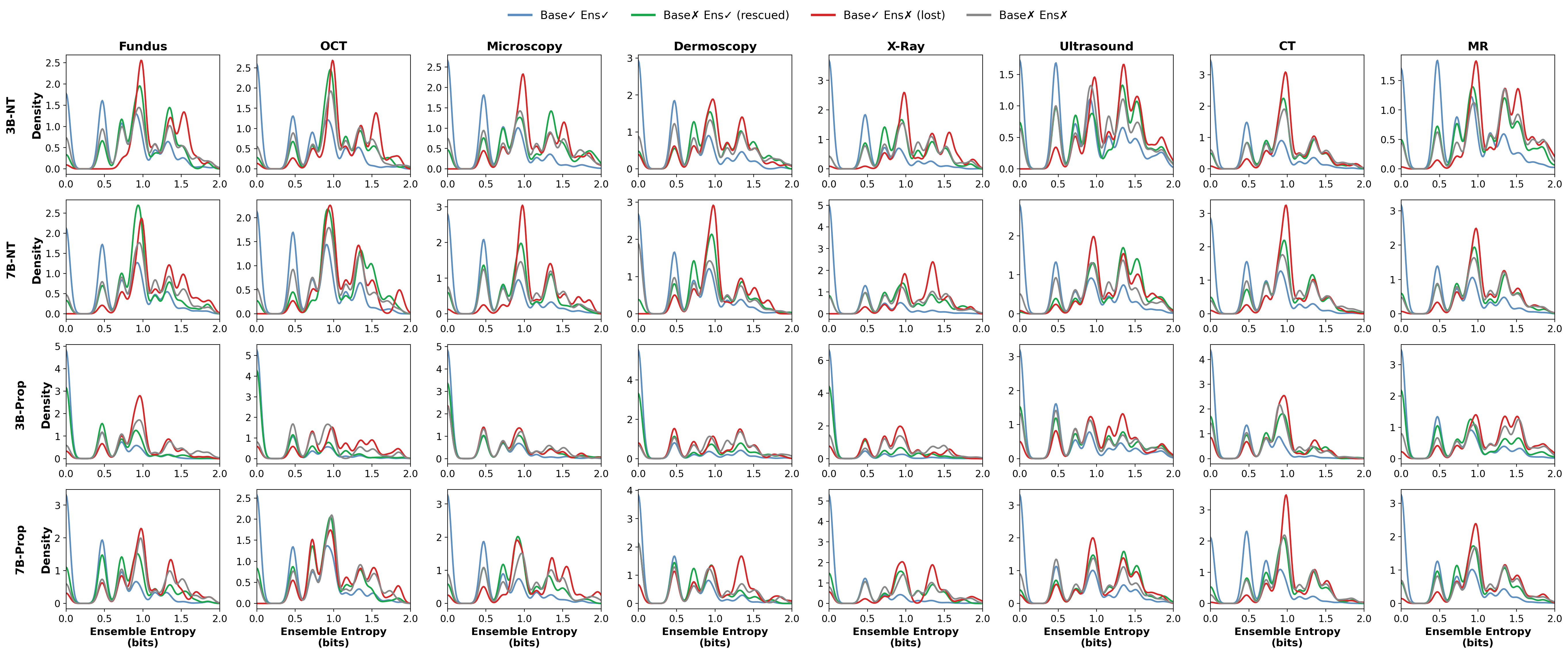}
  \caption{\textbf{Ensemble-entropy density by outcome category, $K=10$.} Per-sample entropy of the $K=10$ member-vote distribution on each of the
  eight modalities (columns) for four model$\times$method
  configurations (rows): Qwen2.5-VL-3B with the basic Neural-Thicket baseline
  (3B-NT), Qwen2.5-VL-7B with NT (7B-NT), and the proposed SWOGS at both scales (3B-Prop, 7B-Prop).
  \textbf{At larger $K$ the proposed SWOGS pushes both correct
  populations (blue) and rescued samples (green) towards lower entropy,
  whereas the NT baseline retains a heavier tail of high-entropy
  ``lost'' (red) cases.}}
  \label{fig:entropy_density_K10}
\end{figure*}

\begin{figure*}[t]
  \centering
  \includegraphics[width=\textwidth]{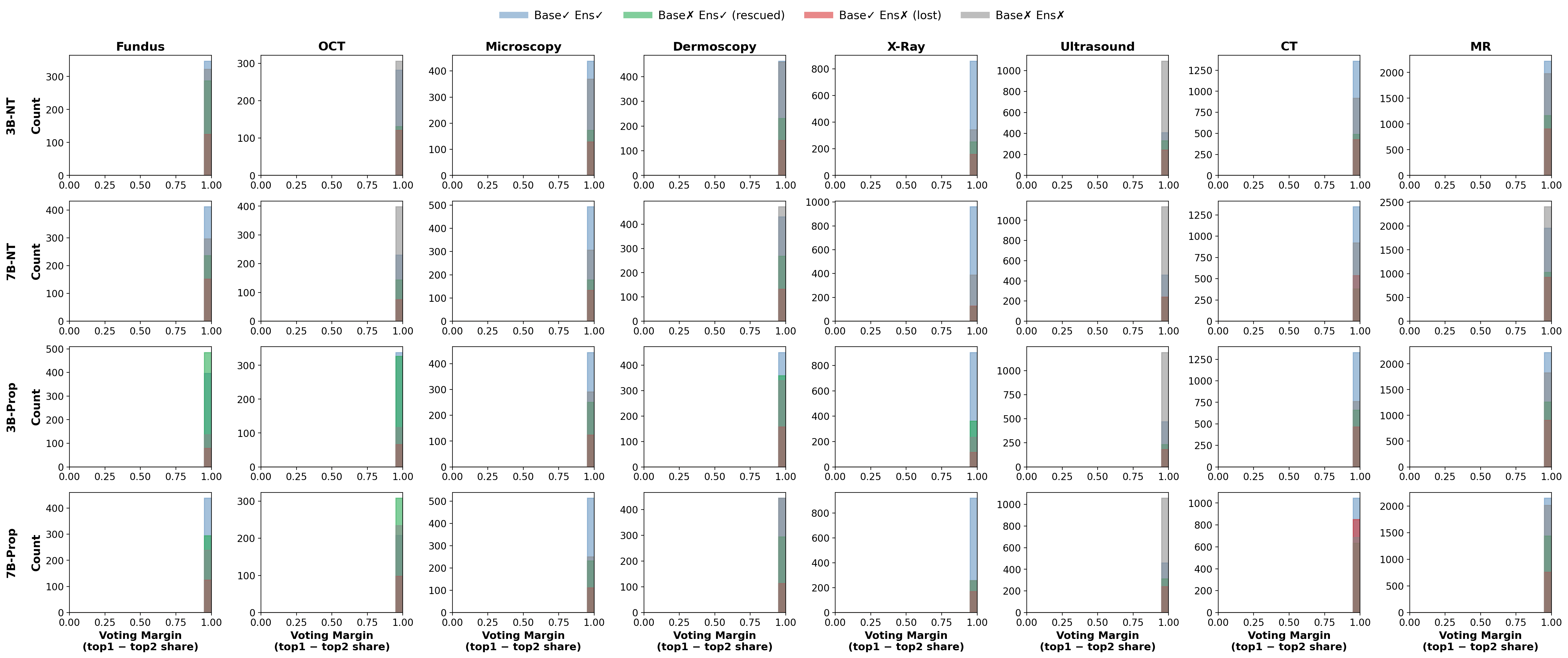}
  \caption{\textbf{Voting-margin distribution by outcome category, $K=1$.}
  Per-sample margin (top-1 minus top-2 vote share) split by joint
  base/ensemble outcome. With a single member ($K=1$) the margin is
  trivially $1$ for every sample, so the distributions reduce to outcome
  counts. This panel acts as a baseline reference for the $K>1$ figures.}
  \label{fig:margin_K1}
\end{figure*}

\begin{figure*}[t]
  \centering
  \includegraphics[width=\textwidth]{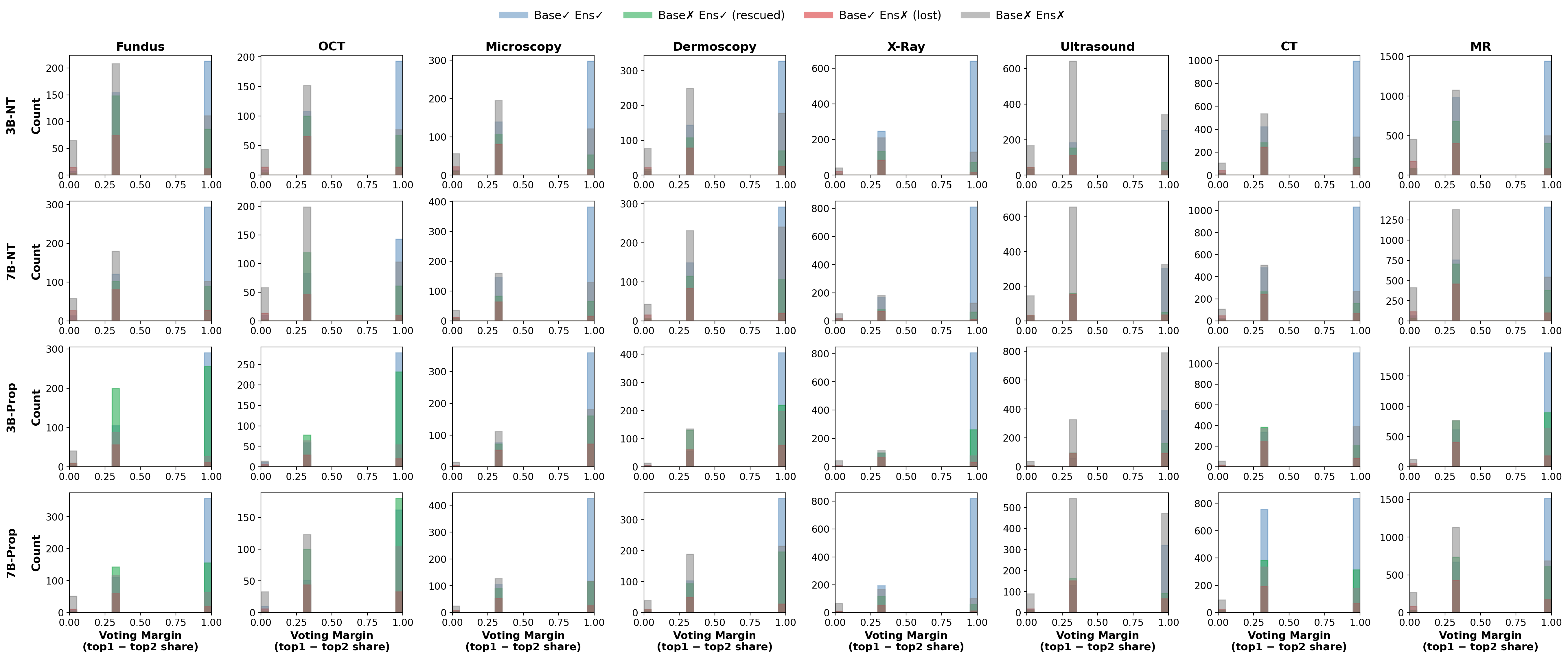}
  \caption{\textbf{Voting-margin distribution by outcome category, $K=3$.} Rescued samples
  (green) sit at substantially higher margins under the proposed SWOGS
  than under the NT baseline, indicating more decisive correct
  recoveries.}
  \label{fig:margin_K3}
\end{figure*}

\begin{figure*}[t]
  \centering
  \includegraphics[width=\textwidth]{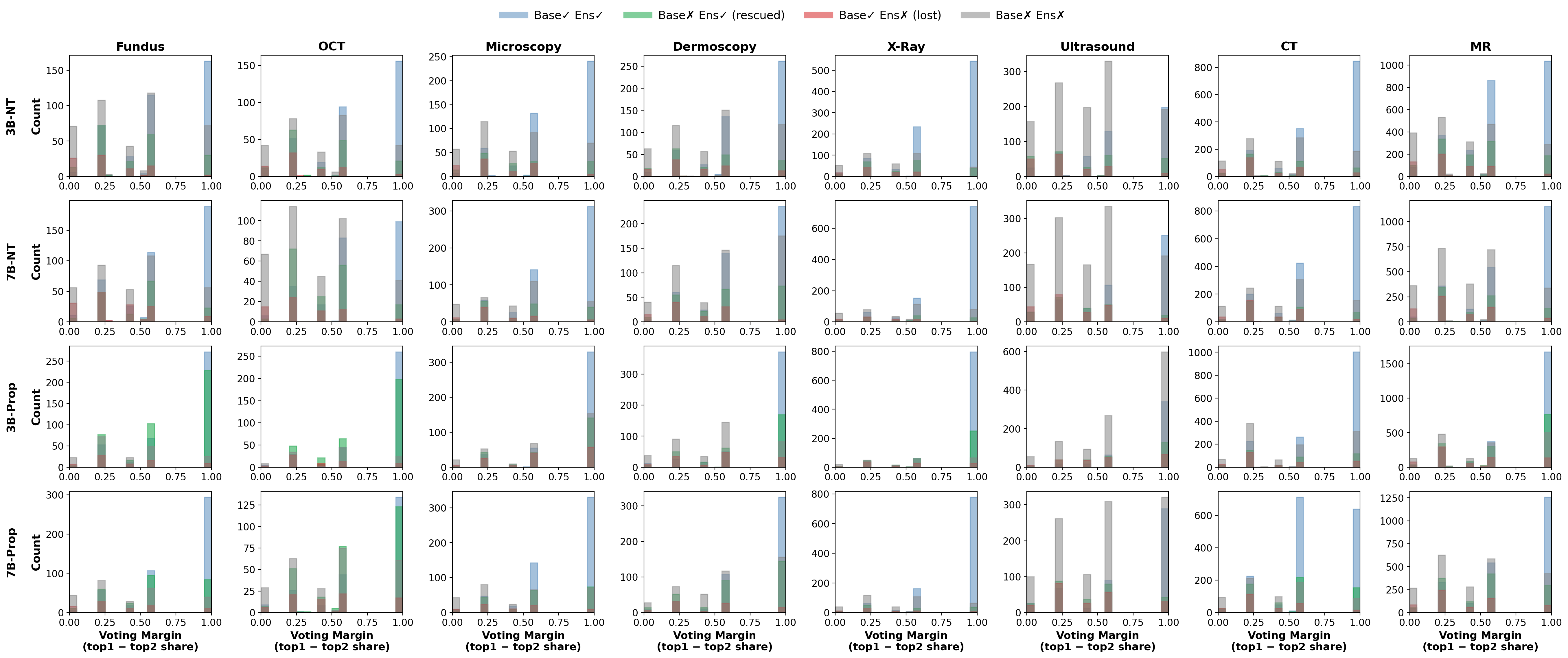}
  \caption{\textbf{Voting-margin distribution by outcome category, $K=5$.} The lost (red) and both-wrong (grey) populations
  concentrate at low margins, consistent with these being inherently
  ambiguous cases for the underlying VLM.}
  \label{fig:margin_K5}
\end{figure*}

\begin{figure*}[t]
  \centering
  \includegraphics[width=\textwidth]{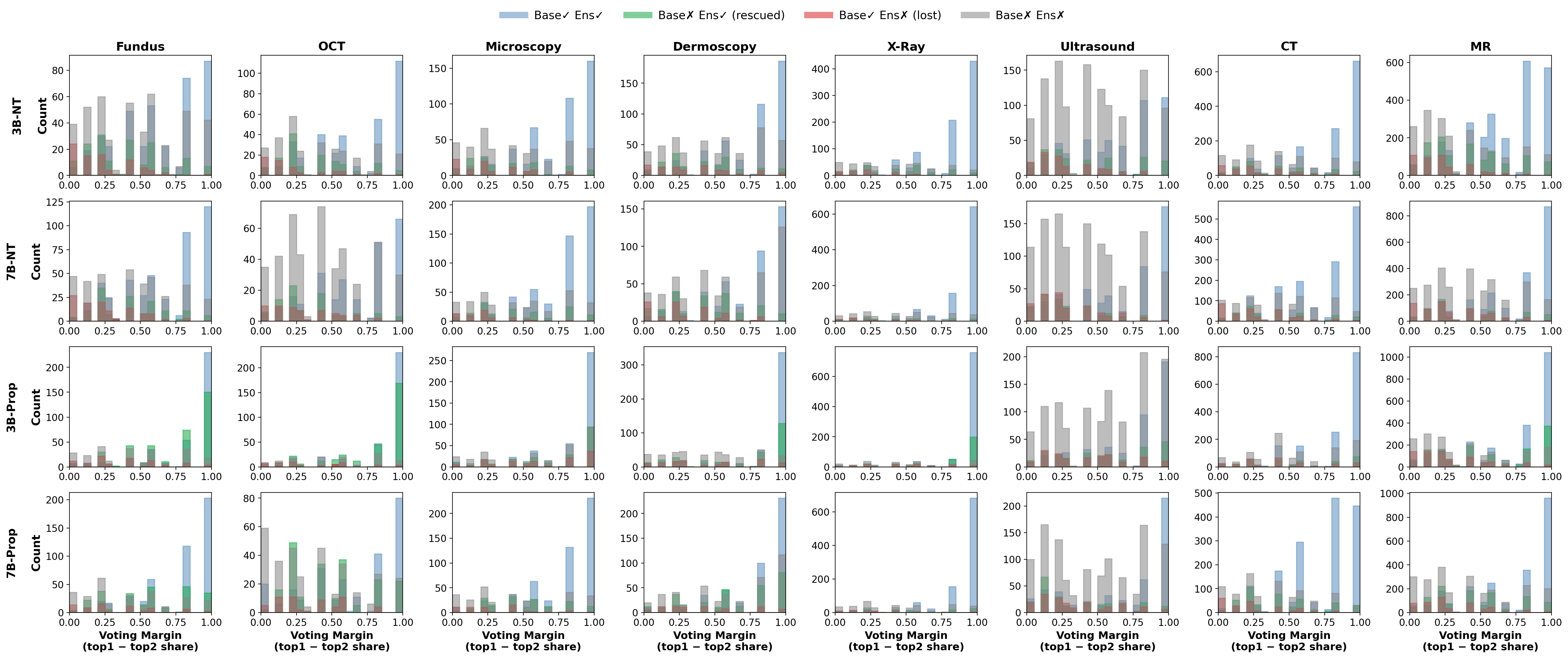}
  \caption{\textbf{Voting-margin distribution by outcome category, $K=10$.} The proposed SWOGS produces a
  pronounced rightward shift of the both-correct (blue) and rescued (green)
  populations, supporting the use of voting margin as a confidence signal
  for selective prediction.}
  \label{fig:margin_K10}
\end{figure*}

\begin{figure*}[t]
  \centering
  \includegraphics[width=\textwidth]{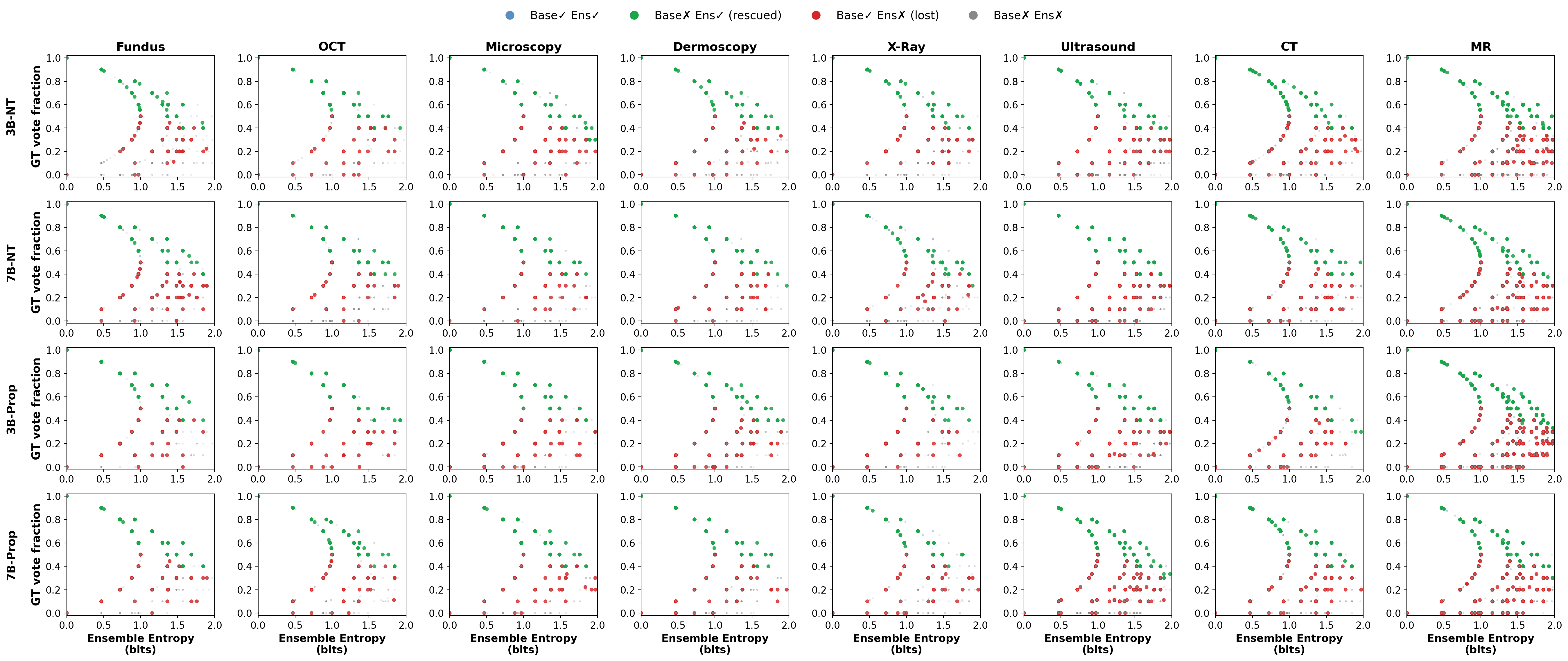}
  \caption{\textbf{Ensemble entropy vs.\ ground-truth vote fraction, $K=10$.}
  Each point is one test sample; horizontal axis is member-vote entropy and
  vertical axis is the fraction of members that match the ground truth.
  Rescued and lost samples are emphasised. The proposed SWOGS pulls rescued points toward higher GT-vote fractions and away
  from the high-entropy region populated by lost samples.}
  \label{fig:ent_vs_gtvote_K10}
\end{figure*}

\begin{figure*}[t]
  \centering
  \includegraphics[width=\textwidth]{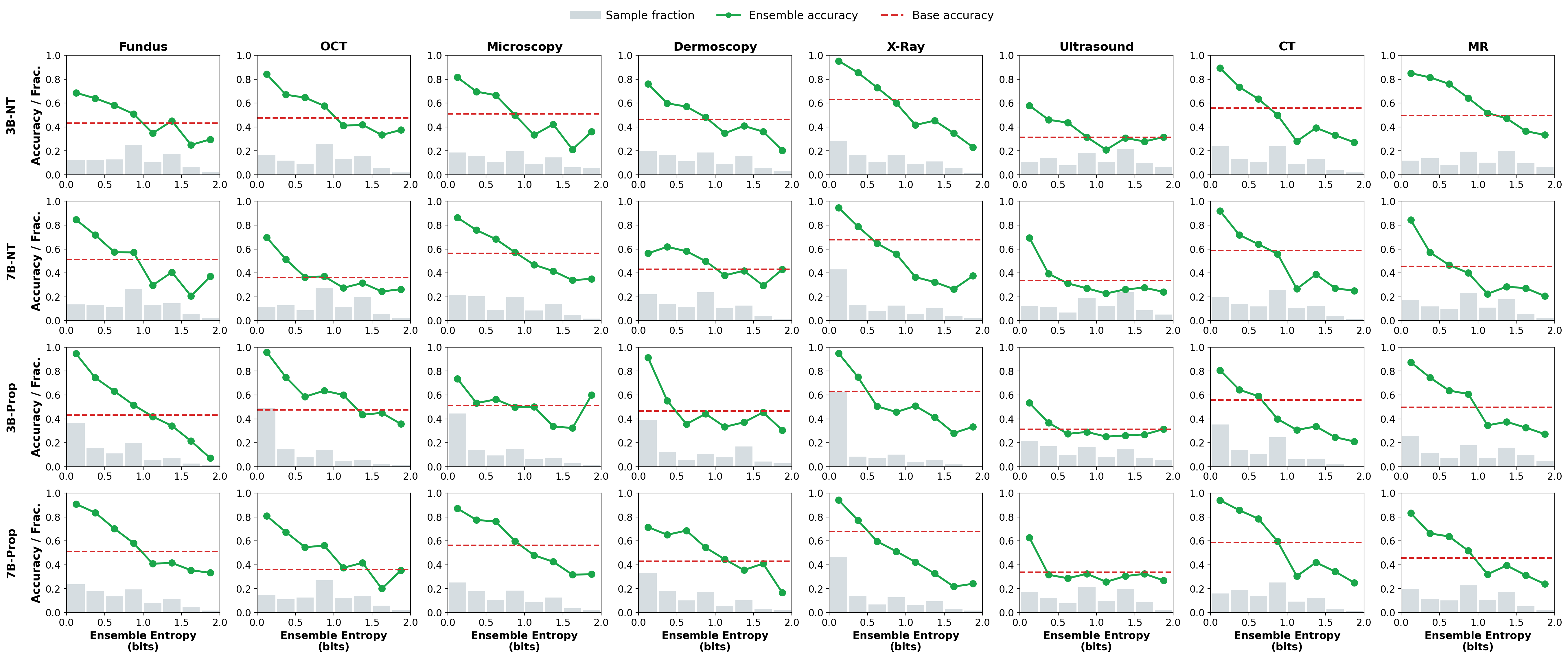}
  \caption{\textbf{Ensemble entropy vs.\ accuracy, $K=10$.}
  Samples are binned by their member-vote entropy; bars give the per-bin
  sample fraction and the green curve gives the within-bin ensemble
  accuracy. The dashed red line marks the unperturbed base-model
  accuracy. Across modalities, accuracy degrades monotonically with
  entropy under both methods, but the proposed SWOGS retains a far
  larger fraction of low-entropy samples and lifts the high-entropy
  accuracy floor.}
  \label{fig:ent_vs_acc_K10}
\end{figure*}

\begin{figure}[t]
  \centering
  \includegraphics[width=\columnwidth]{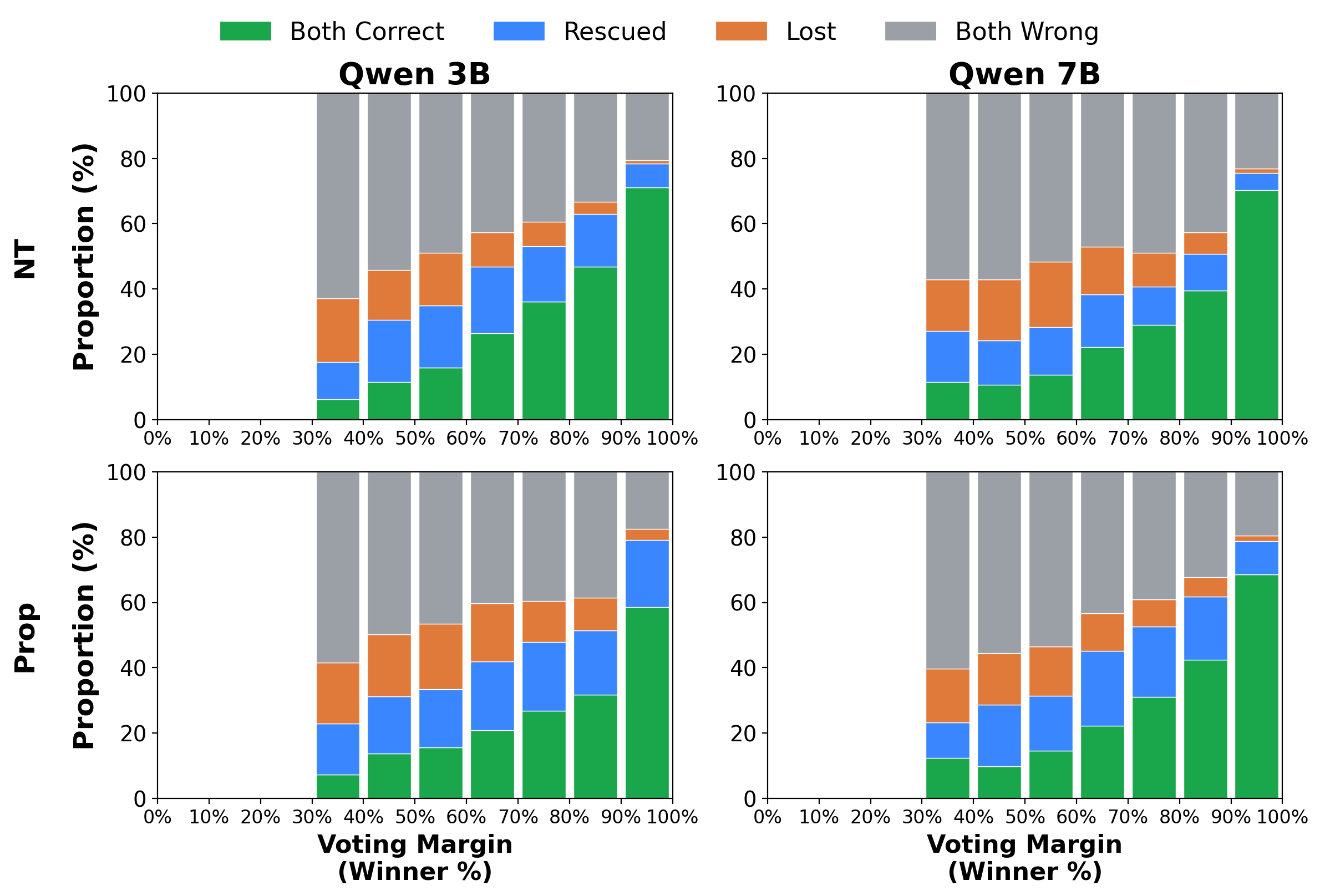}
  \caption{\textbf{Voting-margin composition, $K=10$.} Stacked
  percentage of samples in each outcome category (Both Correct,
  Rescued, Lost, Both Wrong) as a function of winner vote-share
  (10\% bins, x-axis), aggregated across all eight modalities. Rows:
  baseline Neural Thicket (NT) and the proposed SWOGS (Prop). Columns: Qwen2.5-VL-3B and -7B. Lost (orange) cases
  cluster in the moderate-confidence band.  The proposed SWOGS
  reduces this band relative to NT at both model scales.}
  \label{fig:margin_stacked_K10}
\end{figure}

Tables~\ref{tab:omni-ct}--\ref{tab:omni-micro} provide modality-wise results across CT, MRI, X-Ray, ultrasound, dermoscopy, fundus, OCT, and microscopy. Overall, SWOGS improves over both zero-shot inference and the Neural Thicket baseline across most modalities and model scales. The gains are especially pronounced for visually heterogeneous and fine-grained domains such as fundus, OCT, dermoscopy, X-Ray, and CT, indicating that sample-wise geometry-guided specialist discovery is particularly effective when the base VLM has partial but incomplete domain competence.

On CT, SWOGS improves Qwen2.5-VL-3B from 55.86\% zero-shot and 61.24\% Neural Thicket to 63.02\%, while Qwen2.5-VL-7B improves more substantially from 58.94\% zero-shot and 61.73\% Neural Thicket to 73.14\%. The largest dataset-level gains occur on SARS-CoV-2 CT-scan and Chest CT Scan, suggesting that SWOGS is effective for both general radiological classification and disease-specific CT recognition. On MRI, SWOGS also improves both backbones, raising Qwen2.5-VL-3B from 62.39\% to 66.64\% over Neural Thicket and Qwen2.5-VL-7B from 53.50\% to 57.39\%.

For X-Ray, SWOGS achieves strong overall gains, improving Qwen2.5-VL-3B from 63.10\% zero-shot and 72.69\% Neural Thicket to 80.62\%. The 7B model also improves from 72.26\% to 78.14\% over Neural Thicket. These gains are consistent across several datasets, including MURA, CoronaHack, OCT \& X-Ray 2017, MIAS, and Covid-19 Tianchi, although a few datasets such as COVIDx CXR-4 show weaker behaviour, indicating that local specialist discovery may still be sensitive to dataset-specific label structure or ambiguity.

In ultrasound, the results are more mixed. For Qwen2.5-VL-3B, SWOGS slightly underperforms Neural Thicket, while for Qwen2.5-VL-7B it improves from 34.67\% to 37.32\%. This suggests that ultrasound remains a challenging modality for the current adaptation strategy, possibly due to lower image contrast, higher acquisition variability, and weaker prior alignment in the underlying VLMs. In contrast, dermoscopy shows clear gains: SWOGS improves Qwen2.5-VL-3B from 57.89\% to 65.16\% and Qwen2.5-VL-7B from 56.58\% to 62.17\% over Neural Thicket, with particularly large improvements on ISIC2019, PAD-UFES-20, and Monkeypox Skin Image 2022.

The strongest improvements are observed in fundus and OCT. On fundus, SWOGS improves Qwen2.5-VL-3B from 61.75\% to 80.69\% and Qwen2.5-VL-7B from 60.02\% to 73.13\% over Neural Thicket. Large gains on Diabetic Retinopathy, Yangxi, PALM2019, ACRIMA, and DeepDRiD indicate that the discovered specialist directions capture clinically useful retinal features. On OCT, SWOGS improves Qwen2.5-VL-3B from 59.67\% to 76.42\% and Qwen2.5-VL-7B from 51.89\% to 60.97\%, demonstrating that the approach also transfers to layered retinal imaging. For microscopy, SWOGS improves the 3B model from 58.20\% to 61.26\% and the 7B model from 65.86\% to 69.55\%, with notable gains on CRC100k, BioMediTech, malignant lymphocyte, and malaria datasets.

Table~\ref{tab:per_qt_3b_7b} further breaks down performance by question type. Across modalities, SWOGS is especially effective on disease, lesion, and other biological-attribute questions, which require more domain-specific visual reasoning than simple modality recognition. For example, on fundus lesion questions, SWOGS improves Qwen2.5-VL-3B from 57.14\% under Neural Thicket to 84.52\%, and on OCT disease questions it improves from 54.55\% to 78.41\%. Modality questions are often near-saturated after adaptation, with both Neural Thicket and SWOGS frequently reaching close to 100\%, suggesting that the main headroom lies in clinically meaningful disease, lesion, and anatomical reasoning rather than coarse modality identification.

Figures~\ref{fig:entropy_density_K3}--\ref{fig:ent_vs_acc_K10} provide a complementary analysis of ensemble behaviour. The entropy-density plots show that rescued samples tend to occur at moderate entropy, indicating that SWOGS corrects many base-model errors in regions where ensemble members disagree mildly rather than completely. As $K$ increases, SWOGS shifts both-correct and rescued samples toward lower entropy, while the Neural Thicket baseline retains a heavier tail of high-entropy lost cases. This suggests that SWOGS not only improves accuracy but also produces more coherent specialist ensembles.

The voting-margin analyses in Figures~\ref{fig:margin_K1}--\ref{fig:margin_stacked_K10} support the same conclusion. For $K>1$, rescued samples under SWOGS generally exhibit higher voting margins than under Neural Thicket, indicating more decisive correct recoveries. Lost and both-wrong samples concentrate at lower margins, showing that margin can serve as a useful uncertainty signal. Finally, the entropy-versus-accuracy analysis shows that accuracy decreases as entropy increases, but SWOGS retains more low-entropy samples and improves the high-entropy accuracy floor. Together, these analyses indicate that SWOGS improves not only average predictive performance but also the reliability and separability of ensemble confidence signals. 

%% file: supp/H_qualitative.tex
\section{Qualitative Results}

\begin{figure*}[t]
  \centering
  \includegraphics[width=\textwidth,height=0.89\textheight,keepaspectratio]
    {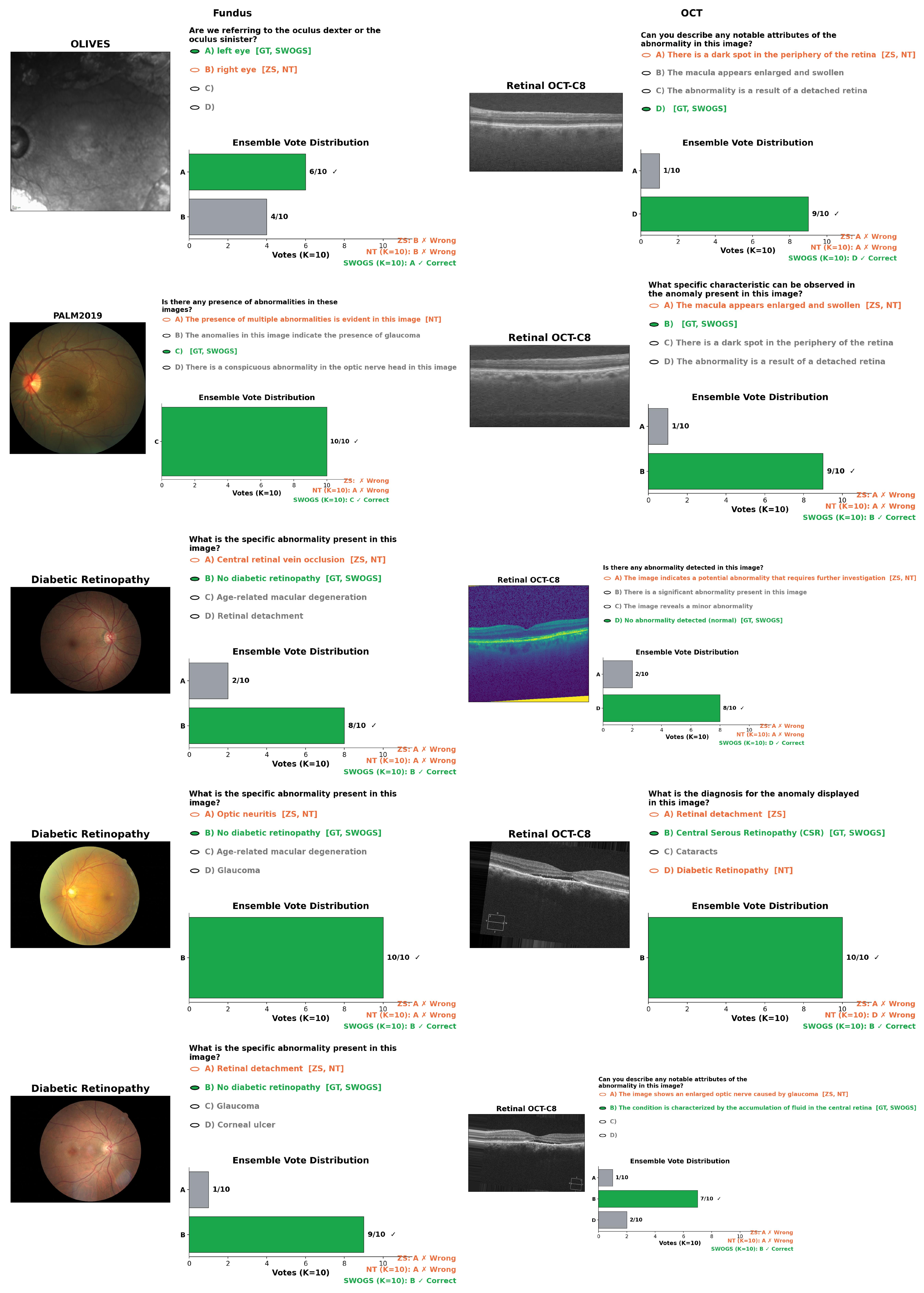}
  \caption{\textbf{Qualitative results showing the improvement of SWOGS model over the basic Neural Thicket on Qwen2.5-VL-3B --- Fundus and OCT.}
  Each panel shows one test sample where both the zero-shot base model (ZS) and the basic Neural Thicket
  ensemble (NT, $K=10$) predict the wrong option, while the proposed method (SWOGS, $K=10$)
  recovers the correct answer. Panels show the input image with its sub-dataset name, the four MCQ
  options annotated with the predictions of ZS, NT, SWOGS and the ground truth (GT), and the SWOGS
  $K=10$ vote distribution.}
  \label{fig:qual_3B_fundus_oct}
\end{figure*}

\begin{figure*}[t]
  \centering
  \includegraphics[width=\textwidth,height=0.89\textheight,keepaspectratio]
    {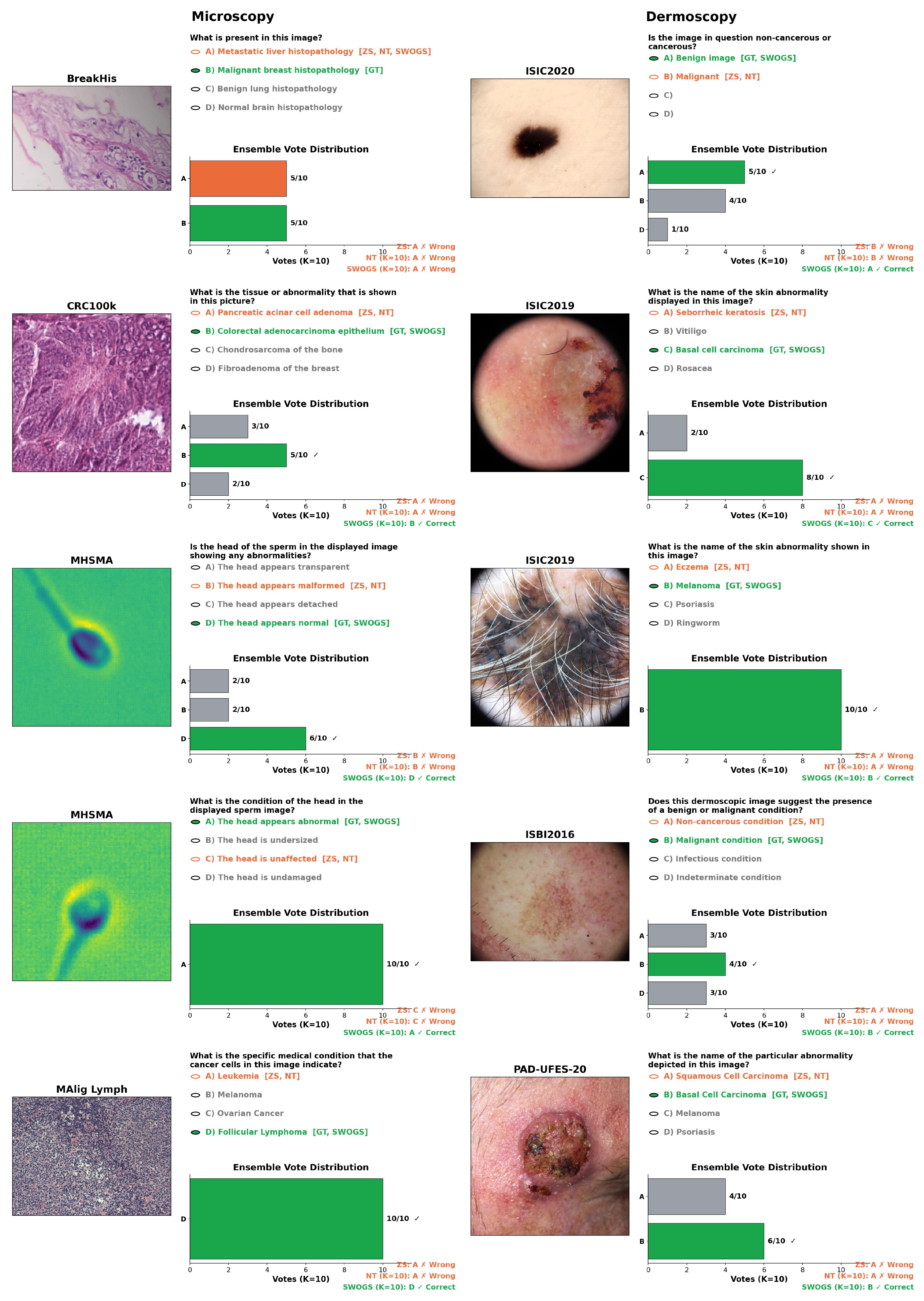}
  \caption{\textbf{Qualitative results showing the improvement of SWOGS model over the basic Neural Thicket on Qwen2.5-VL-3B --- Microscopy and Dermoscopy.} The microscopy column highlights tissue-type confusions that SWOGS
  resolves, while the dermoscopy column shows skin-lesion classifications where the basic
  thicket also adopts the error of the zero-shot model whereas our proposed method accurately identifies the correct option.}
  \label{fig:qual_3B_microscopy_derma}
\end{figure*}

\begin{figure*}[t]
  \centering
  \includegraphics[width=\textwidth,height=0.89\textheight,keepaspectratio]
    {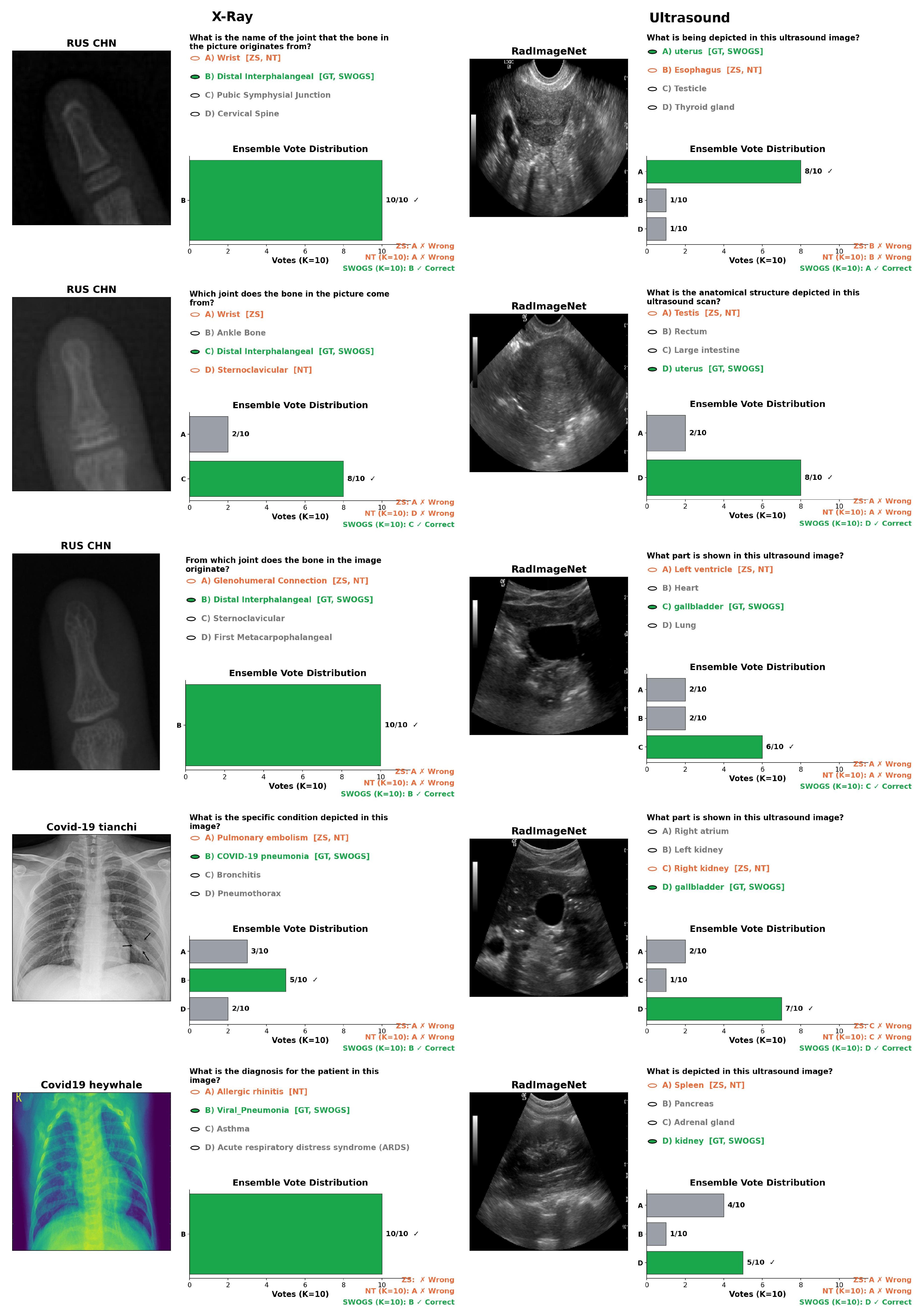}
  \caption{\textbf{Qualitative results showing the improvement of SWOGS model over the basic Neural Thicket on Qwen2.5-VL-3B --- X-Ray and Ultrasound.} SWOGS is particularly effective on the
  ultrasound anatomy questions, where the basic thicket inherits the base model's anatomical
  mis-identification.}
  \label{fig:qual_3B_xray_us}
\end{figure*}

\begin{figure*}[t]
  \centering
  \includegraphics[width=\textwidth,height=0.89\textheight,keepaspectratio]
    {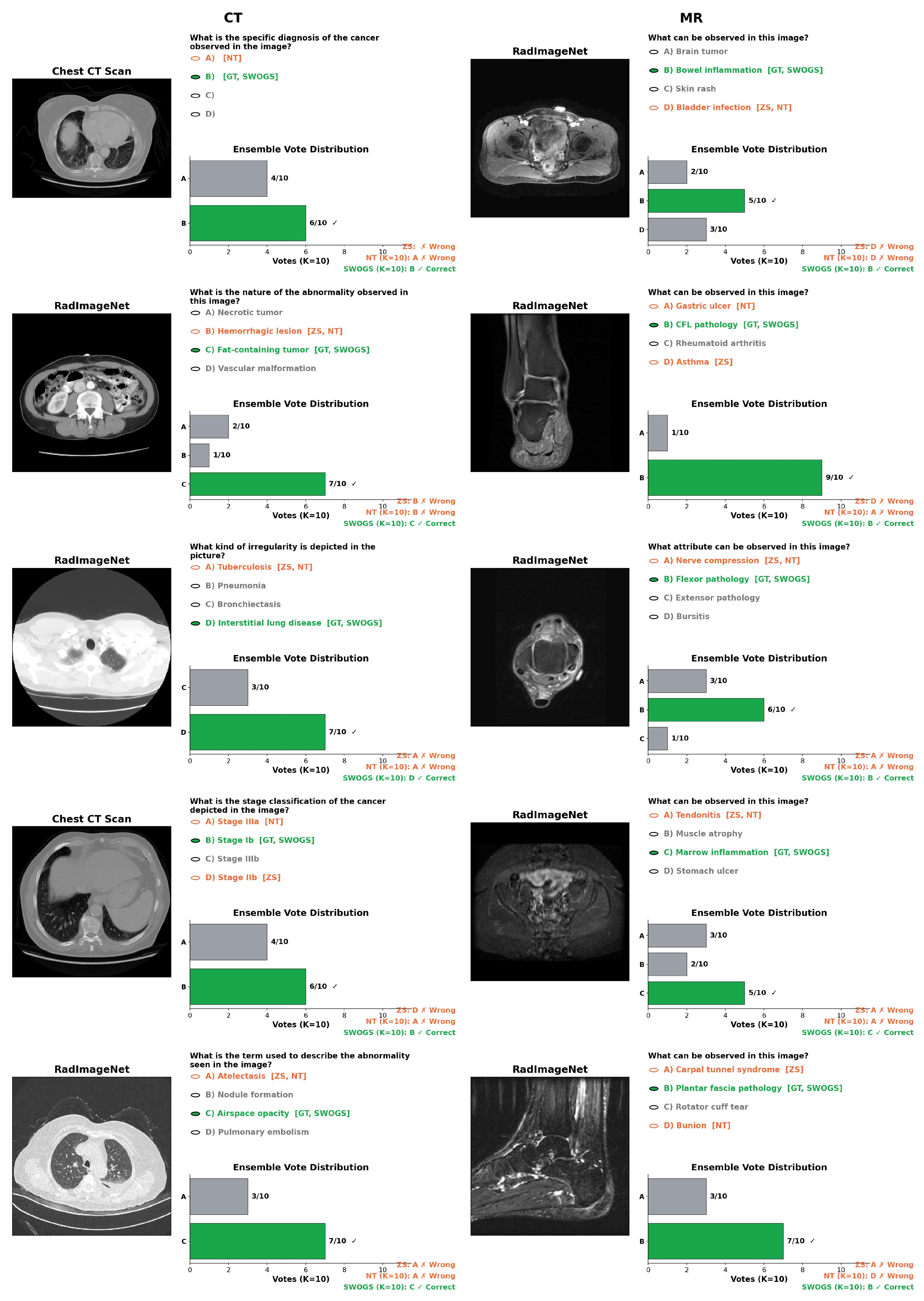}
  \caption{\textbf{Qualitative results showing the improvement of SWOGS model over the basic Neural Thicket on Qwen2.5-VL-3B --- CT and MR.} The CT examples highlight abnormality-type
  questions (e.g., fat-containing vs.\ haemorrhagic) and the MR examples cover white-matter and
  small-vessel-disease descriptors that SWOGS classifies correctly while ZS and NT both fail.}
  \label{fig:qual_3B_ct_mr}
\end{figure*}

\begin{figure*}[t]
  \centering
  \includegraphics[width=\textwidth,height=0.89\textheight,keepaspectratio]
    {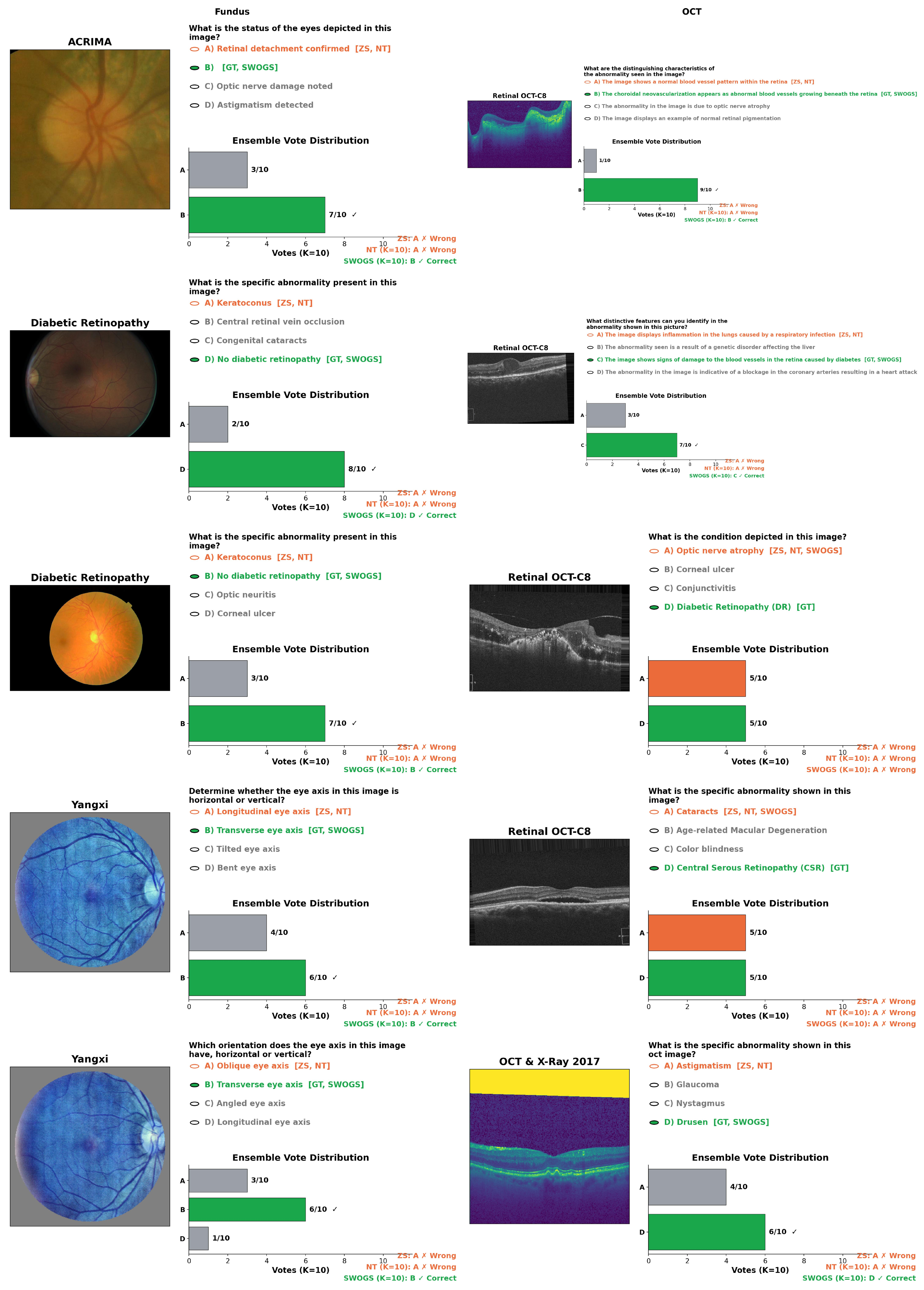}
  \caption{\textbf{Qualitative results showing the improvement of SWOGS model over the basic Neural Thicket on Qwen2.5-VL-7B --- Fundus and OCT.}}
  \label{fig:qual_7B_fundus_oct}
\end{figure*}

\begin{figure*}[t]
  \centering
  \includegraphics[width=\textwidth,height=0.89\textheight,keepaspectratio]
    {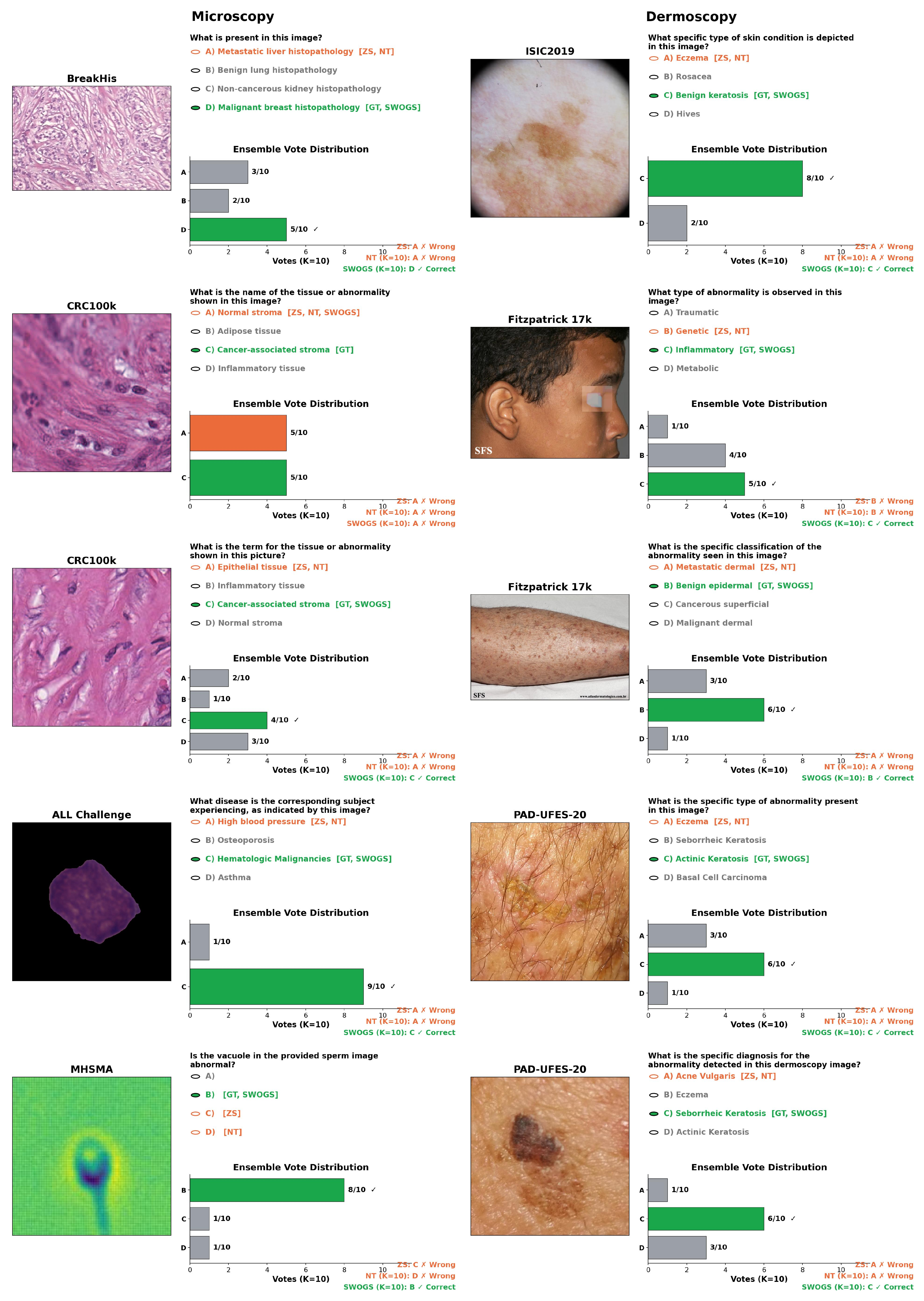}
  \caption{\textbf{Qualitative results showing the improvement of SWOGS model over the basic Neural Thicket on Qwen2.5-VL-7B --- Microscopy and Dermoscopy.} The dermoscopy column in particular shows
  cancer-vs.-benign judgements that SWOGS reverses correctly relative to NT.}
  \label{fig:qual_7B_microscopy_derma}
\end{figure*}

\begin{figure*}[t]
  \centering
  \includegraphics[width=\textwidth,height=0.89\textheight,keepaspectratio]
    {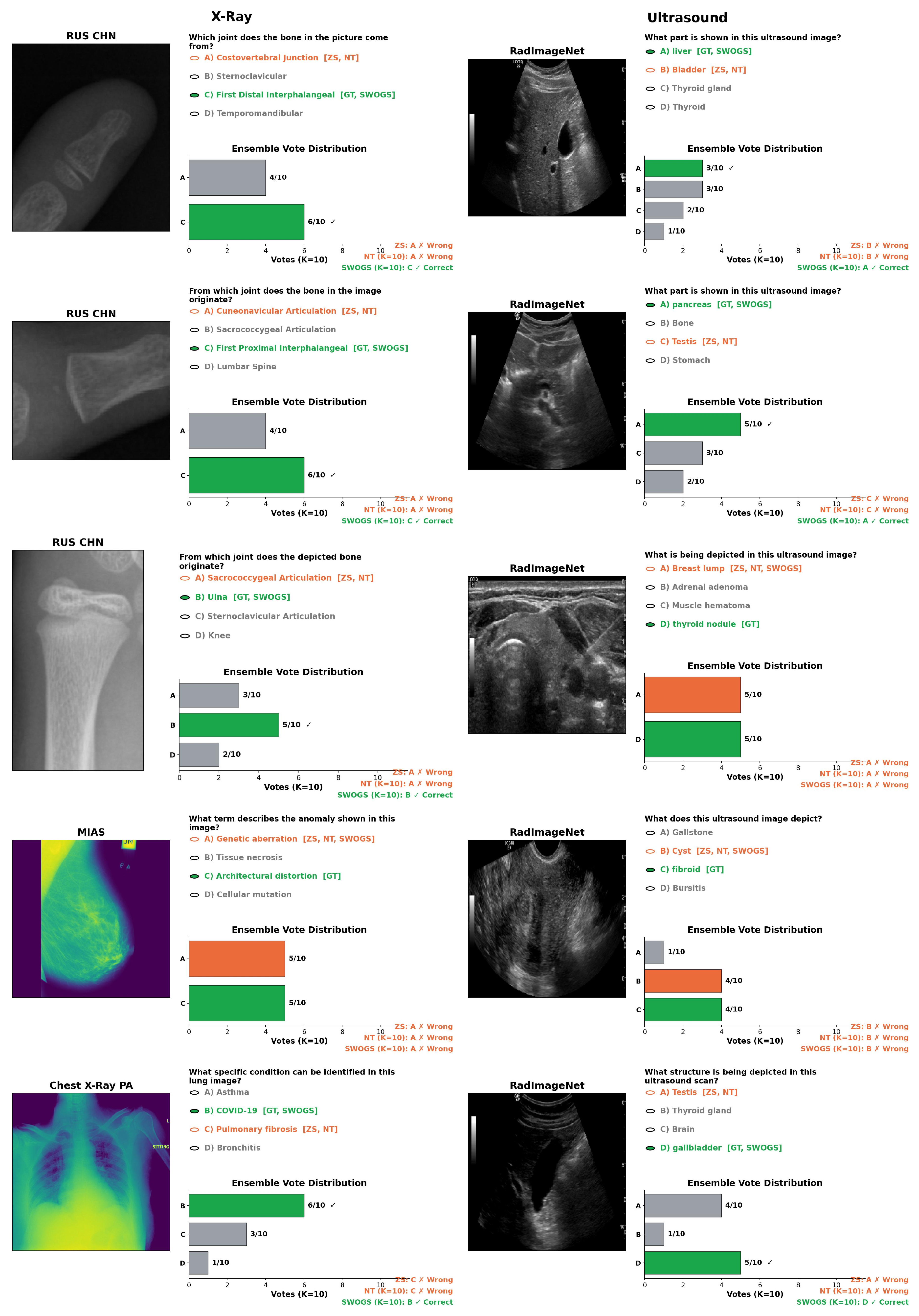}
  \caption{\textbf{Qualitative results showing the improvement of SWOGS model over the basic Neural Thicket on Qwen2.5-VL-7B --- X-Ray and Ultrasound.} SWOGS rescues both X-ray pathology readings
  and ultrasound anatomy identifications that the basic thicket leaves unchanged from ZS.}
  \label{fig:qual_7B_xray_us}
\end{figure*}

\begin{figure*}[t]
  \centering
  \includegraphics[width=\textwidth,height=0.89\textheight,keepaspectratio]
    {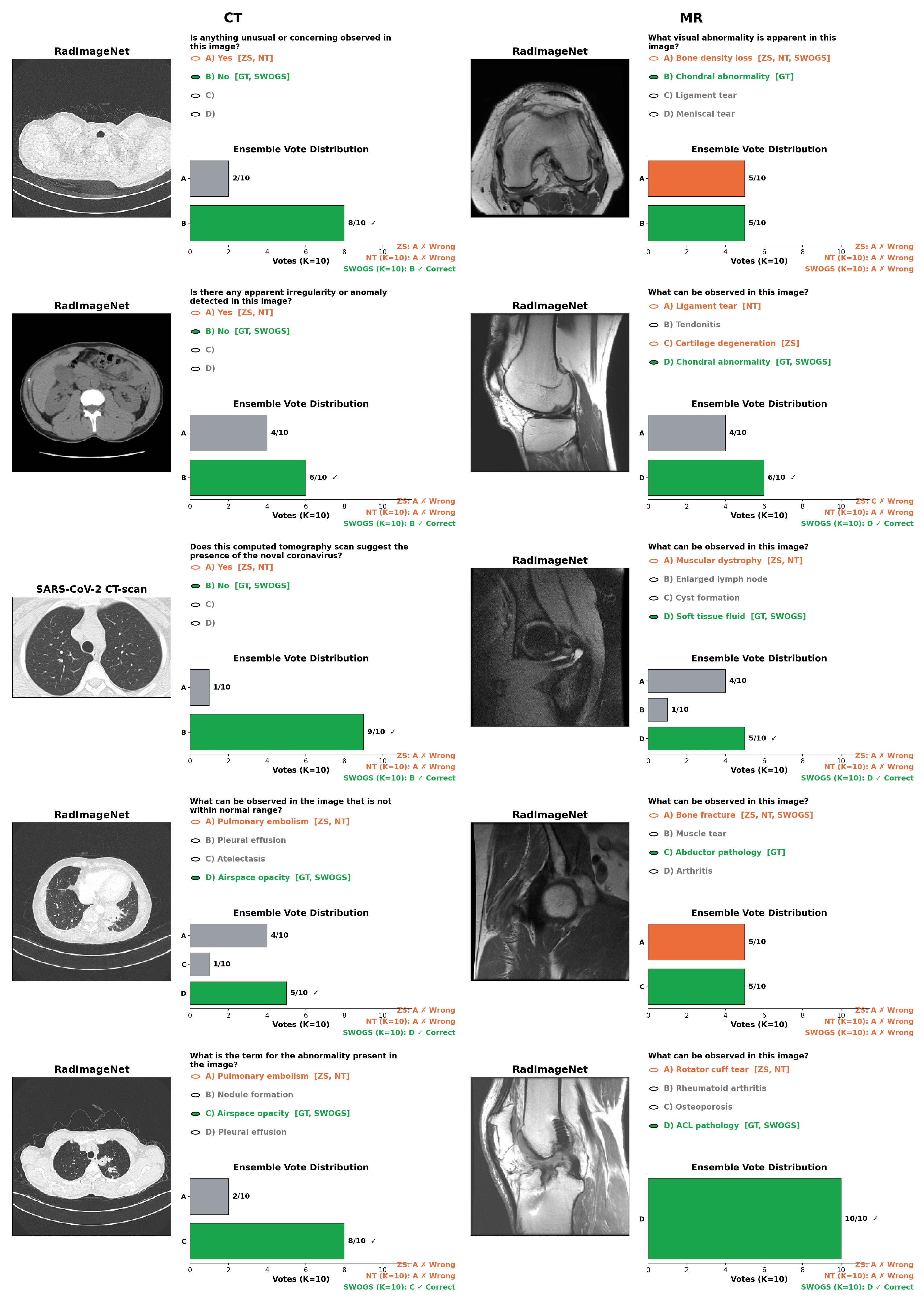}
  \caption{\textbf{Qualitative results showing the improvement of SWOGS model over the basic Neural Thicket on Qwen2.5-VL-7B --- CT and MR.} The corrected CT and MR samples confirm that the
  improvement is not driven by a single modality: SWOGS converts a wide range of abnormality
  classifications from confidently wrong to confidently correct.}
  \label{fig:qual_7B_ct_mr}
\end{figure*}

Figures~\ref{fig:qual_3B_fundus_oct}--\ref{fig:qual_7B_ct_mr} provide qualitative examples where both the zero-shot model and the basic Neural Thicket baseline fail, but SWOGS recovers the correct answer. Each example shows the input image, the multiple-choice options, the predictions from zero-shot inference, Neural Thicket, and SWOGS, as well as the SWOGS vote distribution. These examples complement the quantitative results by illustrating that SWOGS does not merely improve aggregate accuracy, but can correct concrete clinical and visual reasoning failures across diverse medical imaging modalities.

For Qwen2.5-VL-3B, Figures~\ref{fig:qual_3B_fundus_oct}--\ref{fig:qual_3B_ct_mr} show that SWOGS rescues errors across retinal, microscopic, dermatological, radiographic, ultrasound, CT, and MR images. In fundus and OCT, SWOGS corrects errors involving retinal disease and layered retinal structure recognition. In microscopy and dermoscopy, it resolves tissue-type and skin-lesion confusions that are inherited by the basic Neural Thicket from the zero-shot model. Similar behaviour is observed in X-Ray and ultrasound, where SWOGS corrects pathology and anatomy-related mistakes, and in CT/MR, where it improves abnormality-type and disease-descriptor recognition. These examples indicate that the learned specialist directions capture modality-relevant cues rather than simply changing predictions randomly.

Figures~\ref{fig:qual_7B_fundus_oct}--\ref{fig:qual_7B_ct_mr} show the same pattern for Qwen2.5-VL-7B. Although the larger backbone is generally stronger, SWOGS still identifies cases where both zero-shot inference and the Neural Thicket baseline remain incorrect. The rescued examples span fundus, OCT, microscopy, dermoscopy, X-Ray, ultrasound, CT, and MR, suggesting that the proposed method remains useful even when the base model has greater visual-language capacity. In particular, the corrected dermoscopy examples highlight clinically meaningful cancer-versus-benign distinctions, while the CT and MR examples show that SWOGS can recover abnormality classifications across structurally different imaging domains.

Overall, the qualitative results support the quantitative trends in Tables~\ref{tab:omni-ct}--\ref{tab:omni-micro}. SWOGS improves model behaviour across both compact and larger Qwen backbones, and its gains are visible at the level of individual examples rather than only in aggregate metrics. The vote distributions further show that many rescued predictions are supported by multiple specialist variants, suggesting that SWOGS often produces coherent ensemble corrections instead of isolated accidental successes.
